\documentclass{article}

\usepackage{microtype}
\usepackage{graphicx}
\usepackage{booktabs}
\usepackage{tabularx}
\usepackage{hyperref}

\usepackage[preprint]{icml2027}
\hypersetup{pdfsubject={}}  

\usepackage{amsmath}
\usepackage{amssymb}
\usepackage{mathtools}
\usepackage{amsthm}
\usepackage{dsfont}
\usepackage{enumitem}
\usepackage{placeins}
\theoremstyle{plain}
\newtheorem{lemma}{Lemma}
\newtheorem{proposition}{Proposition}
\newtheorem{corollary}{Corollary}

\newcommand{\Sec}{Section~}
\newcommand{\Secs}{Sections~}

\icmltitlerunning{JudgeFolio: Weighting LLM Judges Like a Portfolio with Training Priors Across Labeling Budgets}

\begin{document}

\twocolumn[
  \icmltitle{JudgeFolio: Weighting LLM Judges Like a Portfolio with Training Priors Across Labeling Budgets}

  \icmlsetsymbol{equal}{*}

  \begin{icmlauthorlist}
    \icmlauthor{Chao Li}{thu}
    \icmlauthor{Yong Guan}{ucas}
    \icmlauthor{Yingying Yu}{ucl}
    \icmlauthor{Zhiyang Wang}{thu}
  \end{icmlauthorlist}

  \icmlaffiliation{thu}{Tsinghua University}
  \icmlaffiliation{ucas}{University of Chinese Academy of Sciences}
  \icmlaffiliation{ucl}{University College London}

  \icmlcorrespondingauthor{Chao Li}{\mbox{lichaocasia@gmail.com}}

  \icmlkeywords{LLM-as-a-judge, label aggregation, judge weighting, portfolio selection, Sharpe ratio}

  \vskip 0.3in
]

\printAffiliationsAndNotice{}

\begin{abstract}
LLM judges that label items in place of human annotators are usually weighted equally, or by their accuracy on a few hand-labeled items. We cast judge weighting as a portfolio problem. Each judge is an asset whose return on an item is its correctness (1 or 0) minus the chance level. We propose JudgeFolio, to our knowledge the first method that selects and weights LLM judges by maximizing the Sharpe ratio of this portfolio, whose denominator grows when judges err together. The mean and covariance of judge returns are poorly estimated from a few labeled items, so JudgeFolio takes a training prior for each from historical tasks. The skill prior transfers only the part of a judge's historical accuracy not explained by agreement with the judges' majority vote; the correlation prior is the average correlation of judge returns. Both carry less weight as more items are labeled. JudgeFolio-1 is a simplified version with closed-form weights from first moments. With 30 frontier LLM judges, 197 training tasks, and 35 test tasks from 32 new data sources, the median Sharpe gain of both versions over equal weights, one-coin, the best single judge, and Dawid--Skene is positive at every labeling budget, and significant except against one-coin (JudgeFolio-1 significant at 17 of 19, JudgeFolio at 5). With 100 labeled items, JudgeFolio lowers the weighted-majority error rate by 11.5\% relative to equal weights. Its aggregated labels then rank models at a Kendall correlation of 0.639 with the true ranking, against 0.310 for equal weights. JudgeFolio-1 matches one-coin in median Sharpe at 5, 10, 20, 25, and 50 items with 38--47\% fewer labels. With up to 50 labeled items the two versions are close; with 200 or more, JudgeFolio is significantly higher.
\end{abstract}

\section{Introduction}\label{sec:1}

LLM judges are widely used to label outputs that lack human labels \citep{zheng2023judging}. On a new task the strongest judge is not known in advance, and a vote among several judges is often more reliable than a single one \citep{verga2024juries}. But judges err together, so the effective number of votes is far below the number of judges \citep{kohli2026nine,li2026howmany}, and a judge's accuracy varies widely across tasks \citep{bavaresco2024llms}. Human labels are expensive, so typically only a few items are annotated. On a new task, how should one select judges and assign their weights?

Existing methods fall into three groups. The first labels $k$ items and weights each judge by its accuracy on them, typically through the log-odds (one-coin weighting), which is optimal under independent, symmetric errors \citep{nitzan1982optimal,li2014error}. With small $k$ the estimates are noisy, and the weights concentrate on judges that happen to score highest. The second uses votes only, typically the Dawid--Skene model \citep{dawid1979maximum}; it mistakes agreement with the majority for ability when judges err together \citep{jaffe2016unsupervised}. The third borrows historical evaluation records as a prior \citep{mo2013crosstask,jung2013routing,qu2025betaconform} but does not specify how fast the prior should give way as labeled items accumulate. We know of no weighting rule that combines labels, votes, and historical records over budgets from 0 to several hundred items.

With only $k$ labels, the weights must generalize to the unlabeled items: the aggregate should be accurate on unseen items and stable when a few judges err together. An investor faces the same problem, trading off return against risk, commonly through the Sharpe ratio (mean return divided by its standard deviation). We therefore propose JudgeFolio: treat each judge as an asset, define its return on an item as its correctness (1 or 0) minus the chance level, and select and weight judges by maximizing the portfolio Sharpe ratio. A judge whose weight falls to zero is excluded.

The Sharpe-maximizing portfolio is determined by the mean and covariance of judge returns, which a few labeled items estimate poorly. Portfolio theory shrinks the estimates toward a predetermined target \citep{jorion1986bayes,ledoit2004well}. JudgeFolio replaces the target with records of the same judges on historical tasks: a \emph{skill prior} for the mean and a \emph{correlation prior} for the covariance, which we call the \emph{training priors}. The skill prior removes from historical accuracy the part explained by agreement with the judges' majority vote and combines the same-family and all-task averages of the remainder by empirical-Bayes shrinkage. It is combined with the labeled-item mean by precision weighting. The correlation prior is the average correlation of judge returns on historical tasks, combined with the labeled-item covariance in proportion to the number of items. JudgeFolio takes the long-only Sharpe-maximizing portfolio under these inputs, computed by a convex quadratic program. The priors carry less weight as more items are labeled, and without them JudgeFolio reduces to the standard plug-in approach. A simplified version, JudgeFolio-1, uses first moments only: it tilts equal weights linearly in each judge's score and truncates at zero, in closed form.

We build the priors from 30 frontier LLM judges and 197 training tasks and test on 35 tasks from 32 new data sources. Reported differences are medians over data sources, and \emph{significant} means that the family-clustered bootstrap 95\% interval excludes zero. We make three contributions.

\begin{enumerate}
\item \textbf{Judge portfolio Sharpe and its maximization (\Secs \ref{sec:3.1}--\ref{sec:3.2}).} We show that in the binary case a negative portfolio return coincides with an error of the weighted majority vote. For a fixed shape of the return distribution, a higher Sharpe ratio does not lower the accuracy of that vote. Under constant correlation, the long-only Sharpe-maximizing portfolio follows the cutoff-rate ranking rule of portfolio theory \citep{elton1976simple}. When judges differ little relative to the average level, it is a truncated linear tilt from equal weights.
\item \textbf{A training prior for the mean and one for the covariance (\Secs \ref{sec:3.4}--\ref{sec:3.5}).} One set of formulas covers every budget from $k=0$ (priors only) to large $k$ (labeled items dominate). JudgeFolio has a higher Sharpe at every budget than equal weights, one-coin, the best single judge, and Dawid--Skene. At 100 labeled items the weighted-majority error rate is 11.5\% lower than under equal weights. At the full pool its Sharpe is 0.1006 higher than that of one-coin.
\item \textbf{A closed-form version using first moments (\Secs \ref{sec:3.6}--\ref{sec:3.7}).} JudgeFolio-1 does not estimate the covariance, whose sample estimate is rank deficient with fewer labeled items than judges, and uses no correlation prior. Its weights are the truncated tilt of contribution 1, with a closed-form prior weight $\gamma(k)$ that decays with $k$. It is significantly higher than one-coin in Sharpe at 17 of 19 labeling budgets and matches one-coin's Sharpe at 5, 10, 20, 25, and 50 labeled items with 38--47\% fewer labels.
\end{enumerate}

With up to 50 labeled items the two versions are close and the simpler JudgeFolio-1 can be used; with 200 or more, JudgeFolio is significantly higher. We release the code, the 30 judges' per-item votes, and the gold labels whose licenses allow redistribution at \href{https://github.com/Chao1208/judgefolio}{\nolinkurl{github.com/Chao1208/judgefolio}}.

\section{Related Work}\label{sec:2}

\textbf{Aggregating judges.} Dawid--Skene \citep{dawid1979maximum} and unsupervised one-coin use the votes alone; under independent, symmetric errors the optimal vote weight is the log-odds of accuracy \citep{nitzan1982optimal}. Later work models correlations among LLM judges \citep{sun2024skillaggregation,balasubramanian2026ising,ai2025beyond,zhao2026care}. When judges err together, agreement cannot be distinguished from ability \citep{jaffe2016unsupervised}; JudgeFolio adds a few gold labels and the historical records of the judges. PAC-Bayes theory bounds the error of a weighted majority vote by the first and second moments of the voting margin, the C-bound \citep{lacasse2006pacbayes,germain2015risk}, which MinCq minimizes by a quadratic program \citep{laviolette2011pacbayes}. In the binary case with no missing votes this bound equals $1/(1+\mathrm{SR}^2)$ (Lemma~\ref{lem:1} (ii)). For LLM judges, \citet{bertiequille2026bptd} reports that with 20 labeled items the single best judge beats all tested aggregation methods.

\textbf{Historical records as priors.} Prior work transfers annotator ability across tasks \citep{mo2013crosstask,jung2013routing} or learns a prior on judge accuracy from open data \citep{qu2025betaconform}. Two questions remain: how fast the prior should fade as labeled items accumulate, and how to weight by historical accuracy without raising the volatility of the portfolio. JudgeFolio transfers only the ability beyond the majority opinion, combines it with the labeled items by precision, and gives correlations among judges a separate prior.

\textbf{Portfolio construction.} In the mean--variance framework of \citet{markowitz1952portfolio}, the Sharpe-maximizing portfolio follows from the means and covariances. With few samples, estimation error can make the plug-in portfolio worse than equal weights out of sample \citep{demiguel2009optimal}. A common remedy is shrinkage: the mean toward a common mean \citep{jorion1986bayes} or the covariance toward a simple target \citep{ledoit2004well}. These targets carry no information about the specific assets; JudgeFolio keeps the shrink-then-optimize recipe and replaces them with priors from the same judges on historical tasks.

\section{Method}\label{sec:3}

\subsection{Problem Setting and the Sharpe Objective}\label{sec:3.1}

\textbf{Assets and returns.} A test task has $n$ items and $p$ judges. Item $i$ has $K_i$ candidate labels and an unknown gold label $y_i$; judge $j$ votes $V_{ij}$, and $M_{ij}=1$ if the vote is valid and $M_{ij}=0$ otherwise. The portfolio weights are nonnegative and sum to one, $w\in\Delta=\{w:\ w_j\ge0\ \forall j,\ \sum_jw_j=1\}$. The excess return of judge $j$ on item $i$, and the per-item return of the portfolio, are
\begin{equation}\label{eq:1}
\begin{gathered}
r_{ij}=M_{ij}\Big(\mathds{1}[V_{ij}=y_i]-\frac{1}{K_i}\Big),\\
R_i(w)=\frac{\sum_j w_j r_{ij}}{\sum_j w_j M_{ij}}.
\end{gathered}
\end{equation}

Here $1/K_i$ is the probability of guessing correctly and plays the role of the risk-free return. The denominator renormalizes the weights over judges with a valid vote. The objective is the across-item Sharpe ratio
\begin{equation}\label{eq:2}
\mathrm{SR}(w)=\frac{\operatorname{mean}_i R_i(w)}{\operatorname{sd}_i R_i(w)},
\end{equation}
where sd is the population standard deviation. Let $\mu$ and $\Sigma$ be the mean and population covariance across items of the return vector $r_i=(r_{i1},\dots,r_{ip})^\top$. When every judge has a valid vote on every item (full validity), $\mathrm{SR}(w)=w^\top\mu/\sqrt{w^\top\Sigma w}$. The equal-weight portfolio is $w_{\mathrm{EQ}}=\mathbf 1/p$, and $\mathrm{zs}(x)=(x-\bar x\mathbf 1)/\operatorname{sd}(x)$ standardizes a vector across judges.

\textbf{Available information.} The method may use (a) the votes $V$ and $M$ on all items of the test task; (b) a training set $\mathcal T$ of other tasks with the votes of the same judges and human gold labels; and (c) the gold labels of $k\ge0$ items of the test task, a set $S$ chosen by the method. Each training task $t$ carries a task-family label $f(t)$, and the family $f_0$ of the test task is known.

\textbf{Why Sharpe.} The aggregated label at deployment comes from a weighted majority vote, in which each judge votes with weight $w_j$ and the label with the most weight wins. Lemma~\ref{lem:1} in Appendix~\ref{sec:A.1} links its error rate to Sharpe. In the binary case, a negative portfolio return on an item means that less than half of the weight votes for the gold label, so the weighted majority vote errs. If reweighting does not change the shape of the return distribution, a higher Sharpe ratio does not raise the error rate. A bound without distributional assumptions also holds: in the binary case with a positive mean return, the error rate is at most $1/(1+\mathrm{SR}^2)$. When the shape changes with the weights, Sharpe and accuracy can diverge; \Sec \ref{sec:4.2} measures how often they agree.

\begin{figure}[!b]
\centering
\includegraphics[width=\columnwidth]{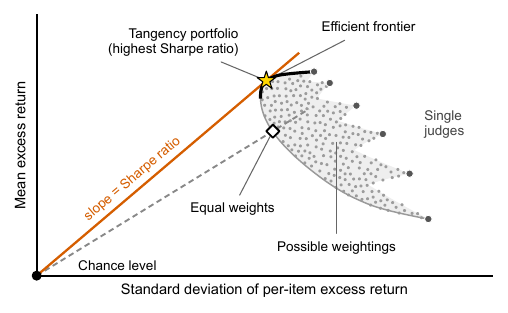}
\caption{Judge weighting as portfolio selection (schematic). Each gray dot is one weighting of the judges; the shaded region contains all weightings with nonnegative weights, and the efficient frontier is its upper-left boundary. The Sharpe ratio is the slope of the ray from the origin; the tangency portfolio has the steepest ray.}\label{fig:1}
\end{figure}

\subsection{Maximizing Sharpe: The Tangency Portfolio}\label{sec:3.2}

Returns are in excess of the chance level, so the risk-free point is the origin of the mean--standard-deviation plane. The Sharpe-maximizing portfolio is then the tangency portfolio (\citealp{markowitz1952portfolio}; Figure~\ref{fig:1}). With full validity it is determined by $\mu$ and $\Sigma$:
\begin{equation}\label{eq:3}
w^{*}=\arg\max_{w\in\Delta}\ \frac{w^\top\mu}{\sqrt{w^\top\Sigma\,w}}.
\end{equation}

Correlations among judges enter through $\Sigma$. The simplex requires nonnegative weights (no short sales), which we call long-only. Without this restriction the solution is $w^{*}\propto\Sigma^{-1}\mu$ when $\mathbf 1^\top\Sigma^{-1}\mu>0$; under the long-only constraint, the problem reduces to a convex quadratic program.

\textbf{Closed form under constant correlation.} Consider the simplest description of correlated judges, equal variances and a constant correlation: $\Sigma=\sigma^2[(1-\rho)I+\rho\mathbf 1\mathbf 1^\top]$, $0\le\rho<1$. Write $\mu=\bar\mu\mathbf 1+\sigma_\mu\,\mathrm{zs}(\mu)$, where $\bar\mu>0$ is the cross-sectional mean, $\sigma_\mu$ the cross-sectional standard deviation, and $z^{*}=\mathrm{zs}(\mu)$ the true skill direction.

\setcounter{proposition}{0}
\begin{proposition}[tangency portfolio = equal weights + linear tilt]\label{prop:1}
Let $\Sigma=\sigma^2[(1-\rho)I+\rho\mathbf 1\mathbf 1^\top]$, $0\le\rho<1$. Without the nonnegativity constraint, the tangency portfolio $w^{*}\propto\Sigma^{-1}\mu$ is
\[
w^{*}=\frac1p\big[\mathbf 1+\lambda^{*}\,\mathrm{zs}(\mu)\big],\quad \lambda^{*}=\frac{\sigma_\mu\,(1-\rho+p\rho)}{\bar\mu\,(1-\rho)}.
\]
\end{proposition}

\setcounter{proposition}{1}
\begin{proposition}[nonnegative weights = truncation at zero]\label{prop:2}
Let $\Sigma$ be as in Proposition~\ref{prop:1}. With nonnegative weights, the tangency portfolio is $w_j\propto\max(\mu_j-\theta,\,0)$, where the cutoff rate $\theta$ is uniquely determined by $\theta=\frac{\rho}{1-\rho}\sum_j\max(\mu_j-\theta,0)$. If $\theta<\bar\mu$, it equals the truncated tilt
\[
w\propto\max\big(\mathbf 1+\lambda\,\mathrm{zs}(\mu),\,0\big),\qquad \lambda=\frac{\sigma_\mu}{\bar\mu-\theta}.
\]
\end{proposition}

Under constant correlation and $\theta<\bar\mu$, the Sharpe-maximizing portfolio therefore starts from equal weights, changes each judge's weight linearly in relative ability with a scalar tilt strength $\lambda$, and drops judges whose weight would be negative. The covariance enters only through $\rho$, and a higher correlation implies a stronger tilt. Proposition~\ref{prop:2} is the equal-variance form of the cutoff-rate ranking rule for long-only portfolios \citep{elton1976simple}; proofs and the quadratic-program form are in Appendix~\ref{sec:A.2}.

\textbf{An estimated direction.} The true skill direction is unobservable and is replaced by an estimated direction $z$, whose accuracy is the information coefficient $\mathrm{IC}(z)=\frac1p\sum_jz_j\,\mathrm{zs}(\mu)_j$, its cross-sectional correlation with true skill. With an inaccurate direction, tilting too hard is harmful, so the tilt should grow with the credibility of the direction (Proposition~\ref{prop:4} in Appendix~\ref{sec:A.4}).

At test time $\mu$ and $\Sigma$ must be estimated from the $k$ labeled items. With few samples a plug-in portfolio is often worse out of sample than equal weights \citep{demiguel2009optimal,kan2007optimal}. Portfolio theory shrinks the estimates toward predetermined targets \citep{jorion1986bayes,ledoit2004well}; we replace both targets with training priors.

\subsection{Item Selection and Evidence on Labeled Items}\label{sec:3.3}

We label the $k$ items with the highest vote entropy, where the judges disagree most. Judge $j$ has valid votes on $n_j=\sum_{i\in S}M_{ij}$ of the labeled items. JudgeFolio takes two statistics from them: the sample mean of excess returns, $\hat\mu_j=\frac1{n_j}\sum_{i\in S}r_{ij}$, and the Ledoit--Wolf shrinkage covariance $\hat\Sigma_{\mathrm{LW}}$ \citep{ledoit2004well}, defined for $k\ge2$.

\subsection{Training Priors}\label{sec:3.4}

\textbf{Residual skill.} The \emph{skill prior} is a prior on the mean $\mu$. The most direct choice transfers raw historical accuracy \citep{budescu2015identifying,mannes2014wisdom}. But a judge with high raw accuracy also tends to agree with the judges' majority vote on the test task. Tilting toward such a judge then raises the standard deviation of the portfolio return along with its mean, and the Sharpe gain is offset. JudgeFolio therefore transfers only the part of accuracy that agreement does not explain. For a training task $t$, let $\mathrm{acc}_t\in\mathbb R^p$ be the accuracy of each judge and $\mathrm{agr}_t\in\mathbb R^p$ the agreement rate: among items where the other $p-1$ judges have a unique majority vote, the fraction on which the judge votes with that majority (no gold labels needed). Residual skill is the residual of $\mathrm{zs}(\mathrm{acc}_t)$ regressed on $\mathrm{zs}(\mathrm{agr}_t)$ across judges:
\begin{equation}\label{eq:4}
e_t=\mathrm{zs}(\mathrm{acc}_t)-\beta_t\,\mathrm{zs}(\mathrm{agr}_t),\quad \beta_t=\mathrm{corr}(\mathrm{acc}_t,\mathrm{agr}_t).
\end{equation}

\textbf{Prior direction.} Training tasks from the same source as the test task (the same original dataset, or overlapping items) are excluded; the rest form $\mathcal T_0$. Same-family tasks ($f(t)=f_0$) are closest to the test task but often few, so the direction is a shrinkage combination of their mean and the all-task mean. Let $n_f=|\{t\in\mathcal T_0:f(t)=f_0\}|$, and let $\bar e_{\mathrm{fam}}$ and $\bar e_{\mathrm{all}}$ be the means of $e_t$ over same-family tasks and over all of $\mathcal T_0$. The prior direction is
\begin{equation}\label{eq:5}
\hat g=\mathrm{zs}\!\left(\frac{n_f\,\mathrm{zs}(\bar e_{\mathrm{fam}})+\eta\,\mathrm{zs}(\bar e_{\mathrm{all}})}{n_f+\eta}\right).
\end{equation}

The weight of the family component, $n_f/(n_f+\eta)$, is the Bühlmann credibility factor \citep{buhlmann1967experience}. Here $\eta=\sigma_w^2/\sigma_b^2$ is the ratio of within-family to between-family variance of residual skill, computed in closed form by moment estimation on $\mathcal T_0$.

\textbf{Level, dispersion, and alignment.} A prior on $\mu$ needs three more quantities. The \emph{level} $m_0$ and the \emph{dispersion} $\sigma_0$ are the medians over same-family training tasks of the cross-sectional mean and standard deviation of judge returns. The \emph{prior alignment} $b=\mathrm{corr}(\hat g,z^{*})$ is the cross-sectional correlation between the prior direction and the true skill direction. It is measured on the training tasks by treating each one as a test task in turn and taking the median.

\textbf{Correlation prior.} The \emph{correlation prior} is a prior on the covariance $\Sigma$. For a training task $t$, gold labels give the across-item correlation matrix $C_t$ of judge excess returns. The correlation prior keeps a single number $\rho_E$, the average off-diagonal entry of $C_t$ over the same-family tasks $\mathcal T_f$ in $\mathcal T_0$ (all of $\mathcal T_0$ when there is none):
\begin{equation}\label{eq:6}
C_E=(1-\rho_E)\,I+\rho_E\,\mathbf 1\mathbf 1^\top.
\end{equation}

Constant correlation is the structure of Propositions~\ref{prop:1} and \ref{prop:2} and a standard summary of correlations among assets \citep{elton1973estimating}; pairwise differences are left to the labeled items. Neither prior uses gold labels of the test task.

\subsection{JudgeFolio: Posterior Mean, Combined Covariance, and the Tangency Portfolio}\label{sec:3.5}

\textbf{Mean.} Write the skill prior as a normal distribution: the expected return of judge $j$ has mean $\mu^0_j$ and variance $v_0$,
\begin{equation}\label{eq:7}
\mu^0_j=m+s\,b\,\hat g_j,\qquad v_0=s^2(1-b^2),
\end{equation}
where $m$ and $s$ estimate the cross-sectional mean $\bar\mu$ and standard deviation $\sigma_\mu$ on the test task. The level is $m=(k\,m_k+\kappa_m m_0)/(k+\kappa_m)$, where $m_k$ is the mean over judges of the sample means $\hat\mu_j$ and $\kappa_m=\kappa_0/(1-b^2)$; the dispersion $s$ equals $\sigma_0$ at $k=0$ and moves toward the labeled-item estimate, capped at $\sigma_0$. The \emph{noise-to-signal ratio} $\kappa_0$ is the single-item variance of a judge's return net of the panel average, divided by $\sigma_\mu^2$. Each $\hat\mu_j$ is a noisy observation of $\mu_j$. Its noise variance is taken as the marginal Bernoulli variance $v_j=\bar\alpha(1-\bar\alpha)/n_j$, where $\bar\alpha=m+1/\bar K$ is the average accuracy of the panel and $\bar K=\big(\operatorname{mean}_i 1/K_i\big)^{-1}$. The posterior mean combines the two by precision:
\begin{equation}\label{eq:8}
\tilde\mu_j=\frac{\hat\mu_j/v_j+\mu^0_j/v_0}{1/v_j+1/v_0}.
\end{equation}

A judge without valid votes has $\tilde\mu_j=\mu^0_j$. The prior weight $v_j/(v_j+v_0)$ decreases as $n_j$ grows.

\textbf{Covariance.} The correlation prior is converted into a covariance $\Sigma_E=D^{1/2}C_ED^{1/2}$ with Bernoulli variances $D_{jj}=\tilde\alpha_j(1-\tilde\alpha_j)$, $\tilde\alpha_j=\tilde\mu_j+1/\bar K$, and combined with the Ledoit--Wolf covariance of the labeled items in proportion to the number of items:
\begin{equation}\label{eq:9}
\tilde\Sigma=\frac{\nu\,\Sigma_E+k\,\hat\Sigma_{\mathrm{LW}}}{\nu+k}.
\end{equation}

The correlation prior acts like $\nu$ pseudo-observations, as in the posterior mean of a covariance under an inverse-Wishart prior. The \emph{prior strength} $\nu$ is determined on the training set by predictive likelihood, without using Sharpe.

\textbf{Weights.} The weights of JudgeFolio are the long-only tangency portfolio under $(\tilde\mu,\tilde\Sigma)$:
\begin{equation}\label{eq:10}
\tilde w=\arg\max_{w\in\Delta}\ \frac{w^\top\tilde\mu}{\sqrt{w^\top\tilde\Sigma\,w}}.
\end{equation}

This is solved numerically as a convex quadratic program. Judges with zero weight are excluded, so selection and weighting happen together. At $k=0$, $\tilde\mu=\mu^0=m_0\mathbf 1+\sigma_0b\,\hat g$ and $\tilde\Sigma=\Sigma_E$: the weights are determined by the priors alone. The constants $b$, $\kappa_0$, and $\nu$ are fixed on the training set, and none is tuned on the test task. Details and Algorithm~\ref{alg:1} are in Appendix~\ref{sec:B}.

\subsection{A Version with First Moments: JudgeFolio-1}\label{sec:3.6}

For $k<p$ the sample covariance is rank deficient, and its estimation error directly perturbs the weights. JudgeFolio-1 therefore does not estimate the covariance. It treats judge returns as having equal variances and a constant correlation, so its weights are the truncated tilt of Proposition~\ref{prop:2}, with no correlation prior and no numerical optimization. The derivation from JudgeFolio is in Appendix~\ref{sec:B.1}.

\textbf{Direction.} The labeled-item evidence is a score $\hat\alpha_j=\sum_c\pi_c\,(c_{jc}+n_0\bar\alpha_c)/(n_{jc}+n_0)$, standardized as $z_S=\mathrm{zs}(\hat\alpha)$: the accuracy on class $c$ ($c_{jc}$ correct of $n_{jc}$ valid votes) is shrunk toward the panel accuracy $\bar\alpha_c$ with $n_0=20$ and weighted by the smoothed class share $\pi_c$. With equal noise variances and prior dispersion, the posterior mean of \eqref{eq:8} minus the common level $m$ is proportional to a weighted sum of $z_S$ and the prior direction $\hat g$:
\begin{gather}
z=\mathrm{zs}\big(z_S+\gamma(k)\,\hat g\big),\label{eq:11}\\
\gamma(k)=\frac{b}{1-b^2}\cdot\frac{\kappa_0}{\sqrt{k\,(k+\kappa_0)}}.\label{eq:12}
\end{gather}

The prior weight $\gamma(k)$ contains only $b$ and $\kappa_0$ and decays with $k$; under the assumptions of Corollary~\ref{cor:2} (Appendix~\ref{sec:A.3}) it maximizes the IC of the combined direction.

\textbf{Tilt strength and weights.} The tilt strength grows with the reliability $\hat\psi$ of the raw labeled-item accuracies $\hat\alpha^{\mathrm{raw}}_j$ (mean $\bar\alpha^{\mathrm{raw}}$), the estimated share of their cross-sectional variance that is not binomial sampling noise: $\hat\psi=1-\bar\alpha^{\mathrm{raw}}(1-\bar\alpha^{\mathrm{raw}})\operatorname{mean}_j(1/n_j)/\operatorname{Var}_j(\hat\alpha^{\mathrm{raw}}_j)$ and $\lambda_\psi=1+3\cdot\mathrm{clip}(2\hat\psi,\,0,\,1)$. If $\hat\psi\le0$, as it is for $k\le1$, $\lambda_\psi=1$. The strength $\lambda_\psi$ rises linearly to 4 as $\hat\psi$ grows to 0.5. The constants of this rule are calibrated on the training tasks. The weights are the truncated tilt of Proposition~\ref{prop:2}:
\begin{equation}\label{eq:13}
w_j=\frac{\max(1+\lambda_\psi\,z_j,\;0)}{\sum_{l=1}^{p}\max(1+\lambda_\psi\,z_l,\;0)}.
\end{equation}

At $k=0$, $z=\mathrm{zs}(\hat g)$ and $\lambda_\psi=1$: the weights are determined by the prior direction alone.

\textbf{JudgeFolio (no prior).} With neither prior (${1/v_0=0}$ in \eqref{eq:8}, ${\nu=0}$ in \eqref{eq:9}), \eqref{eq:10} is the tangency portfolio of the sample mean $\hat\mu$ and the Ledoit--Wolf covariance $\hat\Sigma_{\mathrm{LW}}$, the standard plug-in approach of portfolio theory \citep{ledoit2004well}; at $k=0$ it is equal weights ($k=1$: Appendix~\ref{sec:B.1}).

\subsection{Theoretical Properties}\label{sec:3.7}

\textbf{Mean and weights.} The results below are stated and proved in Appendix~\ref{sec:A} and formalized in Lean 4. Under a cross-sectional normal model, the posterior mean \eqref{eq:8} is the minimum mean squared error estimate of $\mu$ (Proposition~\ref{prop:3}). With randomly sampled labeled items and noise variance $\kappa_0\sigma_\mu^2/k$, the precisions of the labeled-item evidence and of the skill prior add, which sets the prior weight $\kappa_m/(k+\kappa_m)$ of the level $m$ and the decay of $\gamma(k)$; (8) itself uses the larger marginal variance, so its prior fades more slowly. For a given covariance, the tangency portfolio under the posterior mean maximizes the posterior expected Sharpe. Under constant correlation, the Sharpe-maximizing tilt from equal weights along a direction with IC $a$ has strength $a\lambda^{*}$: the more accurate the direction, the larger the optimal tilt strength (Proposition~\ref{prop:4}). JudgeFolio sets no separate tilt strength: weaker evidence yields a smaller cross-sectional standard deviation of $\tilde\mu$ (Proposition~\ref{prop:3} (ii)), and under the model of Proposition~\ref{prop:4}, with no weight truncated, the tangency portfolio has the optimal tilt strength. JudgeFolio-1 sets $\lambda_\psi$ separately.

\textbf{Duplicate judges and the information boundary.} The tangency portfolio does not count a duplicate opinion twice (Corollary~\ref{cor:1}); JudgeFolio approaches this as $k$ grows. Rules based only on each judge's own score (equal weights, one-coin, JudgeFolio-1) count it twice. Without labeled items, weighting by the votes of the test task alone cannot guarantee beating equal weights \citep{jaffe2016unsupervised}. Information beyond votes is necessary at $k=0$ but not sufficient: under constant correlation and no truncation, a prior direction negatively correlated with true skill also loses to equal weights.

\section{Experiments}\label{sec:4}

\subsection{Setup}\label{sec:4.1}

\textbf{Data.} The panel consists of 30 frontier LLM judges at temperature 0. The training set $\mathcal T$ has 197 human-labeled tasks (23 task families, 138 data sources after merging same-source tasks) and determines the priors and the three constants: $b=0.1661$, $\kappa_0=68.41$, and $\nu=574.7$. The test set has 35 new tasks, 30,642 items, and 21 families (32 data sources). Every family has same-family training tasks, but no data source is shared between the test and training sets. Where 6 test tasks share part of their raw corpus with 13 training tasks, the overlapping items are removed from the test tasks and these training tasks do not enter the priors of those test tasks. Appendix~\ref{sec:G} lists the judges and tasks.

\textbf{Protocol.} Each task is split at random by item cluster into a labeling pool and a held-out evaluation set. The $k$ items of the labeling pool with the highest vote entropy are labeled. Sharpe and weighted-majority accuracy are computed on the held-out evaluation set, averaged over 20 random splits. The labeling budget $k$ takes 19 values, from 0 to the full pool (all items of the labeling pool, 223 to 475 per task). The text and Table~\ref{tab:1} report $k=0$, 10, 50, 100, 200, and the full pool; the full grid is summarized by counts. Comparisons are paired differences on the same splits. We report their medians over the 32 data sources with family-clustered bootstrap 95\% intervals, pointwise and not corrected for multiple comparisons (Appendix~\ref{sec:C.7}). We use medians because the Sharpe scale differs across sources (equal weights: 0.13 to 5.35); means are in Appendix~\ref{sec:C.10}. A difference is significant when its interval excludes zero. Counts such as 24/8 are the numbers of data sources on which the first method is better and worse. Gold labels are human-majority labels, the majority vote of multiple human annotators.

\textbf{Baselines.} \emph{Equal weights} (the unweighted majority vote; the 1/N portfolio of portfolio theory). \emph{One-coin}: the log-odds weight $w^{\mathrm{OC}}_j\propto\max\big(\log[(\bar K-1)\,\hat\alpha^{\mathrm{OC}}_j/(1-\hat\alpha^{\mathrm{OC}}_j)],\,0\big)$ with $\hat\alpha^{\mathrm{OC}}_j=(c_j+1)/(n_j+2)$, where $c_j$ and $n_j$ are the numbers of correct and valid votes of judge $j$ on the labeled items. This is the optimal vote weight under independent, symmetric errors \citep{nitzan1982optimal}. At $k=0$ this rule cannot separate the judges, and we use unsupervised one-coin, which estimates accuracies by iterating on the votes of all items of the task \citep{li2014error}. \emph{Best single judge}: the judge with the highest accuracy on the labeled items; not defined at $k=0$. \emph{Dawid--Skene} \citep{dawid1979maximum}: labeled items are treated as known labels, and the weights are the log-odds of the fitted accuracies.

\subsection{Main Results}\label{sec:4.2}

\begin{figure}[t]
\centering
\includegraphics[width=\columnwidth]{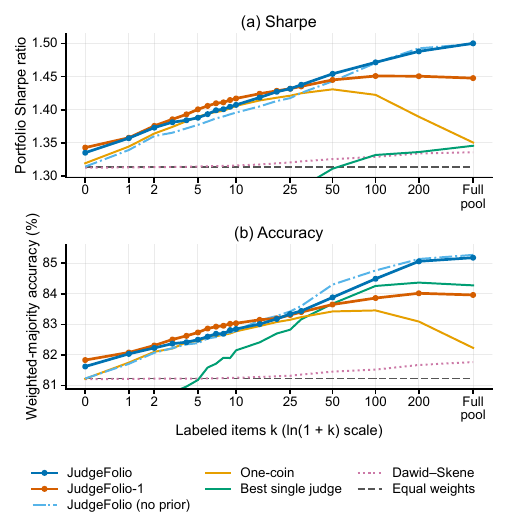}
\caption{Sharpe ratio (a) and weighted-majority accuracy (b) against the number of labeled items $k$ (test set, human-majority labels, means over data sources). The best single judge is not drawn below the axis range.}\label{fig:2}
\end{figure}

Figure~\ref{fig:2} plots the mean of each method over data sources; Table~\ref{tab:1} lists the median paired differences (all four baselines in Appendix Table~\ref{tab:C.1}).

\textbf{Sharpe: against every baseline, the median paired difference of both versions is positive at every labeling budget (Table~\ref{tab:1}a).} Against equal weights, the best single judge (for $k\ge1$), and Dawid--Skene, both versions are significantly higher at every budget. Against one-coin, JudgeFolio is significantly higher at 5 of the 19 budgets ($k=0$ and $k\ge50$) and JudgeFolio-1 at 17. JudgeFolio's paired difference against equal weights grows from +0.0158 at $k=0$ to +0.1451 at the full pool. Priors trained on expert labels give the same signs and nearly the same significant budgets (Appendix Table~\ref{tab:C.2}).

\textbf{The source of the advantage changes with the number of labeled items.} With no labeled items, vote-only rules barely separate the judges: the effective number of judges of unsupervised one-coin, $n_{\mathrm{eff}}=(\sum_jw_j)^2/\sum_jw_j^2$ (the inverse Herfindahl index of the weights), is 29.5 out of 30. JudgeFolio has only the training priors and is higher than one-coin by 0.0179 (23/9, interval [+0.0019, +0.0322]); this gain comes entirely from the priors. With a few labeled items, one-coin depends only on the counts on those items, while both versions combine the same evidence with the skill prior by precision.

Beyond 50 labeled items the gap opens: the Sharpe ratio of one-coin peaks and then falls, while JudgeFolio keeps rising (Figure~\ref{fig:2}a) and ends 0.1006 higher at the full pool (31/1). Judges err together and their accuracies are close, so better estimates make the one-coin weights more uniform: at the full pool its effective number of judges is 29.6. Under correlated errors the tangency portfolio tilts more strongly for the same accuracy differences (Proposition~\ref{prop:1}): at the full pool the effective number is 7.9 for JudgeFolio and 15.4 for JudgeFolio-1. The gap in this range comes from the form of the weights. Given the same skill prior, one-coin, stacking \citep{wolpert1992stacked}, and Dawid--Skene remain significantly below both versions at every budget (Appendix~\ref{sec:C.4}).

\begin{table}[t]
\caption{Paired differences of both versions against equal weights and one-coin (test set, human-majority labels, medians over data sources). (a) Sharpe ratio; (b) weighted-majority accuracy in percentage points. * marks a family-clustered bootstrap 95\% interval that excludes zero; bold: larger of the two rows in each column.}\label{tab:1}
\centering
\scriptsize\setlength{\tabcolsep}{2.5pt}
\begin{tabular}{@{}lcccccc@{}}
\toprule
Method & $k=0$ & $k=10$ & $k=50$ & $k=100$ & $k=200$ & Full pool \\
\midrule
\multicolumn{7}{@{}l}{(a) Sharpe ratio, difference against equal weights} \\
JudgeFolio & +0.0158* & +0.0656* & \textbf{+0.1041*} & +0.1100* & \textbf{+0.1344*} & \textbf{+0.1451*} \\
JudgeFolio-1 & \textbf{+0.0304*} & \textbf{+0.0682*} & +0.0940* & \textbf{+0.1163*} & +0.1145* & +0.1146* \\
\addlinespace
\multicolumn{7}{@{}l}{(a) Sharpe ratio, difference against one-coin} \\
JudgeFolio & +0.0179* & +0.0039 & \textbf{+0.0104*} & \textbf{+0.0254*} & \textbf{+0.0628*} & \textbf{+0.1006*} \\
JudgeFolio-1 & \textbf{+0.0263*} & \textbf{+0.0085*} & +0.0062* & +0.0140* & +0.0319* & +0.0673* \\
\addlinespace
\multicolumn{7}{@{}l}{(b) Accuracy (pp), difference against equal weights} \\
JudgeFolio & +0.06 & +0.61* & +0.93* & \textbf{+1.92*} & \textbf{+1.75*} & \textbf{+1.97*} \\
JudgeFolio-1 & \textbf{+0.18} & \textbf{+1.04*} & \textbf{+1.46*} & +1.61* & +1.39* & +1.36* \\
\addlinespace
\multicolumn{7}{@{}l}{(b) Accuracy (pp), difference against one-coin} \\
JudgeFolio & +0.10 & +0.02 & \textbf{+0.26*} & \textbf{+0.54*} & \textbf{+1.05*} & \textbf{+1.81*} \\
JudgeFolio-1 & \textbf{+0.20} & \textbf{+0.09} & +0.11* & +0.39* & +0.70* & +1.19* \\
\bottomrule
\end{tabular}
\end{table}

\textbf{Accuracy: the trend matches Sharpe, with significance at fewer budgets (Figure~\ref{fig:2}b, Table~\ref{tab:1}b).} Against equal weights, the accuracy gain of JudgeFolio is significant at 11 of the 19 budgets, including every budget of 10 items or more. At $k=10$, 50, and 100 JudgeFolio lowers the error rate by 3.7\%, 5.6\%, and 11.5\% relative to equal weights. The accuracy gain appears later than the Sharpe gain. Weights change the outcome of the majority vote only on items where the votes are close, whereas Sharpe rises whenever the weighted share going to the gold label rises. At $k=0$ the accuracy gain is 0.06 percentage points, not significant (interval [$-$0.40, +0.85]). Across methods, budgets, and data sources, Sharpe differences and accuracy differences have a Spearman correlation of 0.76 and the same sign in 81\% of cells.

\subsection{Choosing Between the Two Versions}\label{sec:4.3}

\textbf{With up to 50 labeled items the two versions are close; with 200 or more, JudgeFolio is significantly higher.} For $k\le50$ the median Sharpe difference of JudgeFolio minus JudgeFolio-1 is negative ($-$0.0122 to $-$0.0004), and the interval excludes zero at only 2 of these budgets. At $k=100$ it turns positive (+0.0048), not significant; at $k=200$ and the full pool it is +0.0154 and +0.0231, significant. Accuracy behaves the same way: for $k\ge100$ JudgeFolio is significantly higher by 0.19 to 0.53 percentage points (Appendix Figure~\ref{fig:C.12}). We suggest JudgeFolio-1 for $k\le50$, since it needs no numerical optimization and no correlation prior, and JudgeFolio for $k\ge100$. The training set shows the same: no stable ranking for $k\le100$, and JudgeFolio significantly higher for $k\ge200$ (Appendix Figure~\ref{fig:C.4}).

\subsection{Reference, Label Savings, and Item Selection}\label{sec:4.4}

\textbf{Reference portfolio.} We use the long-only tangency portfolio computed from all gold labels of the labeling pool. At the full pool JudgeFolio closes a median of 100\% of the gap between equal weights and this reference.

\textbf{JudgeFolio-1 needs fewer labels to match one-coin.} For each one-coin budget we find the smallest budget at which the median paired Sharpe difference of a method against one-coin is nonnegative (Appendix~\ref{sec:C.3}). To match one-coin at 10 labeled items, JudgeFolio-1 needs about 6.2 items, 38\% fewer. At one-coin budgets of 5, 10, 20, 25, and 50 items the saving is 38--47\%, with upper interval bounds below the one-coin budgets. The Sharpe gap is small but corresponds to about two fifths of the labels, because the one-coin curve rises slowly in this range (Figure~\ref{fig:2}a).

\textbf{Item selection.} With random instead of entropy selection, the number of budgets at which JudgeFolio is significantly above one-coin rises from 5 to 15 of 19. Random items are mostly items on which the judges agree, so one-coin, which relies on the labeled items alone, loses more (Appendix~\ref{sec:C.5}).

\subsection{Ablation and Robustness}\label{sec:4.5}

\begin{figure}[t]
\centering
\includegraphics[width=\columnwidth]{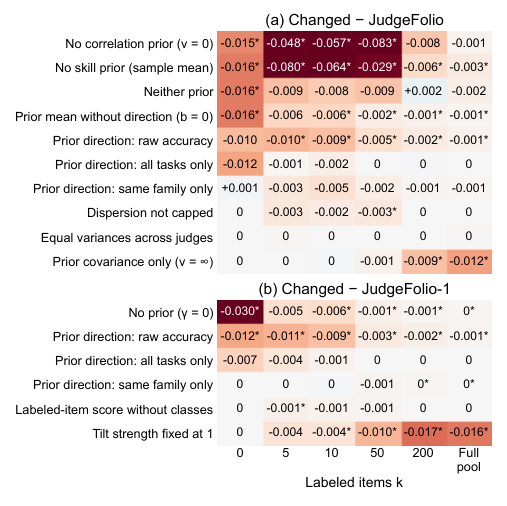}
\caption{Test-set ablation: Sharpe paired differences against the original method after one setting is changed (human-majority labels, medians over data sources; 6 of the 19 budgets). (a) Changes to JudgeFolio; (b) changes to JudgeFolio-1. * marks a family-clustered bootstrap 95\% interval that excludes zero.}\label{fig:3}
\end{figure}

\textbf{Ablation of the two priors.} Figure~\ref{fig:3} shows the Sharpe paired differences against the original method. Removing the correlation prior alone lowers Sharpe by up to 0.0834 (at $k=50$), removing the skill prior alone by up to 0.0805 (at $k=5$), and removing both by at most 0.0219 (at $k=2$). Without the skill prior the weights concentrate (effective number of judges 2.5 to 3.0); without the correlation prior they are almost uniform (27.4 to 30.0). With both priors removed the method is JudgeFolio (no prior), and JudgeFolio is higher by 0.0158 at $k=0$, significant. With labeled items the difference is significant at only 2 budgets, both positive; in accuracy it is never significant (medians $-$0.05 to +0.17 percentage points). On the training set JudgeFolio is significantly higher in Sharpe for all $k\le100$ (Appendix~\ref{sec:C.9}).

\textbf{Residual skill versus raw accuracy.} Using raw accuracy as the prior direction costs 0.0014 to 0.0112 across budgets, although raw accuracy has a higher alignment with true skill (test-task median 0.270 versus 0.111). A judge with high raw accuracy also agrees with the judges' majority vote more often on the test task. Without labeled items the raw direction therefore raises the mean return by 0.8\% and its standard deviation by 1.5\% relative to the residual direction (both significant), without a significant gain in Sharpe over equal weights. For JudgeFolio-1, fixing the tilt strength at 1 costs 0.0169 at $k=200$: the better the direction, the stronger the tilt should be (Proposition~\ref{prop:4}).

\textbf{Robustness.} With any one of the 21 families removed, the Sharpe paired difference of JudgeFolio against equal weights and against one-coin stays positive at every budget. Halving or doubling each of $b$, $\kappa_0$, and $\nu$ changes its Sharpe by at most 0.0086 (Appendix~\ref{sec:D.2} and \ref{sec:E.2}).

\subsection{Downstream Use: Evaluating Models with Aggregated Labels}\label{sec:4.6}

\textbf{More accurate aggregated labels also rank models better.} We hold out one judge at a time as the model under evaluation and aggregate the other 29 judges with the training priors recomputed without it. We report the Kendall rank correlation $\tau$ between the accuracy estimated from the aggregated labels and the true accuracy across the 30 judges (Appendix~\ref{sec:F}). The $\tau$ of equal-weight labels is 0.310. JudgeFolio has 0.388, 0.515, and 0.639 at $k=0$, $k=10$, and $k=100$, significantly above equal weights for $k\ge5$ and above one-coin for $k\ge50$. The accuracy gain of JudgeFolio over equal weights is less than 2 percentage points (Table~\ref{tab:1}b), yet $\tau$ roughly doubles at $k=100$.

\section{Conclusion}\label{sec:5}

This paper casts judge weighting as a portfolio problem and maximizes the Sharpe ratio. The objective is aligned with weighted-majority accuracy when the return distribution keeps its shape, and its denominator brings correlations among judges into the weights. The mean and covariance of judge returns are poorly estimated from a few labeled items, so JudgeFolio takes a training prior for each from the historical records of the same judges. The priors carry less weight as more items are labeled. On the 35 test tasks from new data sources, JudgeFolio and the closed-form JudgeFolio-1 have a positive median Sharpe gain over equal weights, one-coin, the best single judge, and Dawid--Skene at every labeling budget, and significantly so except against one-coin (JudgeFolio-1 significant at 17 of 19 budgets, JudgeFolio at 5). With no labeled items the gain comes from the priors. With 100 or more labeled items it comes mainly from the form of the weights. At the full pool JudgeFolio is 0.1006 higher in Sharpe than one-coin and 1.81 percentage points higher in weighted-majority accuracy. Giving the same skill prior to one-coin, stacking, and Dawid--Skene still yields a lower median Sharpe than JudgeFolio at every budget, so the prior alone does not account for the gain. Whether the priors align with a new task is unobservable at deployment, so we recommend labeling a few items: with 10 or more, the accuracy gain over equal weights is significant. We release the code, the 30 judges' per-item votes, and the gold labels whose licenses allow redistribution.

\section{Limitations and Outlook}\label{sec:6}

The training priors do not always align with a new task. Without labeled items, JudgeFolio is below equal weights in Sharpe on 5 of the 21 test families, and on the 13 data sources with negative prior alignment its accuracy is 0.60 percentage points lower. On the 14 data sources with one to four same-family training sources, JudgeFolio and JudgeFolio-1 are below one-coin in median Sharpe at $k=1$, 2, and 5 (Appendix~\ref{sec:D}). The theory also idealizes deployment: the propositions assume randomly sampled labeled items and a constant correlation, whereas items are selected by vote entropy and the combined covariance does not have constant correlation. The closed forms for the prior weight and the optimal tilt strength are therefore approximations. The correlation prior keeps only the average correlation; a pairwise prior is a next step. The test set was evaluated more than once during development (Appendix~\ref{sec:G.4}). A new task with no same-family training task and a new judge with no history are not evaluated, nor are vote-only methods that model judge correlations \citep{sun2024skillaggregation}. The tasks are judgment tasks whose gold labels require human annotation; generative evaluation is left for future work.

\label{pg:bodyend}

\section*{AI Use Statement}
Generative AI tools were used substantively throughout this work, under the direction of the authors. LLM-based coding agents assisted with the literature survey and with exploring and comparing candidate formulations of the method and designs of the experiments. All AI-assisted outputs were reviewed by the authors. Reported numbers are filled into the text, tables, and figures from stored result files by a build script that also checks the stated comparisons. The authors re-ran and spot-checked the experimental code and results. The authors checked the proofs step by step. Every reference was checked against its Crossref, arXiv, or publisher record. Separately, LLMs are the object of study: the 30 judges whose votes we aggregate are LLMs, and Section~\ref{sec:4.1} and Appendix~\ref{sec:G.1} describe the models, the inference settings, and the parsing of their answers. The authors take full responsibility for the content of the paper, including all claims, proofs, code, results, and references.

\section*{Impact Statement}
This paper presents work whose goal is to advance the field of Machine Learning. There are many potential societal consequences of our work, none which we feel must be specifically highlighted here.

\label{pg:statements}

\newpage
\appendix
\onecolumn
\counterwithin{figure}{section}
\counterwithin{table}{section}
\counterwithin{equation}{section}
\label{pg:appendix}
\FloatBarrier
\section{Proofs}\label{sec:A}

Notation follows \Sec \ref{sec:3}. $\mathrm{zs}$ standardizes across judges (population standard deviation), so a standardized vector satisfies $\sum_jx_j=0$ and $\|x\|^2=p$. Cross-sectional correlations and variances are population moments with judges as the samples; Proposition~\ref{prop:3} is stated under a cross-sectional joint normal model, and $\mathrm{IC}$ takes its population value.

\textbf{Relation to existing results.} The posterior mean of Proposition~\ref{prop:3} is the standard normal--normal conjugate result. Its prior weight is the precision weighting of two noisy signals \citep{bates1969combination} written with the reliability of $k$ items. It has the same structure as credibility theory, where the weight of the sample grows with the sample size \citep{buhlmann1967experience}, and as Black--Litterman, where views and equilibrium returns are combined by precision \citep{black1992global}. Lemma~\ref{lem:1} (ii) follows from the one-sided Chebyshev inequality. In the binary case without missing votes it is the same inequality as the C-bound for the majority vote in the PAC-Bayes literature, with the same proof \citep{lacasse2006pacbayes,germain2015risk}. Propositions~\ref{prop:1} and \ref{prop:2} are closed forms of the mean--variance tangency portfolio \citep{markowitz1952portfolio} under constant-correlation and single-factor covariances. The cutoff equation of Proposition~\ref{prop:2} is the equal-variance form of the cutoff-rate ranking rule under the constant correlation model \citep{elton1976simple}. Proposition~\ref{prop:4} has the same form as the forecasting rule of active management in which the size of a bet is proportional to the information coefficient \citep{grinold1994alpha}. The mean step of JudgeFolio belongs with Bayes--Stein shrinkage \citep{jorion1986bayes} and differs in the shrinkage target: a judge-specific mean given by the training prior, not a common mean. The covariance step combines a shrinkage estimate \citep{ledoit2004well} with a structured prior, the constant correlation model \citep{elton1973estimating} with a correlation coefficient taken from the training tasks. Proposition~\ref{prop:4} (i) uses only that Sharpe is linear in $\mu$ when the covariance is given, a direct consequence of Bayesian decision theory. Corollary~\ref{cor:1} restates for a judge panel the fact that a redundant asset does not change the return of the optimal portfolio.

\textbf{Formal verification.} The results of this appendix and the correspondence \eqref{eq:B.1} are formalized in Lean 4 \citep{demoura2021lean} with the Mathlib library \citep{mathlib2020lean}: Lemma~\ref{lem:1}, Propositions~\ref{prop:1}--\ref{prop:4}, Corollaries~\ref{cor:1} and \ref{cor:2}, and the information boundary. The Lean kernel checks every proof, and the proofs use only the three standard axioms of Lean and Mathlib (propositional extensionality, choice, and quotient soundness). The formal statements follow the conventions above and depart from the text in several places. For example, the information boundary is proved for a fixed vote matrix under the two gold labelings, without the distribution of the votes; \eqref{eq:A.9} is proved as the derivative at $\lambda=0$, without the bound on the remainder; and the case $\theta\ge\bar\mu$ at the end of the proof of Proposition~\ref{prop:2} is not formalized. The released code includes the Lean source, a table that maps each statement to its theorems, and the full list of these differences.

\subsection{Lemma 1}\label{sec:A.1}

\setcounter{lemma}{0}
\begin{lemma}[Sharpe and the weighted-majority error rate]\label{lem:1}
For any $w\in\Delta$ with $\sum_jw_jM_{ij}>0$ on every item, let $\mu_R,\sigma_R$ be the mean and population standard deviation of $R_i(w)$ across items, $\mathrm{SR}=\mu_R/\sigma_R$. Let $\varepsilon_i$ be the error probability of the weighted majority vote (ties broken uniformly) on item $i$, and $\varepsilon=\operatorname{mean}_i\varepsilon_i$. Let $h=\max_i(\tfrac12-1/K_i)$, which is 0 in the binary case.

\begin{enumerate}[label=(\roman*)]
\item Per-item sandwich: $\mathds{1}[R_i<0]\le \varepsilon_i\le\mathds{1}[R_i\le\tfrac12-1/K_i]$.
\item If $\mu_R>h$, then $\varepsilon\le\sigma_R^2/[\sigma_R^2+(\mu_R-h)^2]$; in the binary case, $\varepsilon\le1/(1+\mathrm{SR}^2)$.
\item In the binary case, let $Z_i=(R_i-\mu_R)/\sigma_R$ be the standardized return; then $\varepsilon=\Pr_i(Z_i<-\mathrm{SR})+\tfrac12\Pr_i(Z_i=-\mathrm{SR})$. Hence, if two weight vectors induce the same distribution of $Z_i$ across items, the one with the higher Sharpe ratio has an error rate no larger.
\end{enumerate}
\end{lemma}

Let $\chi_i$ be the share of the weighted valid votes on item $i$ that go to the gold label, so that $R_i(w)=\chi_i-1/K_i$.

\textbf{(i)} If $\chi_i>\tfrac12$, the gold label holds a strict majority of the weight, the weighted majority vote is correct, and $\varepsilon_i=0$. Hence $\varepsilon_i>0$ is possible only when $\chi_i\le\tfrac12$, that is, $R_i\le\tfrac12-1/K_i$, which gives the upper bound. If $\chi_i<1/K_i$, the remaining share $1-\chi_i>(K_i-1)/K_i$ is divided among $K_i-1$ labels, so some label has a share above $1/K_i>\chi_i$. The gold label is not the largest, $\varepsilon_i=1$, and the lower bound holds.

\textbf{(ii)} By (i), $\varepsilon_i\le\mathds{1}[R_i\le h]$; averaging over items gives $\varepsilon\le\operatorname{mean}_i\mathds{1}[R_i\le h]$, the fraction of items with $R_i\le h$. Treat the values $R_i$ as an empirical distribution and let $X$ be drawn uniformly from it. Its mean and population standard deviation are the $\mu_R$ and $\sigma_R$ of the Sharpe ratio. For $\mu_R>h$, the one-sided Chebyshev (Cantelli) inequality gives
\begin{equation}\label{eq:A.1}
\Pr(X\le h)=\Pr\big(X-\mu_R\le-(\mu_R-h)\big)\le\frac{\sigma_R^2}{\sigma_R^2+(\mu_R-h)^2}.
\end{equation}

The bound holds exactly for the empirical distribution and needs neither independence nor a large sample. In the binary case $h=0$ and the bound becomes $1/(1+\mathrm{SR}^2)$.

\textbf{(iii)} In the binary case $\tfrac12-1/K_i=0$, and (i) gives $\varepsilon_i=\mathds{1}[R_i<0]+\tfrac12\mathds{1}[R_i=0]$ (at $R_i=0$ the two labels tie and the tie is broken uniformly). $R_i<0$ is equivalent to $Z_i<-\mathrm{SR}$, and $R_i=0$ to $Z_i=-\mathrm{SR}$; averaging over items gives $\varepsilon=G(-\mathrm{SR})$ with $G(x)=\Pr(Z<x)+\tfrac12\Pr(Z=x)$. For $x_1<x_2$, $G(x_1)\le\Pr(Z\le x_1)\le\Pr(Z<x_2)\le G(x_2)$, so $G$ is nondecreasing, and for a fixed distribution of $Z$ the error rate $\varepsilon$ is nonincreasing in SR. \hfill$\blacksquare$

\subsection{Proofs of Propositions 1 and 2}\label{sec:A.2}

\begin{figure}[!htbp]
\centering
\includegraphics[width=\textwidth]{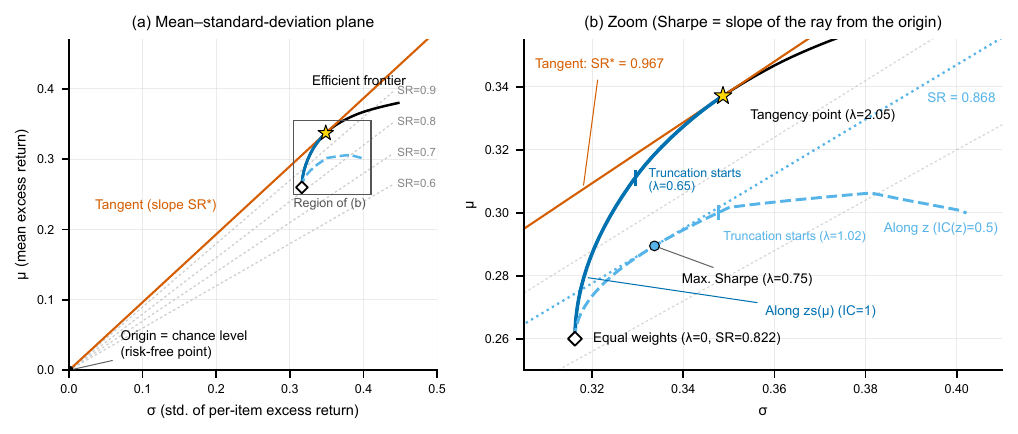}
\caption{Tangency portfolio and truncated tilt (synthetic example): $p=6$, $\mu=(0.14, 0.20, 0.24, 0.28, 0.32, 0.38)$, $\sigma^2=0.2$, $\rho=0.4$. (a) Mean--standard-deviation plane: long-only efficient frontier (black), tangent from the origin (red), and an equal-Sharpe ray (gray dashed). (b) Zoom: equal weights (diamond), tangency point (star), the truncated tilt along the true skill direction $\mathrm{zs}(\mu)$ (dark blue, $\mathrm{IC}=1$), and the truncated tilt along an estimated direction $z$ with $\mathrm{IC}(z)=0.5$ (light blue dashed; the dot marks its maximum-Sharpe point, and the short vertical stroke marks where truncation starts).}\label{fig:A.1}
\end{figure}

Figure~\ref{fig:A.1} works through a synthetic example in the setting of Propositions~\ref{prop:1} and \ref{prop:2}, with equal variances and a constant correlation: the tangency portfolio on the mean--standard-deviation plane and the truncated tilts. The schematic in Figure~\ref{fig:1} instead gives each judge the variance of a binary task. A judge with mean excess return $\mu_j$ then has accuracy $\mu_j+1/2$ and variance $1/4-\mu_j^2$, so the single judges lie on an arc. The six judges of Figure~\ref{fig:1} have accuracies 0.60, 0.68, 0.75, 0.80, 0.84, and 0.86, with $\rho=0.4$.

\textbf{Tangency portfolio without the nonnegativity constraint.} By Cauchy--Schwarz, $(w^\top\mu)^2=\big((\Sigma^{1/2}w)^\top(\Sigma^{-1/2}\mu)\big)^2\le(w^\top\Sigma w)(\mu^\top\Sigma^{-1}\mu)$, with equality if and only if $w\propto\Sigma^{-1}\mu$; hence $(\mathrm{SR}^{*})^2=\mu^\top\Sigma^{-1}\mu$.

\textbf{Proposition~\ref{prop:1}.} Under constant correlation, $\Sigma^{-1}=\frac{1}{\sigma^2(1-\rho)}\big[I-\frac{\rho}{1-\rho+p\rho}\mathbf 1\mathbf 1^\top\big]$, so $\Sigma^{-1}\mu\propto\mu-\frac{p\rho\bar\mu}{1-\rho+p\rho}\mathbf 1=\frac{\bar\mu(1-\rho)}{1-\rho+p\rho}\mathbf 1+\sigma_\mu\mathrm{zs}(\mu)$. Since $\sum_j\mathrm{zs}(\mu)_j=0$, dividing by $p\bar\mu(1-\rho)/(1-\rho+p\rho)$ normalizes the weights and gives $w^{*}=\frac1p[\mathbf 1+\lambda^{*}\mathrm{zs}(\mu)]$. Using $\mu^\top\mu=p\bar\mu^2+p\sigma_\mu^2$,
\begin{equation}\label{eq:A.2}
\begin{aligned} \mu^\top\Sigma^{-1}\mu&=\frac{1}{\sigma^2(1-\rho)}\Big[p\sigma_\mu^2+\frac{p\bar\mu^2(1-\rho)}{1-\rho+p\rho}\Big],\\[4pt] \mathrm{SR}(w_{\mathrm{EQ}})^2&=\frac{p\bar\mu^2}{\sigma^2(1-\rho+p\rho)}, \end{aligned}
\end{equation}
and the difference is $p\sigma_\mu^2/[\sigma^2(1-\rho)]$, the gain of the tangency portfolio over equal weights in squared Sharpe. The long-only feasible set is a subset of the unconstrained one, so its maximum Sharpe is no larger, and this difference is an upper limit on the long-only gain. \hfill$\blacksquare$

\textbf{Proposition~\ref{prop:2}.} We first derive the result under a single-factor covariance $\Sigma=\sigma_f^2\,\ell\ell^\top+\operatorname{diag}(d)$ ($\ell>0$, $d>0$), of which constant correlation is a special case. Assume at least one $\mu_j>0$. With $\omega=w/(w^\top\mu)$ (the Charnes--Cooper transformation), maximizing Sharpe becomes the convex quadratic program $\min_\omega\omega^\top\Sigma\omega$ subject to $\mu^\top\omega=1$ and $\omega\ge0$. The KKT conditions are $2\Sigma\omega-\zeta\mu-\delta=0$, $\delta\ge0$, $\delta_j\omega_j=0$; multiplying on the left by $\omega^\top$ gives $\zeta=2\omega^\top\Sigma\omega>0$. Let $\theta=2\sigma_f^2\,\ell^\top\omega/\zeta$. The $j$-th component of the KKT conditions is $2d_j\omega_j=\zeta(\mu_j-\theta\ell_j)+\delta_j$: if $\omega_j>0$ then $\delta_j=0$, and if $\omega_j=0$ then $\zeta(\mu_j-\theta\ell_j)=-\delta_j\le0$. Therefore $\omega_j=\zeta\max(\mu_j-\theta\ell_j,0)/(2d_j)$, that is, $w_j\propto\max(\mu_j-\theta\ell_j,0)/d_j$: the return explained by the common factor is deducted first, and a judge whose remainder is not positive receives no weight. Substituting $\omega_j$ into the definition of $\theta$ gives $\theta=\sigma_f^2\sum_j\ell_j\max(\mu_j-\theta\ell_j,0)/d_j$; the left side minus the right side is strictly increasing in $\theta$, so the root is unique. A KKT point of a convex problem is optimal.

Constant correlation corresponds to $\ell=\mathbf 1$, $\sigma_f^2=\sigma^2\rho$, and $d_j=\sigma^2(1-\rho)$, which gives $w_j\propto\max(\mu_j-\theta,0)$ and $\theta=\frac{\rho}{1-\rho}\sum_j\max(\mu_j-\theta,0)$. Moreover, $\max(1+\lambda\,\mathrm{zs}(\mu)_j,0)=\frac{\lambda}{\sigma_\mu}\max\big(\mu_j-(\bar\mu-\sigma_\mu/\lambda),0\big)$, which after normalization equals $\max(\mu_j-\theta,0)$ when $\theta=\bar\mu-\sigma_\mu/\lambda$; $\lambda>0$ requires $\theta<\bar\mu$, in which case $\lambda=\sigma_\mu/(\bar\mu-\theta)$. When $\theta\ge\bar\mu$, only judges with $\mu_j>\theta$ receive weight, and this portfolio is on the tilt line only in the degenerate case where all judges with $\mu_j\ge\bar\mu$ share one value of $\mu_j$ (for instance a single judge above the mean). \hfill$\blacksquare$

\textbf{Numerical check.} On 2,550 random instances ($p\in\{5,10,30\}$), the unconstrained and long-only tangency portfolios, the single-factor and constant-correlation closed forms, and $\lambda_{\mathrm{opt}}$ of Proposition~\ref{prop:4} (ii) were compared with numerical optimization. The relative difference in Sharpe is at most $1.4\times10^{-13}$.

\subsection{Proposition 3 and Corollary 2}\label{sec:A.3}

Judges are treated as cross-sectional samples; for an unstandardized vector $x$, $\mathrm{IC}(x)$ means the IC of $\mathrm{zs}(x)$, and $m$ and $s$ in the propositions are $\bar\mu$ and $\sigma_\mu$.

\setcounter{proposition}{2}
\begin{proposition}[mean: posterior mean and its precision]\label{prop:3}
Assumptions: (A1) cross-sectional normal model: $\mu_j=m+s\,z^{*}_j$, $\hat g_j=b\,z^{*}_j+\sqrt{1-b^2}\,u_j$, $\hat\mu_j=\mu_j+\xi_j$, where $z^{*}_j,u_j\sim N(0,1)$ and $\xi_j\sim N(0,v_j)$ are independent, and $b\in(-1,1)$; (A2) labeled items are a random sample, judges have equal noise variance, $v_j\equiv v=\kappa_0s^2/k$. Let $P(r)=r^2/(1-r^2)$ be the precision of a signal with IC $r$.

\begin{enumerate}[label=(\roman*)]
\item Under (A1), $\tilde\mu_j=\mathbb E[\mu_j\mid\hat\mu_j,\hat g_j]$ in \eqref{eq:8} is the minimum mean squared error estimate; the prior weight is $v_j/(v_j+v_0)$.
\item Under (A1), $\tilde\mu$ has cross-sectional mean $m$ and standard deviation $\mathrm{IC}(\tilde\mu)\cdot s$.
\item With (A2) in addition, the labeled-item sample mean $\hat\mu$ has IC $a=\sqrt{\psi_k}$, $\psi_k=k/(k+\kappa_0)$, and the prior direction $\hat g$ has IC $b$. The IC of $\tilde\mu$ satisfies $P\big(\mathrm{IC}(\tilde\mu)\big)=P(a)+P(b)$, the maximum over all linear combinations of $\hat\mu$ and $\hat g$. The prior weight is $\kappa_m/(k+\kappa_m)$, $\kappa_m=\kappa_0/(1-b^2)$, decreasing in $k$.
\end{enumerate}
\end{proposition}

We first prove Proposition~\ref{prop:3} (i) and (ii). The combined direction of JudgeFolio-1, \eqref{eq:11} and \eqref{eq:12}, is a direct consequence of Proposition~\ref{prop:3} (i) when judges have equal noise, and we state it as Corollary~\ref{cor:2}. The proof of Proposition~\ref{prop:3} (iii) uses it and follows the corollary. (A2) sets the noise variance to the model value $\kappa_0s^2/k$. JudgeFolio evaluates \eqref{eq:8} with the marginal Bernoulli variance instead, so (iii) describes the level $m$ of \eqref{eq:B.4} and JudgeFolio-1, not the prior weight of \eqref{eq:8} as implemented (Appendix~\ref{sec:B.3}).

\textbf{Proposition~\ref{prop:3} (i).} By (A1), $(z^{*}_j,\hat g_j)$ is jointly normal with unit variances and correlation $b$, so $z^{*}_j\mid\hat g_j\sim N\big(b\,\hat g_j,\ 1-b^2\big)$ and $\mu_j\mid\hat g_j\sim N\big(m+s\,b\,\hat g_j,\ s^2(1-b^2)\big)=N(\mu^0_j,v_0)$, which is \eqref{eq:7}. $\hat\mu_j=\mu_j+\xi_j$ is an unbiased observation of $\mu_j$ whose noise $\xi_j\sim N(0,v_j)$ is independent of the other quantities. Normal--normal conjugacy gives
\begin{equation}\label{eq:A.3}
\mathbb E[\mu_j\mid\hat\mu_j,\hat g_j]=\frac{\hat\mu_j/v_j+\mu^0_j/v_0}{1/v_j+1/v_0},
\end{equation}
which is \eqref{eq:8}, with the weight of $\mu^0_j$ equal to $(1/v_0)/(1/v_j+1/v_0)=v_j/(v_j+v_0)$. The conditional expectation minimizes the mean squared error over all measurable functions. \hfill$\blacksquare$

\textbf{Proposition~\ref{prop:3} (ii).} By (i), $\tilde\mu_j$ is the conditional expectation of $\mu_j$. By the law of total expectation, $\mathbb E\tilde\mu_j=\mathbb E\mu_j=m$ and $\mathrm{Cov}(\tilde\mu_j,\mu_j)=\mathrm{Var}(\tilde\mu_j)$. Every judge has expectation $m$, so both equalities also hold for the population moments across judges, and the $v_j$ may differ. Therefore $\mathrm{corr}(\tilde\mu,\mu)=\mathrm{Var}(\tilde\mu)/[\operatorname{sd}(\tilde\mu)\,s]=\operatorname{sd}(\tilde\mu)/s$, that is, $\operatorname{sd}(\tilde\mu)=\mathrm{IC}(\tilde\mu)\cdot s$. \hfill$\blacksquare$

\setcounter{corollary}{1}
\begin{corollary}[combined direction of JudgeFolio-1]\label{cor:2}
Under (A1) and (A2), let $z_S$ be $\hat\mu$ standardized by its model moments, $z_S=(\hat\mu-m\mathbf 1)/(s\sqrt{1+\kappa_0/k})$, and let $a=\sqrt{\psi_k}$ be its IC.

\begin{enumerate}[label=(\roman*)]
\item $\tilde\mu-m\mathbf 1\propto z_S+\gamma(k)\,\hat g$, with $\gamma(k)$ as in \eqref{eq:12}.
\item $z(\gamma)=\mathrm{zs}(z_S+\gamma\hat g)$ satisfies $\mathrm{IC}\big(z(\gamma)\big)=\dfrac{a+\gamma b}{\sqrt{1+\gamma^2+2\gamma ab}}$, which attains its unique maximum at $\gamma=\gamma(k)$.
\item For $b\ne0$, $|\gamma(k)|$ decreases monotonically in $k$, with elasticity $-\mathrm{d}\ln|\gamma|/\mathrm{d}\ln k=(1+\psi_k)/2\in(\tfrac12,1)$: $|\gamma|\propto k^{-1/2}$ for small $k$ and $|\gamma|\propto k^{-1}$ for large $k$.
\end{enumerate}
\end{corollary}

\begin{figure}[!htbp]
\centering
\includegraphics[width=\textwidth]{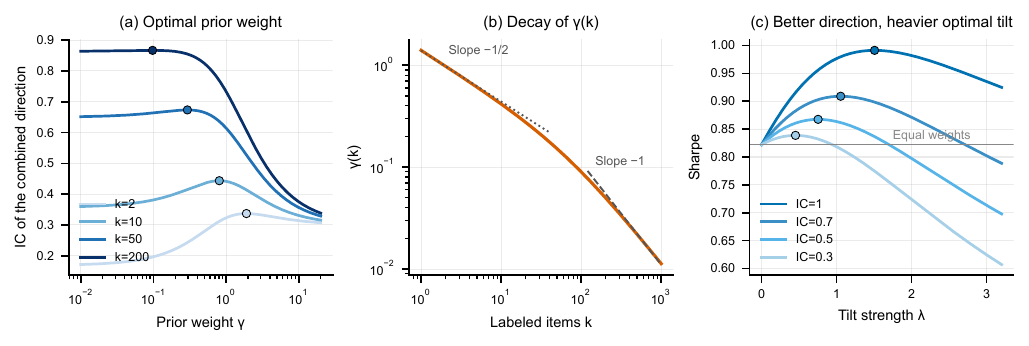}
\caption{Illustration of Corollary~\ref{cor:2} and Proposition~\ref{prop:4} (synthetic parameters). (a) IC of the combined direction as a function of the prior weight $\gamma$, with $b=0.3$, $\kappa_0=68.41$, and four curves for $k=2,10,50,200$; the dots mark the respective $\gamma(k)$. (b) $\gamma(k)$ from \eqref{eq:12} (log--log axes; $b=0.166$, $\kappa_0=68.41$); the dotted and dashed lines are reference slopes of $-$1/2 and $-$1. (c) Sharpe along the line $w=(\mathbf 1+\lambda z)/p$ on the example of Figure~\ref{fig:A.1}, with $\mathrm{IC}(z)$ set to 1, 0.7, 0.5, and 0.3. The dots mark the respective $\lambda_{\mathrm{opt}}=a\lambda^{*}$, and the gray line is equal weights.}\label{fig:A.2}
\end{figure}

Corollary~\ref{cor:2} applies Proposition~\ref{prop:3} to JudgeFolio-1: with equal noise across judges, the direction of the posterior mean is the combined direction of \eqref{eq:11}, and the prior weight $\gamma(k)$ maximizes its IC. Figure~\ref{fig:A.2}a shows this. For each $k$, the IC of the combined direction rises and then falls in $\gamma$, and the peak is at $\gamma(k)$. As $k$ grows from 2 to 50 the peak moves left from $\gamma\approx2$ to $\gamma\approx0.3$, and the whole curve rises because the labeled items themselves become more accurate. Figure~\ref{fig:A.2}b shows how fast $\gamma(k)$ decays: with fewer than about $\kappa_0$ labeled items the prior weight falls as $1/\sqrt k$, and beyond about $\kappa_0$ items it falls as $1/k$. The sign of the prior alignment decides whether the prior helps: for $b<0$, $\gamma(k)<0$, and tilting along the prior in the positive direction is harmful.

\textbf{Corollary~\ref{cor:2} (i).} By (A2), $v_j\equiv v=\kappa_0s^2/k$. Substituting $\hat\mu-m\mathbf 1=s\sqrt{1+\kappa_0/k}\;z_S$ and $\mu^0-m\mathbf 1=s\,b\,\hat g$ into \eqref{eq:8}, the numerator of $\tilde\mu-m\mathbf 1$ is
\begin{equation}\label{eq:A.4}
\frac{s\sqrt{1+\kappa_0/k}}{\kappa_0s^2/k}\,z_S+\frac{s\,b}{s^2(1-b^2)}\,\hat g=\frac1s\left[\frac{\sqrt{k(k+\kappa_0)}}{\kappa_0}\,z_S+\frac{b}{1-b^2}\,\hat g\right],
\end{equation}
and the denominator $1/v+1/v_0$ is positive and the same for all judges. Factoring out the coefficient of $z_S$, $\tilde\mu-m\mathbf 1\propto z_S+\dfrac{b}{1-b^2}\cdot\dfrac{\kappa_0}{\sqrt{k(k+\kappa_0)}}\,\hat g=z_S+\gamma(k)\,\hat g$, with a positive constant of proportionality. \hfill$\blacksquare$

\textbf{Corollary~\ref{cor:2} (ii).} By (A1) and (A2), $\hat\mu_j-m=s\,z^{*}_j+\xi_j$ has variance $s^2(1+\kappa_0/k)$, so $z_S=a\,z^{*}+\sqrt{1-a^2}\,u'$, where $a=1/\sqrt{1+\kappa_0/k}=\sqrt{\psi_k}$ and $u'=\xi/\sqrt v$ is standard normal noise independent of $z^{*}$ and $u$. Then $\mathrm{Var}(z_S)=\mathrm{Var}(\hat g)=1$, $\mathrm{Cov}(z_S,\hat g)=ab$, $\mathrm{Cov}(z_S,z^{*})=a$, and $\mathrm{Cov}(\hat g,z^{*})=b$. Standardization does not change correlations, so
\begin{equation}\label{eq:A.5}
\mathrm{IC}\big(z(\gamma)\big)=\mathrm{corr}(z_S+\gamma\hat g,\,z^{*})=\frac{a+\gamma b}{\sqrt{1+\gamma^2+2\gamma ab}}.
\end{equation}

Among all linear combinations of $z_S$ and $\hat g$, the one most correlated with $z^{*}$ is the least-squares regression of $z^{*}$ on the two. Correlation is invariant to positive scaling, and least squares minimizes the residual variance, which is equivalent to maximizing the squared correlation. Under joint normality the regression is the conditional expectation $\mathbb E[z^{*}\mid z_S,\hat g]$. Write $x_S=z_S/a$ and $x_g=\hat g/b$; these are independent unbiased measurements of $z^{*}$ with noise variances $(1-a^2)/a^2$ and $(1-b^2)/b^2$, that is, precisions $P(a)$ and $P(b)$, and the prior $z^{*}\sim N(0,1)$ has precision 1. Normal--normal conjugacy gives
\begin{equation}\label{eq:A.6}
\mathbb E[z^{*}\mid z_S,\hat g]=\frac{P(a)\,x_S+P(b)\,x_g}{1+P(a)+P(b)}\;\propto\;\frac{a}{1-a^2}\,z_S+\frac{b}{1-b^2}\,\hat g,
\end{equation}
so the coefficient ratio of the optimal combination $z_S+\gamma^{*}\hat g$ is $\gamma^{*}=\dfrac{b/(1-b^2)}{a/(1-a^2)}$. With $a^2=\psi_k$, $\dfrac{a}{1-a^2}=\sqrt{\dfrac{k}{k+\kappa_0}}\cdot\dfrac{k+\kappa_0}{\kappa_0}=\dfrac{\sqrt{k(k+\kappa_0)}}{\kappa_0}$, hence $\gamma^{*}=\gamma(k)$, the same weight that (i) obtains from the posterior mean. Uniqueness: the derivative of $\mathrm{IC}(z(\gamma))^2$ in $\gamma$ has numerator $2(a+\gamma b)\big[b(1-a^2)-\gamma a(1-b^2)\big]$. On the side where $a+\gamma b>0$ it changes sign only at $\gamma^{*}$, from positive to negative; on the other side $a+\gamma b\le0$, the IC is not positive and cannot be the maximum. \hfill$\blacksquare$

\textbf{Corollary~\ref{cor:2} (iii).} $\ln|\gamma(k)|=\mathrm{const}-\tfrac12\ln k-\tfrac12\ln(k+\kappa_0)$, so $-\dfrac{\mathrm d\ln|\gamma|}{\mathrm d\ln k}=\tfrac12+\tfrac12\cdot\dfrac{k}{k+\kappa_0}=\dfrac{1+\psi_k}{2}\in(\tfrac12,1)$, which is positive, and $|\gamma(k)|$ decreases monotonically. For $k\ll\kappa_0$, $\psi_k\to0$ and $|\gamma|\propto k^{-1/2}$; for $k\gg\kappa_0$, $\psi_k\to1$ and $|\gamma|\propto k^{-1}$. \hfill$\blacksquare$

\textbf{Proposition~\ref{prop:3} (iii).} $z_S$ is a positive affine transformation of $\hat\mu$, so the IC of $\hat\mu$ is $a=\sqrt{\psi_k}$; by (A1), the IC of $\hat g$ is $b$. By Corollary~\ref{cor:2} (i), $\tilde\mu$ and $z_S+\gamma(k)\hat g$ differ only by a positive affine transformation. By the proof of Corollary~\ref{cor:2} (ii), this combination is proportional to the conditional expectation $\mathbb E[z^{*}\mid z_S,\hat g]$ and has the largest IC among all linear combinations of $\hat\mu$ and $\hat g$. The posterior precision of the conditional expectation is $1+P(a)+P(b)$, so $\mathrm{IC}(\tilde\mu)^2=1-1/(1+P(a)+P(b))$, that is, $P\big(\mathrm{IC}(\tilde\mu)\big)=P(a)+P(b)$. By (i), the prior weight is $v/(v+v_0)=\kappa_0/[\kappa_0+k(1-b^2)]=\kappa_m/(k+\kappa_m)$, decreasing in $k$. \hfill$\blacksquare$

\subsection{Proposition 4}\label{sec:A.4}

\setcounter{proposition}{3}
\begin{proposition}[weights: the tangency portfolio under the posterior mean]\label{prop:4}
Assume full validity and $\bar\mu>0$.

\begin{enumerate}[label=(\roman*)]
\item Let $\Sigma$ be given. For any $w\in\Delta$, $\mathbb E[\mathrm{SR}(w)\mid\hat\mu,\hat g]=w^\top\mathbb E[\mu\mid\hat\mu,\hat g]\big/\sqrt{w^\top\Sigma w}$. Under (A1) with the triples $(z^{*}_j,u_j,\xi_j)$ independent across judges, $\mathbb E[\mu\mid\hat\mu,\hat g]=\tilde\mu$, so the weights of \eqref{eq:10} with $\tilde\Sigma=\Sigma$ maximize the posterior expected Sharpe over $\Delta$.
\item Let $\Sigma$ have equal variances and a constant correlation, $z$ standardized, and $\mathrm{IC}(z)=a>0$. On the line $w(\lambda)=(\mathbf 1+\lambda z)/p$, Sharpe is maximized at $\lambda_{\mathrm{opt}}=a\,\lambda^{*}$, and $\mathrm{SR}(w(\lambda_{\mathrm{opt}}))^2-\mathrm{SR}(w_{\mathrm{EQ}})^2=a^2\cdot p\sigma_\mu^2/[\sigma^2(1-\rho)]$, the $a^2$ fraction of the gain of the tangency portfolio in Proposition~\ref{prop:1} over equal weights (Appendix~\ref{sec:A.2}). For $z=\mathrm{zs}(\tilde\mu)$ and $a=\mathrm{IC}(\tilde\mu)$, the unconstrained tangency portfolio under $(\tilde\mu,\Sigma)$ is exactly this point (by Proposition~\ref{prop:3} (ii), with population moments across judges). If $a\lambda^{*}\le\lambda_c=1/\max_j(-z_j)$, it is also the long-only tangency portfolio.
\end{enumerate}
\end{proposition}

\textbf{(i)} Under full validity, $\mathrm{SR}(w)=w^\top\mu/\sqrt{w^\top\Sigma w}$ (\Sec \ref{sec:3.1}). With $\Sigma$ given, the denominator does not depend on $\mu$ and the numerator is linear in $\mu$, so $\mathbb E[\mathrm{SR}(w)\mid\hat\mu,\hat g]=w^\top\mathbb E[\mu\mid\hat\mu,\hat g]/\sqrt{w^\top\Sigma w}$. When judges are mutually independent under (A1), the conditional distribution of $\mu_j$ given all the data depends only on $(\hat\mu_j,\hat g_j)$, and by Proposition~\ref{prop:3} (i), $\mathbb E[\mu_j\mid\hat\mu,\hat g]=\tilde\mu_j$. The posterior expected Sharpe therefore equals $w^\top\tilde\mu/\sqrt{w^\top\Sigma w}$, and its maximizer over $\Delta$ is the long-only tangency portfolio under $(\tilde\mu,\Sigma)$, that is, \eqref{eq:10} with $\tilde\Sigma=\Sigma$. \hfill$\blacksquare$

\textbf{(ii)} Since $\sum_jz_j=0$, the weights of $w(\lambda)=(\mathbf 1+\lambda z)/p$ sum to 1. Under full validity, $w(\lambda)^\top\mu=\bar\mu+\frac{\lambda}{p}\sum_jz_j(\mu_j-\bar\mu)=\bar\mu+\lambda\sigma_\mu\,\mathrm{IC}(z)=\bar\mu+\lambda a\sigma_\mu$. Under constant correlation, $\Sigma z=\sigma^2(1-\rho)\,z$, so $\mathbf 1^\top\Sigma z=0$, $z^\top\Sigma z=p\sigma^2(1-\rho)$, and $w(\lambda)^\top\Sigma\,w(\lambda)=\frac{\sigma^2}{p}\big[(1-\rho+p\rho)+(1-\rho)\lambda^2\big]$. Hence
\begin{equation}\label{eq:A.7}
\mathrm{SR}(w(\lambda))^2=\frac{p}{\sigma^2}\cdot\frac{(\bar\mu+a\sigma_\mu\lambda)^2}{(1-\rho+p\rho)+(1-\rho)\lambda^2}.
\end{equation}

The derivative in $\lambda$ has numerator $2(\bar\mu+a\sigma_\mu\lambda)\big[a\sigma_\mu(1-\rho+p\rho)-\bar\mu(1-\rho)\lambda\big]$. On the side where $\bar\mu+a\sigma_\mu\lambda>0$, it changes sign only at $\lambda_{\mathrm{opt}}=a\sigma_\mu(1-\rho+p\rho)/[\bar\mu(1-\rho)]=a\lambda^{*}$, from positive to negative; on the other side $w(\lambda)^\top\mu\le0$ and Sharpe is not positive. Sharpe is therefore maximized at $\lambda_{\mathrm{opt}}$, where
\begin{equation}\label{eq:A.8}
\mathrm{SR}(w(\lambda_{\mathrm{opt}}))^2=\frac{p\bar\mu^2}{\sigma^2(1-\rho+p\rho)}+\frac{a^2p\sigma_\mu^2}{\sigma^2(1-\rho)}=\mathrm{SR}(w_{\mathrm{EQ}})^2+a^2\cdot\frac{p\sigma_\mu^2}{\sigma^2(1-\rho)}.
\end{equation}

If $a\lambda^{*}\le\lambda_c$, then $1+\lambda_{\mathrm{opt}}z_j\ge0$ for all $j$, the weights of $w(\lambda_{\mathrm{opt}})$ are nonnegative, truncation is inactive, and the point lies on the truncated-tilt path. \hfill$\blacksquare$

\textbf{Tilt strength of the posterior mean in (ii).} By Proposition~\ref{prop:3} (ii), $\tilde\mu$ has cross-sectional mean $\bar\mu$ and cross-sectional standard deviation $a\sigma_\mu$, with $a=\mathrm{IC}(\tilde\mu)$. By Proposition~\ref{prop:1}, the unconstrained tangency portfolio under $(\tilde\mu,\Sigma)$ is a tilt along $\mathrm{zs}(\tilde\mu)$ with strength $a\sigma_\mu(1-\rho+p\rho)/[\bar\mu(1-\rho)]=a\lambda^{*}$, the same as $\lambda_{\mathrm{opt}}$ above. When $a\lambda^{*}\le\lambda_c$ its weights are nonnegative and lie in $\Delta$, so it is also the long-only tangency portfolio. \hfill$\blacksquare$

\textbf{Remark (general covariance).} When $\Sigma$ does not have constant correlation, $\mathbf 1^\top\Sigma z$ is in general nonzero. Let $\sigma_{\mathrm{EQ}}^2=\mathbf 1^\top\Sigma\mathbf 1/p^2$ be the across-item variance of the equal-weight portfolio return. A first-order expansion of $w(\lambda)^\top\Sigma\,w(\lambda)=\sigma_{\mathrm{EQ}}^2+2\lambda\,\mathbf 1^\top\Sigma z/p^2+O(\lambda^2)$ gives, for $0\le\lambda\le\lambda_c$,
\begin{equation}\label{eq:A.9}
\mathrm{SR}(w(\lambda))-\mathrm{SR}(w_{\mathrm{EQ}})=\frac{\lambda}{\sigma_{\mathrm{EQ}}}\Big[\sigma_\mu\,\mathrm{IC}(z)-\bar\mu\,\frac{\mathbf 1^\top\Sigma z}{\mathbf 1^\top\Sigma\mathbf 1}\Big]+O(\lambda^2).
\end{equation}

The second term in the brackets is $\bar\mu$ times the regression coefficient of the return of the tilt component on the return of the equal-weight portfolio. Along any direction the first-order gain increases with the IC of the direction. Under constant correlation the second term is 0 and the gain has the sign of the IC, so tilting along a direction negatively correlated with true skill is worse than equal weights (by \eqref{eq:A.7}, at every $\lambda>0$ on the line $w(\lambda)$; once negative weights are truncated to 0 the weights leave that line, and this need not hold). When the direction moves with the equal-weight portfolio return, the second term is positive and offsets part of the gain. This term is the reason \Sec \ref{sec:3.4} transfers only residual skill (measurements in Appendix~\ref{sec:E.1}).

\subsection{Corollary 1 and the Information Boundary Without Labeled Items}\label{sec:A.5}

\setcounter{corollary}{0}
\begin{corollary}[duplicate judges]\label{cor:1}
Assume full validity and a positive definite $\Sigma$; let $w^{*}$ be the long-only tangency portfolio under $(\mu,\Sigma)$, with $\mathrm{SR}(w^{*})>0$. Add a $(p+1)$-th judge whose return equals that of judge $j$ on every item. Then the Sharpe-maximizing weights on the new panel are exactly the vectors $w'$ with $w'_j+w'_{p+1}=w^{*}_j$ and $w'_l=w^{*}_l$ ($l\ne j$). The per-item return and the Sharpe ratio of the portfolio are unchanged. The solution that is symmetric in judge $j$ and its duplicate splits $w^{*}_j$ equally between the two.
\end{corollary}

Corollary~\ref{cor:1} describes how the Sharpe objective treats a repeated opinion: a duplicate judge brings no new information, and the tangency portfolio gives it no additional weight. Rules based only on each judge's own score lack this property. Equal weights, one-coin, and JudgeFolio-1 give two judges with the same score the same weight, so one opinion is counted twice. How close JudgeFolio comes depends on where its covariance comes from. The correlation prior holds a single average correlation. At $k=0$ the correlation between the duplicate and the original is therefore taken to be $\rho_E$ instead of 1, and the duplicate still receives a share of its own. As items are labeled, the weight $k/(\nu+k)$ of the labeled-item covariance in $\tilde\Sigma$ grows, and the combined weight of the pair approaches the original single share. The corollary holds for a given mean and covariance and does not involve estimation.

\textbf{Proof of Corollary~\ref{cor:1}.} Let $w'\in\Delta_{p+1}$ be weights on the new panel. Merge the weight of the duplicate into judge $j$: $\Pi(w')_j=w'_j+w'_{p+1}$ and $\Pi(w')_l=w'_l$ ($l\ne j$). Then $\Pi(w')\in\Delta_p$, and $\Pi$ maps $\Delta_{p+1}$ onto $\Delta_p$. The duplicate has the same return as judge $j$ on every item, so for every item $R_i(w')=\sum_{l\le p}w'_l\,r_{il}+w'_{p+1}\,r_{ij}=R_i(\Pi(w'))$, and hence $\mathrm{SR}(w')=\mathrm{SR}(\Pi(w'))$. The maximum Sharpe on the new panel therefore equals $\mathrm{SR}(w^{*})$, and $w'$ attains it if and only if $\Pi(w')$ is a maximizer on the original panel. When $\Sigma$ is positive definite and $\mathrm{SR}(w^{*})>0$, the convex quadratic program of Appendix~\ref{sec:A.2} is strictly convex and the maximizer on the original panel is unique, so $\Pi(w')=w^{*}$. Among the $w'$ that satisfy this condition, $w'_j=w'_{p+1}=w^{*}_j/2$ is the one symmetric in judge $j$ and its duplicate. \hfill$\blacksquare$

\textbf{Information boundary (\Sec \ref{sec:3.7}).} Statement: let $k=0$, place no restriction on the dependence among judges, and let the weighting rule depend only on the joint distribution of the votes. Then there exist two models with identical vote distributions and two groups of judges such that any weighting rule with positive weight on both groups strictly beats equal weights under at most one model. If it strictly beats equal weights under one, it is strictly worse than equal weights under the other.

Proof: take $p$ even and split the judges into two groups $A$ and $B$ of equal size. On item $i$ every judge in $A$ votes $V^A_i$ and every judge in $B$ votes $V^B_i$, where $V^A_i$ and $V^B_i$ are independent and uniform over $K\ge2$ labels, with full validity. Model 1 sets $y_i=V^A_i$, and model 2 sets $y_i=V^B_i$. The vote matrix has the same distribution under both models (the votes are generated without reference to the gold labels), so any vote-only rule returns the same weights on the same vote matrix. Write $W_A=\sum_{j\in A}w_j$ and $W_B=1-W_A$, and assume $W_A,W_B>0$.

Fix a vote matrix. Let $q=\operatorname{mean}_i\mathds{1}[V^A_i=V^B_i]\in(0,1)$ be the fraction of items on which the two groups agree, and $\sigma_q=\sqrt{q(1-q)}$ the across-item standard deviation of $\mathds{1}[V^A_i=V^B_i]$. Under model 1 the per-item return of group $A$ is $1-1/K$ and that of group $B$ is $\mathds{1}[V^A_i=V^B_i]-1/K$; under model 2 the groups are swapped. Hence
\begin{equation}\label{eq:A.10}
\begin{aligned} \mathrm{SR}_1(w)&=\frac{W_A(1-\tfrac1K)+W_B(q-\tfrac1K)}{W_B\,\sigma_q},\\[4pt] \mathrm{SR}_2(w)&=\frac{W_B(1-\tfrac1K)+W_A(q-\tfrac1K)}{W_A\,\sigma_q},\\[4pt] \mathrm{SR}(w_{\mathrm{EQ}})&=\frac{(1-\tfrac1K)+(q-\tfrac1K)}{\sigma_q}, \end{aligned}
\end{equation}
and equal weights have the same Sharpe under both models. Subtracting, $\mathrm{SR}_1(w)-\mathrm{SR}(w_{\mathrm{EQ}})=\frac{1-1/K}{\sigma_q}\big(\frac{W_A}{W_B}-1\big)$ and $\mathrm{SR}_2(w)-\mathrm{SR}(w_{\mathrm{EQ}})=\frac{1-1/K}{\sigma_q}\big(\frac{W_B}{W_A}-1\big)$. The two differences have opposite signs. If $W_A>W_B$ the rule strictly beats equal weights under model 1 and is strictly worse under model 2, if $W_A<W_B$ the reverse holds, and if $W_A=W_B$ both equal the Sharpe of equal weights. So any rule strictly beats equal weights under at most one model, and when it does, it is strictly worse under the other. True skill is swapped between the models: group $A$ is more skilled in model 1 and group $B$ in model 2. A prior that favors group $A$ has positive alignment in model 1 and negative alignment in model 2. Without knowing the sign of the alignment, a vote-only rule therefore cannot guarantee beating equal weights. \hfill$\blacksquare$

Numerical example: with $K=4$, $q\to1/K$, and $W_A=0.6$, the Sharpe ratios under the two models are 2.598 and 1.155, against 1.732 for equal weights. This boundary is consistent with identifiability results for unsupervised ensembles. When judges are conditionally independent, the ranking can be recovered from the vote covariance \citep{parisi2014ranking}. When grouped dependence is allowed, the general model is not identifiable in some configurations, for example when every group has a single judge or the whole panel forms one dependent group \citep{jaffe2016unsupervised}. Our construction is of the latter kind. No statistic has been found in label-free truth discovery that separates cases where decorrelation helps from cases where it hurts \citep{bertiequille2026bptd}. The errors of LLM judges are highly correlated \citep{kohli2026nine}, so such configurations can arise in real panels.

\FloatBarrier
\section{Method Details: Special Cases, Constants, and Computation}\label{sec:B}

\subsection{Derivation and Numerical Checks of JudgeFolio (no prior) and JudgeFolio-1}\label{sec:B.1}

\textbf{JudgeFolio (no prior).} Setting the prior precision $1/v_0=0$ in \eqref{eq:8} gives $\tilde\mu=\hat\mu$. Setting $\nu=0$ in \eqref{eq:9} gives $\tilde\Sigma=\hat\Sigma_{\mathrm{LW}}$ (the identity matrix when $k<2$ or the trace is 0). Problem \eqref{eq:10} is then the long-only tangency portfolio under the sample mean and the shrinkage covariance. At $k=0$ there is no sample mean and the weights are equal. We ran the JudgeFolio implementation with these settings and compared it with a separately implemented sample tangency portfolio. Over all tasks of the training and test sets, the maximum absolute difference in Sharpe on the held-out evaluation set is 0.

\textbf{Three simplifications.} The skeleton of JudgeFolio-1 follows from JudgeFolio by three simplifications in \eqref{eq:7}--\eqref{eq:9} and \eqref{eq:B.4}: (a) the covariance uses the prior only ($\nu=\infty$) with equal variances across judges, so $\tilde\Sigma$ has equal variances and a constant correlation; (b) the noise variance is the same for all judges and takes its model value under random labeling of $k$ items, $v=\kappa_0\sigma_0^2/k$; (c) the dispersion takes its prior value, $s=\sigma_0$. By (a) and Proposition~\ref{prop:2}, the weights are a truncated tilt along $\mathrm{zs}(\tilde\mu)$; by (b) and (c), this direction has a closed form, \eqref{eq:11}. JudgeFolio-1 departs from this skeleton in two places: the labeled-item evidence is an accuracy shrunk per class, \eqref{eq:B.5}, and the tilt strength is set by the reliability of the labeled-item results (\Sec \ref{sec:3.6}). Table~\ref{tab:B.1} lists the settings of JudgeFolio, JudgeFolio-1, and JudgeFolio (no prior) side by side.

\begin{table}[!htbp]
\caption{Settings of JudgeFolio, JudgeFolio-1, and JudgeFolio (no prior).}\label{tab:B.1}
\centering
\small\setlength{\tabcolsep}{5pt}
\begin{tabularx}{\textwidth}{@{}>{\hsize=0.95\hsize\raggedright\arraybackslash}X>{\hsize=1.17\hsize\raggedright\arraybackslash}X>{\hsize=0.88\hsize\raggedright\arraybackslash}Xl@{}}
\toprule
 & JudgeFolio & JudgeFolio-1 & JudgeFolio (no prior) \\
\midrule
Labeled-item evidence & Sample mean $\hat\mu$ & Per-class shrunk score $z_S$, \eqref{eq:B.5} & Sample mean $\hat\mu$ \\
Skill prior & Direction $\hat g$, level $m_0$, dispersion $\sigma_0$ & Direction $\hat g$ & Not used \\
Noise variance of the evidence & Per judge, $\bar\alpha(1-\bar\alpha)/n_j$ & Same for all judges, $\kappa_0\sigma_0^2/k$ & --- \\
Size of the deviation from equal weights & Set by the dispersion of the posterior mean $\tilde\mu$ & Tilt strength $\lambda_\psi$ (\Sec \ref{sec:3.6}) & Set by the dispersion of $\hat\mu$ \\
Correlation prior & $\rho_E$, combined with the labeled-item covariance, \eqref{eq:9} & Not used (weights do not depend on $\rho_E$) & Not used \\
Covariance & $\tilde\Sigma$: per-judge variances, combined $\nu:k$ & Equal variances, constant correlation & $\hat\Sigma_{\mathrm{LW}}$ \\
Solution & Convex quadratic program & Closed form, \eqref{eq:13} & Convex quadratic program \\
At $k=0$ & $\tilde\mu=m_0\mathbf 1+\sigma_0b\hat g$, $\tilde\Sigma=\Sigma_E$ & $w\propto\max(\mathbf 1+\hat g,0)$ & Equal weights \\
\bottomrule
\end{tabularx}
\end{table}

\textbf{Direction of JudgeFolio-1.} Under the three simplifications $\tilde\Sigma$ has equal variances and a constant correlation, and by Proposition~\ref{prop:2} the tangency portfolio is a truncated tilt along $\mathrm{zs}(\tilde\mu)$. With $v_j\equiv\kappa_0\sigma_0^2/k$ and $s=\sigma_0$, Corollary~\ref{cor:2} (i) gives $\mathrm{zs}(\tilde\mu)=\mathrm{zs}(z_S+\gamma(k)\hat g)$, which is \eqref{eq:11}. In JudgeFolio-1, $z_S$ is the per-class shrunk score of \eqref{eq:B.5}, not the standardized sample mean; this is its first departure from the exact result of the three simplifications.

\textbf{Tilt strength of JudgeFolio-1.} The second departure is the tilt strength. Carried through exactly, the three simplifications set the strength by the cross-sectional standard deviation of $\tilde\mu$ and by $\rho_E$ (Proposition~\ref{prop:2}). JudgeFolio-1 does not use this strength. It lets the strength grow with the reliability of the labeled-item results (the rationale is Proposition~\ref{prop:4}), so the weights do not depend on $\rho_E$ and no correlation prior is needed. The IC is unobservable at test time. Under (A1) and (A2) the IC of the labeled-item score equals $\sqrt{\psi_k}$, which is why $\lambda_\psi$ increases with the sample reliability $\hat\psi$ up to a cap. The closed form $a\lambda^{*}$ of Proposition~\ref{prop:4} (ii) is the optimum on the truncated-tilt path only when truncation is inactive ($a\lambda^{*}\le\lambda_c$). Once truncation is active, the optimal strength on the path no longer has a closed form. The rule therefore takes only its direction of change from Proposition~\ref{prop:4}, and its three constants are calibrated on the training tasks. Specifically, given a standardized direction $z$ and a strength $\lambda>0$, consider the mean $m\mathbf 1+s_\lambda z$ ($m>0$) and a covariance with equal variances and correlation $\rho$. By Proposition~\ref{prop:2}, its long-only tangency portfolio is $w_j\propto\max(m+s_\lambda z_j-\theta,0)=s_\lambda\max\big(z_j+(m-\theta)/s_\lambda,0\big)$. It equals $w\propto\max(\mathbf 1+\lambda z,0)$ when $(m-\theta)/s_\lambda=1/\lambda$. Substituting into the cutoff equation $\theta=\frac{\rho}{1-\rho}\sum_j\max(m+s_\lambda z_j-\theta,0)$ gives
\begin{equation}\label{eq:B.1}
\frac{m}{s_\lambda}=\frac1\lambda+\frac{\rho}{1-\rho}\sum_j\max\Big(z_j+\frac1\lambda,\ 0\Big).
\end{equation}

The right side is positive, so $s_\lambda$ is uniquely determined. Hence \eqref{eq:13} is the tangency portfolio under the mean $m\mathbf 1+s_\lambda z$ and a covariance with equal variances and a constant correlation. The correlation $\rho$ changes only the scale $s_\lambda$ that corresponds to $\lambda$, not the weights. In JudgeFolio-1, $\lambda$ is given by the reliability rule and not by the dispersion of the posterior mean.

\textbf{Numerical check.} On 2,520 random instances ($p\in\{5,10,30\}$, $k\in\{0,1,2,5,25,100,400\}$, 120 per cell; 2,504 of them have truncated judges), we solved \eqref{eq:7}--\eqref{eq:10} numerically with the settings of the JudgeFolio-1 column of Table~\ref{tab:B.1} and compared the result with the closed forms \eqref{eq:11} and \eqref{eq:13}. The maximum absolute difference in the weights is $6.7\times10^{-14}$.

\subsection{Determining the Constants}\label{sec:B.2}

The three constants $b$, $\kappa_0$, and $\nu$ are computed from their definitions, using only the training set (197 tasks, 138 data sources) and without looking at the Sharpe ratio of any method. Each is determined once for each kind of gold label; the values are in Table~\ref{tab:B.2}.

\begin{enumerate}
\item \textbf{Prior alignment $b$.} Each training task $t$ is treated as a test task. The training tasks from the same source are excluded, the prior direction $\hat g$ is built from \eqref{eq:4} and \eqref{eq:5}, and the mean excess return $\mu_t$ of each judge is computed from the gold labels of all items of $t$; then $b_t=\mathrm{corr}(\hat g,\mathrm{zs}(\mu_t))$. $b$ is the median of $b_t$ over the 197 tasks.
\item \textbf{Noise-to-signal ratio $\kappa_0$.} By (A2), $\kappa_0=v^{(1)}/s^2$, where $v^{(1)}$ is the noise variance on a single item. For each training task, the items are split in half at random 20 times as in \Sec \ref{sec:4.1}. On each held-out evaluation set the gold labels give the mean $\mu$ and covariance $\Sigma$ of the judge returns, and $\kappa_{0,t}=v^{(1)}/\sigma_\mu^2$ with $v^{(1)}=\big[\mathrm{tr}\,\Sigma-\mathbf 1^\top\Sigma\mathbf 1/p\big]/p$. Here $v^{(1)}$ is the average over judges of the variance of the single-item return net of the panel average, and $\sigma_\mu^2$ is the cross-sectional variance of $\mu$. The noise common to all judges on an item cancels in the differences among judges, so it is not part of $v^{(1)}$. We take the median over the 20 splits and then the median over the 197 tasks. With $\kappa_0$ randomly labeled items, the sampling noise in the differences among judges has the same variance as the differences themselves, and the reliability $\psi_k=k/(k+\kappa_0)$ of Proposition~\ref{prop:3} (iii) is 1/2. $\kappa_0$ enters the level and the dispersion of \eqref{eq:B.4} and the prior weight $\gamma(k)$ of \eqref{eq:12}. The noise variance in \eqref{eq:8} is a different quantity (Appendix~\ref{sec:B.3}).
\item \textbf{Prior strength $\nu$.} For each training task, each split, and $k\in\{2,5,10,25,50,100,200,\text{full pool}\}$, we label $k$ items as in deployment, compute $\Sigma_E$ and $\hat\Sigma_{\mathrm{LW}}$, and compute on the held-out evaluation set the sample covariance $S_{\mathrm{ev}}$ of the judge returns from the gold labels. For each $\nu$ on a grid we record the negative Gaussian predictive log-likelihood (constants dropped):
\begin{equation}\label{eq:B.2}
\begin{aligned} L(\nu)&=\log\det\tilde\Sigma(\nu)+\mathrm{tr}\big(\tilde\Sigma(\nu)^{-1}S_{\mathrm{ev}}\big),\\[4pt] \tilde\Sigma(\nu)&=\frac{\nu\,\Sigma_E+k\,\hat\Sigma_{\mathrm{LW}}}{\nu+k}. \end{aligned}
\end{equation}
It has the form of Stein's loss \citep{james1961estimation}, with $\tilde\Sigma(\nu)$ in the place of the true covariance and $S_{\mathrm{ev}}$ in the place of the estimator. The loss is averaged over splits within a task, over tasks within a data source, and over data sources, and then summed over $k$. $\nu$ is the minimizer of the total loss on a 57-point logarithmically spaced grid from 4 to 65,536, refined by parabolic interpolation in $\ln\nu$ through the minimizing grid point and its two neighbors (Figure~\ref{fig:E.3}).
\end{enumerate}

\begin{table}[!htbp]
\caption{Values of the three constants (training set, 197 tasks).}\label{tab:B.2}
\centering
\small\setlength{\tabcolsep}{5pt}
\begin{tabular}{@{}lcccc@{}}
\toprule
Gold labels & $b$ & $\kappa_0$ & $\nu$ & $\nu$: 5\%--95\% quantiles when re-estimated on 4/5 of the data sources \\
\midrule
Human-majority labels & 0.1661 & 68.41 & 574.7 & [529, 627] \\
Expert labels & 0.1517 & 69.71 & 585.2 & [538, 638] \\
\bottomrule
\end{tabular}
\end{table}

\textbf{Stability of $\nu$.} We split the 138 data sources at random into 5 folds, re-estimated $\nu$ on 4 folds at a time, and repeated this 200 times (1,000 estimates in total). The 5\%--95\% quantiles under human-majority labels are [529, 627]. Determined separately for each $k$, the minimizer lies between 172 and 971 (human-majority labels), and the minimizer of the total loss falls within this range. The change in the Sharpe of JudgeFolio when $\nu$ is halved or doubled is in Appendix~\ref{sec:E.2}.

\textbf{Constants of JudgeFolio-1.} It shares $b$ and $\kappa_0$ with JudgeFolio. The per-class shrinkage strength $n_0=20$ is a numerical convention; the intercept 1, the cap 4, and the saturation point 0.5 of $\lambda_\psi$ are calibrated on the training tasks. The sensitivity to these four numbers is in Appendix~\ref{sec:E.2}.

\textbf{Calibration of $\lambda_\psi$.} There were 16 candidates. Twelve have the linear form of the rule in \Sec \ref{sec:3.6}. The intercept is 0.5 or 1, the cap is 2, 3, or 4, the starting point in $\hat\psi$ is 0 or 0.2, and the width from the starting point to saturation is fixed at 0.5. The other 4 set the strength by the signal-to-noise ratio of the labeled-item score. The criterion was the Sharpe gain over equal weights at $k=25$, averaged over tasks within a family and then taken as the median over families. It was computed on the 197 training tasks (23 families). These three numbers were therefore selected by Sharpe, unlike $b$, $\kappa_0$, and $\nu$, which are computed from their definitions. The criterion of the selected rule is 0.0602 under human-majority labels, against 0.0585 for the next candidate. The same rule is selected under expert labels and, under both kinds of gold labels, in every calibration that leaves one family out. The selected cap of 4 is the largest among the candidates. Caps of 5, 6, and 8 raise the criterion to 0.0613, 0.0621, and 0.0633. The family-clustered bootstrap 95\% intervals of the three increases are [+0.00002, +0.00114], [$-$0.00001, +0.00197], and [$-$0.00009, +0.00310]. In paired differences over the 138 training data sources, a cap of 8 is significantly above the cap of 4 for $k\ge20$, by 0.0007 to 0.0026. We did not extend the candidate set, and $\lambda_\psi$ keeps the cap of 4. The realized values of $\lambda_\psi$ at each $k$ are in Supplementary Table S13. On the test set the median over data sources is 1 for $k\le1$, 2.66 at $k=10$, and close to the cap for $k\ge100$ (3.98).

\subsection{Computation Details of JudgeFolio and JudgeFolio-1}\label{sec:B.3}

\textbf{Missing votes.} $M_{ij}=0$ means that judge $j$ did not answer item $i$ or that its answer could not be parsed. An item on which the denominator of \eqref{eq:1} is 0 (every judge with positive weight has a missing vote) has no portfolio return and is left out of the Sharpe ratio of that weight vector. For weighted-majority accuracy such an item counts as an error. Counts of correct votes, counts of valid votes, and sample moments of returns on the labeled items use valid votes only. When some votes are missing, the portfolio return is renormalized item by item as in \eqref{eq:1}, and the closed form $w^\top\mu/\sqrt{w^\top\Sigma w}$ is an approximation. $K_i$ is the same for all items in most tasks; it varies in a few, such as multiple-choice tasks with a varying number of options.

\textbf{Item selection.} Which items to label can depend only on the votes. Let $q_{iv}$ be the fraction of valid votes on item $i$ that go to label $v$; the vote entropy is $H_i=-\sum_v q_{iv}\log q_{iv}$. JudgeFolio labels the $k$ items with the highest $H_i$ (ties are broken in a fixed order), that is, the items on which the judges disagree most. Where the judges agree they are all right or all wrong, and labeling the item does not tell them apart. For the Ledoit--Wolf covariance, the sample covariance is shrunk toward a multiple of the identity matrix with a data-determined intensity. A missing vote is filled with the sample mean of that judge.

\textbf{Exclusion of same-source tasks.} Deployment uses only training tasks from a source different from that of the test task. Two kinds of tasks are excluded: tasks from the same original dataset (different splits, subsets, or rewrites of one source), and tasks whose items overlap with the test task. Overlap means the same label space and at least 20 items with the same item identifier. The remaining training tasks form $\mathcal T_0$. The prior then carries only the cross-task ability of the judges and no information about the test items themselves.

\textbf{Shrinkage coefficient $\eta$ of the prior direction.} In \eqref{eq:5}, $\eta=\sigma_w^2/\sigma_b^2$ is the ratio of the within-family to the between-family variance of residual skill, both computed on $\mathcal T_0$ by moment estimation. When $\mathcal T_0$ has no same-family task ($n_f=0$), $\hat g=\mathrm{zs}(\bar e_{\mathrm{all}})$. Let $\mathcal T_0$ have $N$ tasks and $N_F$ families; family $F$ has $n_F$ tasks and mean residual skill $\bar e_F$, and $\bar e$ is the average of the family means:
\begin{equation}\label{eq:B.3}
\begin{aligned} \hat\sigma_w^2&=\frac{\sum_F\sum_{t\in F}\|e_t-\bar e_F\|^2}{p\,(N-N_F)},\\[4pt] \hat\sigma_b^2&=\max\!\left\{\frac{\sum_F\|\bar e_F-\bar e\|^2}{p\,(N_F-1)}-\hat\sigma_w^2\cdot\frac{1}{N_F}\sum_F\frac{1}{n_F},\ 10^{-6}\right\},\\[4pt] \eta&=\mathrm{clip}\!\left(\frac{\hat\sigma_w^2}{\hat\sigma_b^2},\,10^{-2},\,10^{3}\right). \end{aligned}
\end{equation}

The term subtracted in $\hat\sigma_b^2$ corrects for the sampling noise of the family means.

\textbf{Prior level and dispersion.} Let $\mu_t\in\mathbb R^p$ be the mean excess return of each judge on training task $t$, and $\mathcal T_f$ the same-family tasks in $\mathcal T_0$ (or $\mathcal T_0$ when there is none). The level $m_0=\operatorname{median}_{t\in\mathcal T_f}\operatorname{mean}_j\mu_{t,j}$ and the dispersion $\sigma_0=\operatorname{median}_{t\in\mathcal T_f}\operatorname{sd}_j\mu_{t,j}$ describe the cross-section of judge returns on same-family tasks. The average correlation of \eqref{eq:6} is taken over the same tasks and over all pairs of judges, $\rho_E=\frac{1}{p(p-1)}\sum_{j\ne l}\big[\operatorname{mean}_{t\in\mathcal T_f}C_t\big]_{jl}$.

\textbf{Level and dispersion of JudgeFolio.} In \eqref{eq:7}, $m$ and $s$ mix the prior values with estimates from the labeled items according to the number of items. Let $m_k=\operatorname{mean}_j\hat\mu_j$ be the panel-average return on the labeled items and $\psi_k=k/(k+\kappa_0)$:
\begin{equation}\label{eq:B.4}
\begin{aligned} m&=\frac{k\,m_k+\kappa_m\,m_0}{k+\kappa_m},\qquad \kappa_m=\frac{\kappa_0}{1-b^2},\\[4pt] s^2&=(1-\psi_k)\,\sigma_0^2+\psi_k\min\!\big(\hat\sigma_k^2,\sigma_0^2\big),\\[4pt] \hat\sigma_k^2&=\max\!\Big(\operatorname{Var}_j(\hat\mu_j)-\operatorname{mean}_jv_j,\ 0\Big). \end{aligned}
\end{equation}

$\kappa_m$ comes from Proposition~\ref{prop:3} (iii): when the noise variance in \eqref{eq:8} takes the model value $\kappa_0s^2/n_j$ of (A2), the prior weight is exactly $\kappa_m/(n_j+\kappa_m)$. This holds for the level $m$ above and for $\gamma(k)$ of JudgeFolio-1, which are built on the model value. It does not hold for \eqref{eq:8} as JudgeFolio evaluates it, because the two noise variances are different quantities. The model value $\kappa_0s^2$ is the single-item variance of a judge's return net of the panel average (Appendix~\ref{sec:B.2}). The variance $\bar\alpha(1-\bar\alpha)$ in \eqref{eq:8} is that of the return itself and also contains the noise common to all judges. Under (A1) the noise is independent across judges, and the two agree up to the factor $1-1/p$. Judge returns are in fact positively correlated: with equal variances and a constant correlation $\rho$, the first is $(1-\rho)(1-1/p)$ times the second, about 0.40 for $p=30$ and $\rho=0.585$, the median of $\rho_E$ on the test tasks (Appendix~\ref{sec:D.3}). The prior weight $v_j/(v_j+v_0)$ in \eqref{eq:8} reaches 1/2 at $n_j=\bar\alpha(1-\bar\alpha)/[s^2(1-b^2)]$ valid votes. Under the same simplification this is $\kappa_m/[(1-\rho)(1-1/p)]$, about 2.5 times $\kappa_m$, so the prior on the differences among judges fades more slowly in JudgeFolio than $\kappa_m$ suggests. Replacing the model value by the Bernoulli variance is the fourth step of the chain from JudgeFolio-1 to JudgeFolio in Appendix~\ref{sec:E.3}. On the test set this step changes the Sharpe ratio by at most 0.0042 over the 10 budgets of the coarse grid, and its interval excludes zero at one of them ($-$0.0016 at the full pool).

$\hat\sigma_k^2$ is a moment estimate of the true differences among judges: the cross-sectional variance of the judge means on the labeled items, minus the part due to sampling noise. It is capped at the prior value $\sigma_0^2$. Labeled items are chosen by vote entropy and are not a random sample, and the cross-sectional variance of judge means on them tends to overstate the differences on all items. In the experiments the cap is almost always active, so $s$ is effectively $\sigma_0$ (Appendix~\ref{sec:E.1}). For $k<2$, $s=\sigma_0$.

\textbf{Boundary conventions and solver of JudgeFolio.} The accuracies $\bar\alpha$ and $\tilde\alpha_j$ of \Sec \ref{sec:3.5} are clipped to between 0.001 and 0.999. When $k<2$ or the trace of $\hat\Sigma_{\mathrm{LW}}$ is 0, $\tilde\Sigma=\Sigma_E$. Problem \eqref{eq:10} is converted by the Charnes--Cooper transformation (Appendix~\ref{sec:A.2}) into a convex quadratic program and solved with SLSQP in SciPy at a convergence tolerance of $10^{-14}$. When $\tilde\mu$ is nonpositive in every component or the solver does not converge, the weights are equal.

\begin{algorithm}[!htbp]
\caption{JudgeFolio}\label{alg:1}
Input: votes $V$, $M$ and family $f_0$ of the test task; training set $\mathcal T$; labeling budget $k$; constants $b$, $\kappa_0$, $\nu$. Output: judge weights $\tilde w$.

\begin{enumerate}
\item Training priors (independent of the gold labels of the test task; can be computed in advance): exclude the training tasks from the same source as the test task and obtain the prior direction $\hat g$ from \eqref{eq:4} and \eqref{eq:5}. On same-family tasks take the level $m_0$, the dispersion $\sigma_0$, and the average correlation $\rho_E$ of \eqref{eq:6}.
\item Item selection: choose the $k$ items with the highest vote entropy and have their gold labels annotated (\Sec \ref{sec:3.3}).
\item Labeled-item statistics: the sample mean $\hat\mu_j$ and the number of valid votes $n_j$ of each judge, and the Ledoit--Wolf covariance $\hat\Sigma_{\mathrm{LW}}$ (\Sec \ref{sec:3.3}).
\item Mean: the level $m$ and dispersion $s$ from \eqref{eq:B.4}; the posterior mean $\tilde\mu$ from \eqref{eq:7} and \eqref{eq:8}.
\item Covariance: the prior covariance $\Sigma_E$ from $\tilde\mu$ and $\rho_E$, combined with $\hat\Sigma_{\mathrm{LW}}$ by \eqref{eq:9} into $\tilde\Sigma$.
\item Weights: solve the convex quadratic program \eqref{eq:10} for $\tilde w$.
\end{enumerate}

At $k=0$, steps 2 and 3 are skipped, $\tilde\mu=\mu^0$, and $\tilde\Sigma=\Sigma_E$.
\end{algorithm}

\textbf{Labeled-item score of JudgeFolio-1.} Overall accuracy averages out the differences among judges across label classes, while at small $k$ each class has few items and per-class accuracy is noisy. JudgeFolio-1 therefore counts by class and shrinks toward the panel average for that class. Let $c_{jc}$ and $n_{jc}$ be the number of correct votes and of valid votes of judge $j$ on the labeled items whose true class is $c$, and $k_c$ the number of labeled items with true class $c$. The panel class mean is $\bar\alpha_c=\sum_jc_{jc}/\sum_jn_{jc}$ (the pooled panel accuracy on all labeled items when the class has no votes). The class frequencies are smoothed by adding 1, $\pi_c=(k_c+1)/\sum_{c'}(k_{c'}+1)$, with $c$ ranging over all labels of the task. The labeled-item score is
\begin{equation}\label{eq:B.5}
\hat\alpha_j=\sum_{c}\pi_c\,\frac{c_{jc}+n_0\, \bar\alpha_c}{n_{jc}+n_0},\qquad n_0=20,\qquad z_S=\mathrm{zs}(\hat\alpha).
\end{equation}

Each fraction is the posterior mean of a recall under the prior $\mathrm{Beta}(n_0 \bar\alpha_c,n_0(1-\bar\alpha_c))$, the shrinkage estimate of the class-conditional error-rate model \citep{dawid1979maximum} when the true class is known. Shrinking toward the panel mean is empirical Bayes in the manner of Efron and Morris \citep{efron1975data}. Weighted by class frequency, $\hat\alpha_j$ estimates the accuracy of judge $j$. $n_0$ sets only the relative weight of the per-class recalls, not the magnitude of the score; results are almost unchanged at 10 or 40 (Appendix~\ref{sec:E.2}).

\textbf{Reliability and tilt strength of JudgeFolio-1.} Let $c_j$ be the number of correct votes of judge $j$ on the labeled items, $\hat\alpha^{\mathrm{raw}}_j=c_j/n_j$ its accuracy, and $\bar\alpha^{\mathrm{raw}}$ the average of these accuracies over judges. Differences in accuracy among judges come partly from true ability and partly from sampling noise; under the binomial distribution the variance of the latter is about $\bar\alpha^{\mathrm{raw}}(1-\bar\alpha^{\mathrm{raw}})\cdot\operatorname{mean}_j(1/n_j)$. The reliability $\hat\psi$ is the share of true differences in the total:
\begin{equation}\label{eq:B.6}
\hat\psi=1-\frac{\bar\alpha^{\mathrm{raw}}(1-\bar\alpha^{\mathrm{raw}})\cdot\operatorname{mean}_j(1/n_j)}{\operatorname{Var}_j(\hat\alpha^{\mathrm{raw}}_j)}.
\end{equation}

When the differences are no larger than sampling noise, $\hat\psi\le0$ and $\lambda_\psi=1+3\cdot\mathrm{clip}(2\hat\psi,0,1)$ equals 1, a mild tilt (the realized values at each $k$ are in Appendix~\ref{sec:B.2}). As $\hat\psi$ grows from 0 to 0.5, $\lambda_\psi$ rises linearly to 4 and stays there. In \eqref{eq:B.6}, $\bar\alpha^{\mathrm{raw}}$ and $\operatorname{Var}_j(\hat\alpha^{\mathrm{raw}}_j)$ are taken over judges with $n_j>0$, and the variance is the population variance; with fewer than 3 such judges or zero variance, $\hat\psi=0$. $\hat\psi$ has the form of the KR-21 reliability of psychometrics \citep{kuder1937theory}, with judges as the examinees and labeled items as the test items.

\textbf{Other conventions of JudgeFolio-1.} In \eqref{eq:13}, since $\sum_jz_j=0$, at least one judge has $z_j\ge0$ and the denominator is positive. With $\lambda_c=1/\max_j(-z_j)$: when $\lambda_\psi\le\lambda_c$ no judge is truncated, $w-w_{\mathrm{EQ}}=(\lambda_\psi/p)\,z$, and the effective number of judges is $(\sum_jw_j)^2/\sum_jw_j^2=p/(1+\lambda_\psi^2)$, so a stronger tilt concentrates the weights. When $\lambda_\psi>\lambda_c$, the judges with the lowest scores have their weights truncated at 0 and are excluded from the portfolio. The derivation of \eqref{eq:13} in Appendix~\ref{sec:B.1} takes the level $m$ of \eqref{eq:B.4} to be positive. When $m$ is negative, JudgeFolio-1 uses equal weights. Under human-majority labels this occurs only at the full pool, in 23 of the 3,940 cells of the training set (197 tasks by 20 splits), all in two tasks, and in no cell of the test set.

\textbf{Two limits of JudgeFolio-1.} At $k=0$, $\lambda_\psi=1$ and $z=\mathrm{zs}(\hat g)$: only the prior direction is used. As $k\to\infty$, $\gamma(k)\approx b\kappa_0/[(1-b^2)k]\to0$ and $\hat\alpha_j$ tends to the accuracy of judge $j$; as long as the judge accuracies are not all equal, $\lambda_\psi\to4$. The weights are then determined by the labeled items alone, and they rank the judges as one-coin does. In between, the prior weight gives way to the labeled items continuously according to \eqref{eq:12}.

\FloatBarrier
\section{Additional Main Results and Baselines}\label{sec:C}

Appendix tables use a coarse grid of 10 labeling budgets ($k=0$, 1, 2, 5, 10, 25, 50, 100, 200, and the full pool), except Tables~\ref{tab:C.3} and \ref{tab:C.9}, which use all 19, and Table~\ref{tab:C.11}, which has no $k=0$. The values at all 19 budgets, and training-set tables in the same format, are Supplementary Tables S1--S10, released with the code and data. In the appendix, \emph{the two versions} and \emph{both versions} refer to JudgeFolio and JudgeFolio-1; JudgeFolio (no prior) is named where it appears.

\subsection{Results by Labeling Budget}\label{sec:C.1}

Tables~\ref{tab:C.1} and \ref{tab:C.2} give the Sharpe paired differences of the two versions against the four baselines under human-majority and expert labels. Under expert labels, the expert label replaces the human-majority label where a task provides one. The two kinds of labels differ on 15 of the 197 training tasks and on none of the 35 test tasks, so on the test set they differ only through the priors and constants, which are computed from the training set. The last row is the difference between the two versions. Under both kinds of labels the medians against the four baselines are all positive and the significant cells are identical. The difference between the two versions differs in a single cell, $k=25$ (significantly negative under human-majority labels, interval including zero under expert labels).

\begin{table}[!htbp]
\caption{Sharpe paired differences of the two versions against each baseline (test set, human-majority labels, medians over 32 data sources). * marks a family-clustered bootstrap 95\% interval that excludes zero. --- marks that the best single judge is not defined at $k=0$. One-coin at $k=0$ is its unsupervised version. The last row is the difference between the two versions (\Sec \ref{sec:4.3}).}\label{tab:C.1}
\centering
\footnotesize\setlength{\tabcolsep}{4pt}
\begin{tabularx}{\textwidth}{@{}>{\hsize=1.00\hsize\raggedright\arraybackslash}Xcccccccccc@{}}
\toprule
Paired difference & 0 & 1 & 2 & 5 & 10 & 25 & 50 & 100 & 200 & Full pool \\
\midrule
JudgeFolio $-$ equal weights & +0.0158* & +0.0208* & +0.0273* & +0.0518* & +0.0656* & +0.0875* & +0.1041* & +0.1100* & +0.1344* & +0.1451* \\
JudgeFolio $-$ one-coin & +0.0179* & +0.0089 & +0.0219 & +0.0045 & +0.0039 & +0.0061 & +0.0104* & +0.0254* & +0.0628* & +0.1006* \\
JudgeFolio $-$ best single judge & --- & +0.2204* & +0.2077* & +0.1688* & +0.1636* & +0.1401* & +0.1366* & +0.1194* & +0.1242* & +0.1297* \\
JudgeFolio $-$ Dawid--Skene & +0.0188* & +0.0238* & +0.0340* & +0.0449* & +0.0623* & +0.0839* & +0.0969* & +0.1062* & +0.1091* & +0.1228* \\
JudgeFolio-1 $-$ equal weights & +0.0304* & +0.0269* & +0.0448* & +0.0484* & +0.0682* & +0.0851* & +0.0940* & +0.1163* & +0.1145* & +0.1146* \\
JudgeFolio-1 $-$ one-coin & +0.0263* & +0.0109 & +0.0095* & +0.0065* & +0.0085* & +0.0065* & +0.0062* & +0.0140* & +0.0319* & +0.0673* \\
JudgeFolio-1 $-$ best single judge & --- & +0.2142* & +0.2140* & +0.1701* & +0.2000* & +0.1427* & +0.1345* & +0.1130* & +0.1117* & +0.0995* \\
JudgeFolio-1 $-$ Dawid--Skene & +0.0275* & +0.0263* & +0.0407* & +0.0440* & +0.0649* & +0.0812* & +0.0871* & +0.0956* & +0.0995* & +0.0915* \\
JudgeFolio $-$ JudgeFolio-1 & $-$0.0010 & $-$0.0022* & $-$0.0022 & $-$0.0052 & $-$0.0122 & $-$0.0070* & $-$0.0004 & +0.0048 & +0.0154* & +0.0231* \\
\bottomrule
\end{tabularx}
\end{table}

\begin{table}[!htbp]
\caption{Sharpe paired differences of the two versions against each baseline (test set, expert labels). Notation as in Table~\ref{tab:C.1}.}\label{tab:C.2}
\centering
\footnotesize\setlength{\tabcolsep}{4pt}
\begin{tabularx}{\textwidth}{@{}>{\hsize=1.00\hsize\raggedright\arraybackslash}Xcccccccccc@{}}
\toprule
Paired difference & 0 & 1 & 2 & 5 & 10 & 25 & 50 & 100 & 200 & Full pool \\
\midrule
JudgeFolio $-$ equal weights & +0.0154* & +0.0208* & +0.0298* & +0.0538* & +0.0658* & +0.0876* & +0.1044* & +0.1092* & +0.1371* & +0.1451* \\
JudgeFolio $-$ one-coin & +0.0182* & +0.0050 & +0.0213 & +0.0063 & +0.0047 & +0.0060 & +0.0104* & +0.0253* & +0.0633* & +0.1013* \\
JudgeFolio $-$ best single judge & --- & +0.2176* & +0.2056* & +0.1715* & +0.1664* & +0.1400* & +0.1359* & +0.1194* & +0.1242* & +0.1297* \\
JudgeFolio $-$ Dawid--Skene & +0.0184* & +0.0232* & +0.0343* & +0.0487* & +0.0626* & +0.0835* & +0.0971* & +0.1061* & +0.1123* & +0.1252* \\
JudgeFolio-1 $-$ equal weights & +0.0262* & +0.0284* & +0.0449* & +0.0489* & +0.0682* & +0.0852* & +0.0942* & +0.1159* & +0.1145* & +0.1146* \\
JudgeFolio-1 $-$ one-coin & +0.0259* & +0.0101 & +0.0092* & +0.0062* & +0.0073* & +0.0068* & +0.0062* & +0.0141* & +0.0317* & +0.0672* \\
JudgeFolio-1 $-$ best single judge & --- & +0.2166* & +0.2080* & +0.1704* & +0.2010* & +0.1430* & +0.1344* & +0.1131* & +0.1117* & +0.0995* \\
JudgeFolio-1 $-$ Dawid--Skene & +0.0277* & +0.0265* & +0.0409* & +0.0445* & +0.0649* & +0.0813* & +0.0872* & +0.0953* & +0.0994* & +0.0914* \\
JudgeFolio $-$ JudgeFolio-1 & $-$0.0018 & $-$0.0023* & $-$0.0018 & $-$0.0029 & $-$0.0110 & $-$0.0051 & $-$0.0009 & +0.0049 & +0.0152* & +0.0229* \\
\bottomrule
\end{tabularx}
\end{table}

Table~\ref{tab:C.3} gives the medians, intervals, and wins/losses of the Sharpe paired difference JudgeFolio $-$ JudgeFolio (no prior) at all 19 budgets under both kinds of labels. It belongs to the ablation of \Sec \ref{sec:4.5} and uses the fine grid because its significant budgets fall between coarse grid points. Tables in the same format against one-coin and JudgeFolio-1 are Supplementary Tables S1 and S2. Table~\ref{tab:C.4} gives accuracy paired differences on the coarse grid. The protocol is that of \Sec \ref{sec:4.1}. Over all 19 budgets, the budgets whose intervals exclude zero are the same under both kinds of labels or differ in one cell: against one-coin, $k=$ 0, 50, 100, 200, and the full pool under both; against JudgeFolio (no prior), $k=$ 0, 7, and 8 under both. Against JudgeFolio-1, the significantly negative budgets are $k=$ 1 and 25 under human-majority labels and $k=$ 1 under expert labels, and the significantly positive ones are $k=$ 200 and the full pool under both. At $k=1$ and 2 the medians of Table~\ref{tab:C.3} match those against one-coin in Tables~\ref{tab:C.1} and \ref{tab:C.2}, because with one or two labeled items JudgeFolio (no prior) and one-coin have the same Sharpe ratio on 22 and 13 of the 32 data sources.

\begin{table}[!htbp]
\caption{Sharpe paired difference JudgeFolio $-$ JudgeFolio (no prior), the joint contribution of the two training priors (test set, 32 data sources). Medians are over data sources, intervals are family-clustered bootstrap 95\% intervals, and wins/losses count the data sources on which JudgeFolio is higher and lower. Both kinds of gold labels are shown.}\label{tab:C.3}
\centering
\small\setlength{\tabcolsep}{5pt}
\begin{tabularx}{\textwidth}{@{}l>{\hsize=1.16\hsize\centering\arraybackslash}Xcc>{\hsize=0.84\hsize\centering\arraybackslash}Xcc@{}}
\toprule
$k$ & Human-majority labels: median & 95\% interval & Wins/losses & Expert labels: median & 95\% interval & Wins/losses \\
\midrule
0 & +0.0158 & [+0.0006, +0.0300] & 22/10 & +0.0154 & [+0.0007, +0.0299] & 22/10 \\
1 & +0.0089 & [$-$0.0106, +0.0267] & 20/12 & +0.0050 & [$-$0.0112, +0.0242] & 19/13 \\
2 & +0.0219 & [$-$0.0070, +0.0291] & 20/12 & +0.0213 & [$-$0.0052, +0.0286] & 20/12 \\
3 & +0.0129 & [$-$0.0064, +0.0244] & 19/13 & +0.0134 & [$-$0.0039, +0.0236] & 19/13 \\
4 & +0.0088 & [$-$0.0045, +0.0193] & 20/12 & +0.0074 & [$-$0.0053, +0.0228] & 18/14 \\
5 & +0.0091 & [$-$0.0066, +0.0189] & 19/13 & +0.0090 & [$-$0.0049, +0.0200] & 20/12 \\
6 & +0.0109 & [$-$0.0054, +0.0178] & 21/11 & +0.0112 & [$-$0.0056, +0.0198] & 21/11 \\
7 & +0.0085 & [+0.0038, +0.0196] & 22/10 & +0.0086 & [+0.0037, +0.0204] & 22/10 \\
8 & +0.0084 & [+0.0037, +0.0271] & 22/10 & +0.0103 & [+0.0031, +0.0235] & 22/10 \\
9 & +0.0084 & [$-$0.0016, +0.0221] & 21/11 & +0.0103 & [$-$0.0017, +0.0240] & 21/11 \\
10 & +0.0077 & [$-$0.0045, +0.0233] & 21/11 & +0.0074 & [$-$0.0046, +0.0256] & 21/11 \\
15 & +0.0061 & [$-$0.0036, +0.0314] & 19/13 & +0.0077 & [$-$0.0020, +0.0311] & 19/13 \\
20 & +0.0071 & [$-$0.0018, +0.0234] & 18/14 & +0.0067 & [$-$0.0019, +0.0232] & 21/11 \\
25 & +0.0052 & [$-$0.0036, +0.0205] & 21/11 & +0.0073 & [$-$0.0037, +0.0219] & 21/11 \\
30 & +0.0111 & [$-$0.0026, +0.0194] & 19/13 & +0.0119 & [$-$0.0020, +0.0199] & 20/12 \\
50 & +0.0086 & [$-$0.0034, +0.0275] & 19/13 & +0.0084 & [$-$0.0030, +0.0267] & 19/13 \\
100 & +0.0034 & [$-$0.0057, +0.0149] & 19/13 & +0.0036 & [$-$0.0072, +0.0143] & 20/12 \\
200 & $-$0.0020 & [$-$0.0095, +0.0060] & 14/18 & $-$0.0021 & [$-$0.0100, +0.0060] & 14/18 \\
Full pool & +0.0017 & [$-$0.0056, +0.0077] & 17/15 & +0.0017 & [$-$0.0057, +0.0079] & 17/15 \\
\bottomrule
\end{tabularx}
\end{table}

\begin{table}[!htbp]
\caption{Paired differences in weighted-majority accuracy (pp; test set, human-majority labels, medians over data sources). * marks a family-clustered bootstrap 95\% interval that excludes zero. The last row is the ablation (\Sec \ref{sec:4.5}).}\label{tab:C.4}
\centering
\small\setlength{\tabcolsep}{5pt}
\begin{tabularx}{\textwidth}{@{}>{\hsize=1.00\hsize\raggedright\arraybackslash}Xcccccccccc@{}}
\toprule
Paired difference & 0 & 1 & 2 & 5 & 10 & 25 & 50 & 100 & 200 & Full pool \\
\midrule
JudgeFolio $-$ equal weights & +0.06 & +0.23 & +0.25 & +0.60 & +0.61* & +0.71* & +0.93* & +1.92* & +1.75* & +1.97* \\
JudgeFolio $-$ one-coin & +0.10 & +0.00 & +0.17 & +0.06 & +0.02 & +0.10 & +0.26* & +0.54* & +1.05* & +1.81* \\
JudgeFolio $-$ JudgeFolio-1 & +0.00 & $-$0.05 & +0.01 & $-$0.08 & $-$0.02 & $-$0.03 & +0.01 & +0.19* & +0.22* & +0.53* \\
JudgeFolio-1 $-$ equal weights & +0.18 & +0.32 & +0.63 & +0.76* & +1.04* & +1.00* & +1.46* & +1.61* & +1.39* & +1.36* \\
JudgeFolio-1 $-$ one-coin & +0.20 & +0.07 & +0.03 & +0.06 & +0.09 & +0.08 & +0.11* & +0.39* & +0.70* & +1.19* \\
JudgeFolio $-$ JudgeFolio (no prior) & +0.06 & $-$0.00 & +0.17 & +0.13 & +0.08 & +0.02 & +0.07 & +0.05 & $-$0.03 & $-$0.04 \\
\bottomrule
\end{tabularx}
\end{table}

\begin{figure}[!htbp]
\centering
\includegraphics[width=\textwidth]{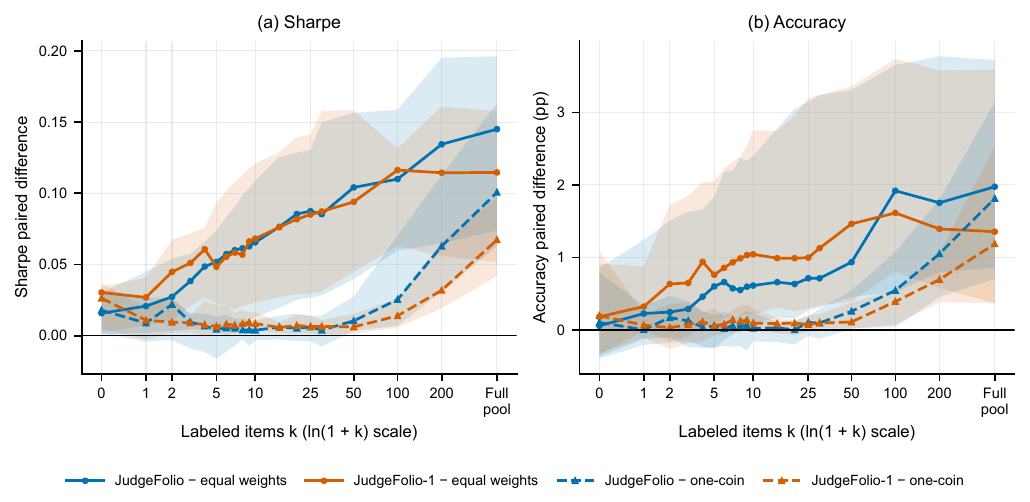}
\caption{Paired differences of JudgeFolio and JudgeFolio-1 against equal weights (solid) and one-coin (dashed) (test set, human-majority labels, medians over data sources): (a) Sharpe ratio; (b) weighted-majority accuracy (percentage points). Bands are family-clustered bootstrap 95\% intervals. The horizontal axis follows Figure~\ref{fig:2}.}\label{fig:C.1}
\end{figure}

Figure~\ref{fig:C.1} plots the paired differences of the two versions against equal weights and one-coin at all 19 budgets, with their intervals; Table~\ref{tab:1} reports six of these budgets.

The best single judge gives up diversification: its median paired difference against equal weights is negative at every budget ($-$0.1033 at $k=10$, $-$0.0371 at the full pool), although its mean Sharpe ratio is above that of equal weights for $k\ge100$ (Figure~\ref{fig:2}a). Dawid--Skene stays close to equal weights: its mean Sharpe ratio is 1.313 to 1.336 across budgets, against 1.314 for equal weights.

\textbf{The Sharpe gain goes with an accuracy gain.} Across pairwise comparisons of 6 methods, every budget, and every data source (8,960 cells: 15 method pairs times 19 budgets times 32 data sources, minus the 160 cells of the best single judge at $k=0$), the Spearman correlation between Sharpe differences and weighted-majority accuracy differences is 0.76 (95\% interval [0.71, 0.81]). The two have the same sign in 81\% of cells. The relative error-rate reductions of \Sec \ref{sec:4.2} divide the median paired accuracy difference against equal weights by the median error rate of equal weights (16.70\%).

\subsection{Main Results on the Training Set}\label{sec:C.2}

\begin{figure}[!htbp]
\centering
\includegraphics[width=\textwidth]{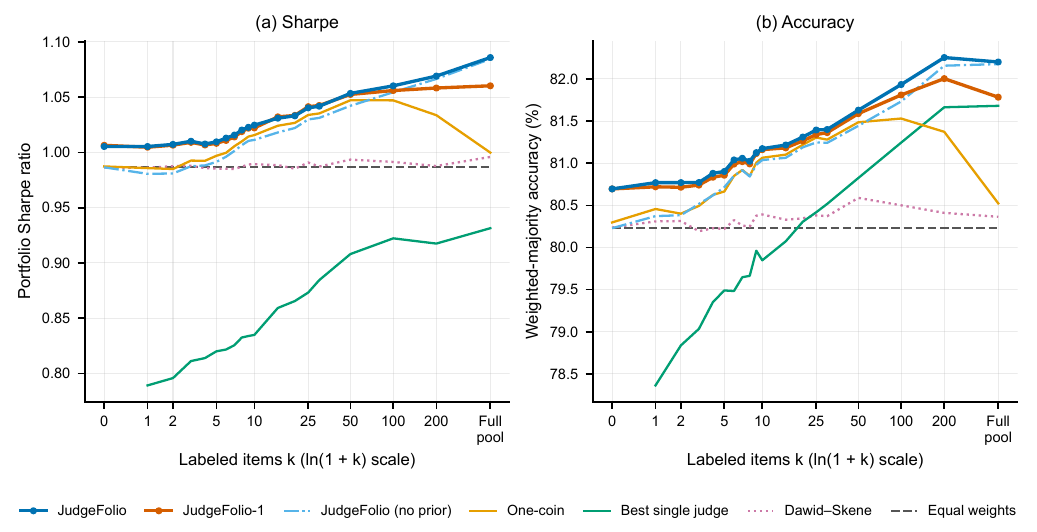}
\caption{Portfolio Sharpe (a) and weighted-majority accuracy (b) of each method on the training set (197 tasks, 138 data sources, LOSO; human-majority labels, medians over data sources). Figure~\ref{fig:2} plots the mean of each method over data sources; here such means would not be comparable across budgets, because not every data source has a value at $k=200$. Each line is therefore placed so that its distance to JudgeFolio equals the median paired difference between the two. JudgeFolio (no prior) is JudgeFolio with both priors removed (\Sec \ref{sec:3.6}). The vertical axis shows the best single judge in full.}\label{fig:C.2}
\end{figure}

\begin{figure}[!htbp]
\centering
\includegraphics[width=\textwidth]{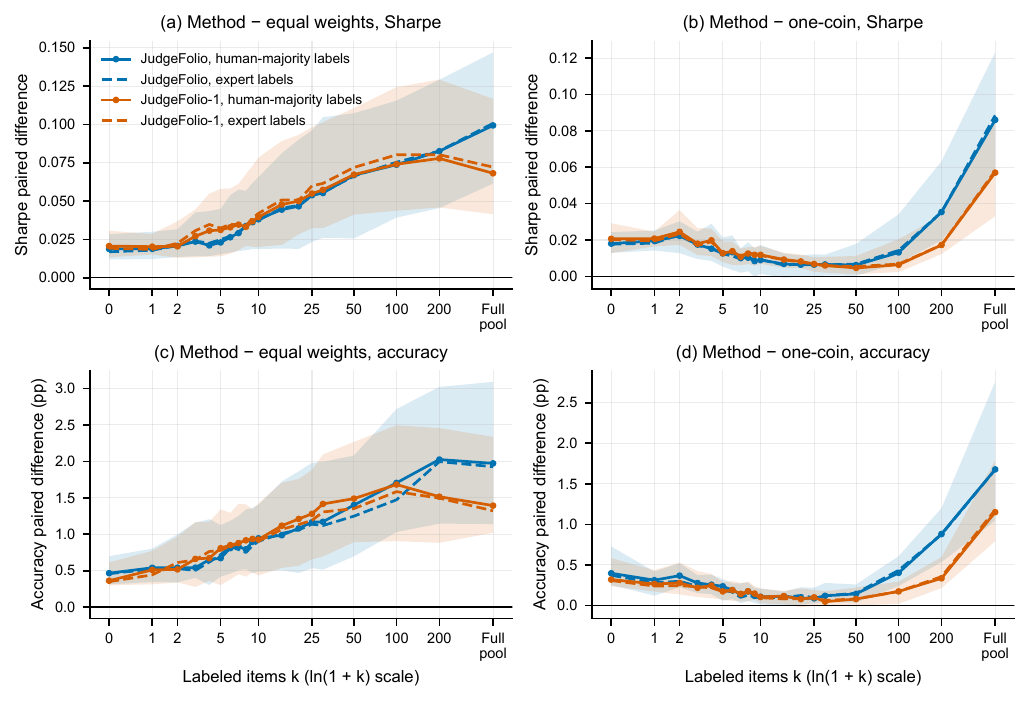}
\caption{Paired differences of JudgeFolio and JudgeFolio-1 against equal weights (left column) and one-coin (right column) on the training set: (a)(b) Sharpe, (c)(d) weighted-majority accuracy (pp). Bands are family-clustered bootstrap 95\% intervals under human-majority labels; dashed lines are expert labels. Horizontal axis as in Figure~\ref{fig:2}.}\label{fig:C.3}
\end{figure}

\begin{figure}[!htbp]
\centering
\includegraphics[width=\textwidth]{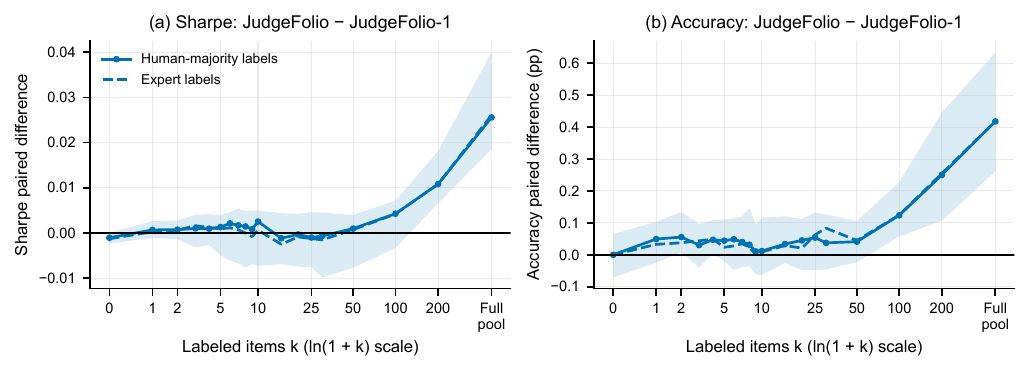}
\caption{Paired difference JudgeFolio $-$ JudgeFolio-1 on the training set: (a) Sharpe, (b) weighted-majority accuracy (pp). Drawn as Figure~\ref{fig:C.12}.}\label{fig:C.4}
\end{figure}

Evaluation on the training set is leave-one-source-out (LOSO): each training task is treated as the test task in turn, and the priors are recomputed after the tasks from its source are excluded. The three constants take the values determined on all 197 tasks and are in-sample for the evaluated task (an estimate of the resulting optimism is in Appendix~\ref{sec:E.4}). The rest of the protocol follows \Sec \ref{sec:4.1}, with 138 data sources and 23 families as the units. Figures~\ref{fig:C.2}, \ref{fig:C.3}, and \ref{fig:C.4} are the training-set counterparts of Figures~\ref{fig:2}, \ref{fig:C.1}, and \ref{fig:C.12}; the counterpart of Table~\ref{tab:C.1} is Supplementary Table S3.

\textbf{The training set agrees in direction with the test set, with narrower intervals.} The Sharpe of equal weights is 0.987; JudgeFolio rises from 1.005 at $k=0$ to 1.053 at $k=50$ and 1.086 at the full pool. Against equal weights the difference is significant at all 19 budgets (0.0188 to 0.0993). Against one-coin the medians are all positive (the smallest is +0.0062) and significant except at $k=$ 9, 15, 20, and 25. In accuracy, the difference against equal weights is significant at all 19 budgets (0.47 to 2.03 pp).

\textbf{On the training set, the priors are significantly better than no prior at every budget up to 100.} The Sharpe paired difference JudgeFolio $-$ JudgeFolio (no prior) is significant for all $k\le100$ (0.0058 to 0.0263); at $k=200$ and the full pool it is +0.0026 and +0.0013, with intervals that include zero. The medians are close to those on the test set (0.0052 to 0.0219 for $k$ from 1 to 50); the training set has more data sources (138 against 32) and narrower intervals. The accuracy difference is significant for $k\le200$ (0.10 to 0.47 pp). JudgeFolio (no prior) itself is significantly above equal weights in Sharpe for $k\ge4$; against one-coin it is significantly lower at $k=3$, 5, 25, and 30 and significantly higher only at $k=200$ and the full pool.

\textbf{The crossover between the two versions is the same on the training set.} The Sharpe paired difference JudgeFolio $-$ JudgeFolio-1 is $-$0.0011 at $k=0$ (significant), ranges from $-$0.0012 to +0.0042 for $k$ from 1 to 100 (never significant), and is +0.0108 and +0.0256 at $k=200$ and the full pool (significant; Figure~\ref{fig:C.4}).

\subsection{Gap Closure and Label Savings}\label{sec:C.3}

\textbf{Gap closure.} Let $\mathrm{SR}^{*}$ be the Sharpe on the held-out evaluation set of the long-only tangency portfolio computed from all gold labels of the labeling pool (sample mean and sample covariance of the judge returns, without shrinkage). We use it as a reference (it is estimated from the labeling pool and is not a strict upper bound). The gap closure of a method with Sharpe $\mathrm{SR}$ is $\varphi=(\mathrm{SR}-\mathrm{SR}_{\mathrm{EQ}})/(\mathrm{SR}^{*}-\mathrm{SR}_{\mathrm{EQ}})$, computed per task, averaged over tasks within a data source, and summarized by the median over data sources. Tasks where the reference exceeds equal weights by no more than 0.01 are left out. On the test set 32 tasks and 29 data sources enter, and the median gap between the reference and equal weights is 0.157. On the training set 161 tasks and 119 data sources enter, with a median gap of 0.135. The ratio is sensitive to its denominator, and Table~\ref{tab:C.5} gives medians without intervals.

In Table~\ref{tab:C.5}, JudgeFolio-1 has the highest gap closure for $k\le25$ and JudgeFolio for $k\ge50$. At the full pool JudgeFolio closes the whole gap (100.4\% before rounding; the reference is not a strict bound), JudgeFolio-1 is at 79\%, and one-coin falls back to 16\%. On the training set (Supplementary Table S4), the two versions differ by at most 4 pp for $k\le25$, and JudgeFolio is higher for $k\ge50$.

\begin{table}[!htbp]
\caption{Gap closure $\varphi$ (\%; test set, human-majority labels, medians over data sources).}\label{tab:C.5}
\centering
\small\setlength{\tabcolsep}{5pt}
\begin{tabular}{@{}lcccccccccc@{}}
\toprule
Method & 0 & 1 & 2 & 5 & 10 & 25 & 50 & 100 & 200 & Full pool \\
\midrule
JudgeFolio & 13 & 19 & 26 & 29 & 41 & 62 & 85 & 90 & 98 & 100 \\
JudgeFolio-1 & 16 & 26 & 32 & 43 & 58 & 68 & 81 & 82 & 78 & 79 \\
one-coin & 1 & 13 & 19 & 33 & 51 & 56 & 66 & 61 & 40 & 16 \\
Dawid--Skene & 0 & 1 & 1 & 1 & 1 & 4 & 6 & 8 & 11 & 11 \\
\bottomrule
\end{tabular}
\end{table}

\textbf{Label savings.} Table~\ref{tab:C.6} gives the result of \Sec \ref{sec:4.4}: how many items a method must label to match one-coin with $k$ labeled items. We subtract, data source by data source, the Sharpe of one-coin with $k$ items from the Sharpe of the method with $k'$ items, take the median, and find the first $k'$ at which the median is nonnegative ($k'\le100$, with linear interpolation between adjacent budgets). A value of 0 means that the median is already nonnegative without labeled items. The Sharpe of one-coin declines after $k=50$, so the table stops at 50. Brackets give 95\% intervals: data sources are resampled by family cluster 2,000 times, and the problem is solved again each time. When the upper end of the interval is below the number of items used by one-coin, the saving is supported by the interval. On the test set this holds at all five budgets for JudgeFolio-1 and only at 50 items for JudgeFolio. At 5, 10, 20, and 25 items JudgeFolio is more economical in 84\% to 92\% of the resamples. On the training set the saving is supported at all five budgets for JudgeFolio-1, and for JudgeFolio at all but 20 items (upper end 20.03).

\begin{table}[!htbp]
\caption{Number of labeled items needed to match one-coin with $k$ labeled items (human-majority labels). Entries are the first budget at which the median over data sources of the Sharpe paired difference against one-coin is nonnegative, with linear interpolation between adjacent budgets. Brackets give family-clustered bootstrap 95\% intervals. The savings in \Sec \ref{sec:4.4} are computed from unrounded entries.}\label{tab:C.6}
\centering
\small\setlength{\tabcolsep}{5pt}
\begin{tabularx}{\textwidth}{@{}>{\hsize=1.00\hsize\raggedright\arraybackslash}Xccccc@{}}
\toprule
Items labeled by one-coin & 5 & 10 & 20 & 25 & 50 \\
\midrule
JudgeFolio, test set & 3.0 [0.0, 7.6] & 6.9 [1.8, 15.7] & 14.3 [6.6, 29.1] & 17.6 [9.4, 31.0] & 34.7 [14.7, 43.3] \\
JudgeFolio-1, test set & 2.9 [0.0, 4.1] & 6.2 [1.3, 8.6] & 11.9 [4.9, 15.7] & 13.3 [5.4, 19.0] & 29.9 [13.5, 42.4] \\
JudgeFolio, training set & 0.0 [0.0, 2.7] & 1.4 [0.0, 9.2] & 12.0 [1.0, 20.0] & 14.3 [6.5, 24.3] & 26.7 [17.8, 48.1] \\
JudgeFolio-1, training set & 0.0 [0.0, 2.3] & 3.5 [0.0, 5.7] & 9.3 [2.9, 14.2] & 12.5 [9.1, 17.9] & 31.7 [17.7, 43.7] \\
\bottomrule
\end{tabularx}
\end{table}

\subsection{Giving the Training Prior to Other Methods}\label{sec:C.4}

\textbf{Scope.} The baselines of this section are not complete published algorithms. The base methods come from one-coin, stacking \citep{wolpert1992stacked}, and semi-supervised Dawid--Skene. The way a prior is injected into them (Beta conjugate prior, regularization center, initial value) is our choice following standard practice. The first group of baselines receives the accuracy of the judges on the training set; the second group, later in this section, receives the skill prior of JudgeFolio itself.

\textbf{Baselines with training accuracy.} (1) One-coin + prior: the training-set accuracy of each judge enters the smoothed accuracy of one-coin (\Sec \ref{sec:4.1}) as a Beta prior; the rest is one-coin. (2) Weighting by training accuracy: the weights are the log-odds of training accuracy, or the excess of training accuracy over the chance level of the task, without labeled items. (3) Ridge logistic stacking centered at the prior: a conditional logit $P(y_i=c)\propto\exp(\sum_j\vartheta_j\mathds{1}[V_{ij}=c])$ is fitted on the labeled items by minimizing the negative log-likelihood plus a ridge penalty proportional to $\|\vartheta-\vartheta^0\|^2$, where $\vartheta^0_j$ is the log-odds of training accuracy. The penalty strength is selected on the training set, and the weights are $\vartheta$ truncated at zero. (4) Semi-supervised Dawid--Skene: labeled items are treated as known labels, and the iteration starts from the one-coin estimate or from the prior.

\textbf{Results.} Table~\ref{tab:C.7} gives the Sharpe paired differences of JudgeFolio against each of these baselines on the test set. Every baseline except one-coin + prior is significantly lower at every budget. For one-coin + prior the interval includes zero at $k=$ 2, 10, and 25, and the baseline is significantly lower at the other budgets. JudgeFolio-1 is significantly higher than all seven baselines at every budget (0.0103 to 0.1157). On the training set (Supplementary Table S5), the medians of JudgeFolio against each baseline are positive at every budget.

\begin{table}[!htbp]
\caption{Baselines with training-set judge accuracy as the prior: Sharpe paired differences JudgeFolio $-$ baseline (test set, human-majority labels, medians over data sources). * marks a family-clustered bootstrap 95\% interval that excludes zero.}\label{tab:C.7}
\centering
\footnotesize\setlength{\tabcolsep}{4pt}
\begin{tabularx}{\textwidth}{@{}>{\hsize=1.00\hsize\raggedright\arraybackslash}Xcccccccccc@{}}
\toprule
JudgeFolio $-$ baseline & 0 & 1 & 2 & 5 & 10 & 25 & 50 & 100 & 200 & Full pool \\
\midrule
One-coin + prior (Beta conjugate) & +0.0161* & +0.0137* & +0.0242 & +0.0223* & +0.0106 & +0.0065 & +0.0139* & +0.0304* & +0.0648* & +0.1024* \\
Weighting by training accuracy (log-odds) & +0.0161* & +0.0217* & +0.0256* & +0.0528* & +0.0654* & +0.0872* & +0.1033* & +0.1071* & +0.1393* & +0.1473* \\
Weighting by training accuracy (excess over the chance level) & +0.0161* & +0.0216* & +0.0259* & +0.0529* & +0.0655* & +0.0872* & +0.1034* & +0.1075* & +0.1387* & +0.1466* \\
Ridge logistic stacking centered at the prior & +0.0161* & +0.0184* & +0.0240* & +0.0353* & +0.0458* & +0.0359* & +0.0488* & +0.0422* & +0.0502* & +0.0555* \\
Dawid--Skene (labeled items as known labels) & +0.0188* & +0.0238* & +0.0340* & +0.0449* & +0.0623* & +0.0839* & +0.0969* & +0.1062* & +0.1091* & +0.1228* \\
Semi-supervised Dawid--Skene (one-coin initialization) & +0.0188* & +0.0245* & +0.0340* & +0.0449* & +0.0619* & +0.0770* & +0.0741* & +0.0996* & +0.1091* & +0.1228* \\
Semi-supervised Dawid--Skene (prior initialization) & +0.0187* & +0.0238* & +0.0340* & +0.0449* & +0.0623* & +0.0838* & +0.0903* & +0.1038* & +0.1091* & +0.1228* \\
\bottomrule
\end{tabularx}
\end{table}

\textbf{Baselines with the skill prior of JudgeFolio.} The baselines above receive training-set accuracy. We also hand the same methods the skill prior of JudgeFolio unchanged, to see whether the difference remains. The prior accuracy is the prior mean of \eqref{eq:7} at $k=0$ plus the chance level, $\alpha^0_j=m_0+\sigma_0b\,\hat g_j+1/\bar K$, and the prior variance is $v_0=\sigma_0^2(1-b^2)$. The five baselines are as follows; other settings are as above.

\begin{enumerate}
\item Log-odds weights on the posterior mean of JudgeFolio: $\tilde\alpha_j=\tilde\mu_j+1/\bar K$ with $\tilde\mu$ the posterior mean of \eqref{eq:8}, and weights of the one-coin form, $\max\{\log[(\bar K-1)\tilde\alpha_j/(1-\tilde\alpha_j)],0\}$. It uses exactly the same mean as JudgeFolio and differs only in the form of the weights.
\item One-coin + skill prior: $\alpha^0_j$ is the mean of a Beta prior that is combined with the counts of correct votes on the labeled items. The prior is worth $\bar\alpha^0(1-\bar\alpha^0)/v_0$ items, which gives it the weight against the labeled items that the skill prior has in \eqref{eq:8} when $m$ and $s$ take their prior values $m_0$ and $\sigma_0$; the median is 174 items over the test tasks.
\item Weighting by the skill prior alone: the weights are the log-odds of $\alpha^0_j$, without labeled items.
\item Ridge logistic stacking centered at the skill prior: the regularization center $\vartheta^0_j$ is the log-odds of $\alpha^0_j$, and the penalty strength is selected on the training set by the same rule as above.
\item Semi-supervised Dawid--Skene: labeled items are treated as known labels, and the iteration starts from $\tilde\alpha$.
\end{enumerate}

\begin{figure}[!htbp]
\centering
\includegraphics[width=\textwidth]{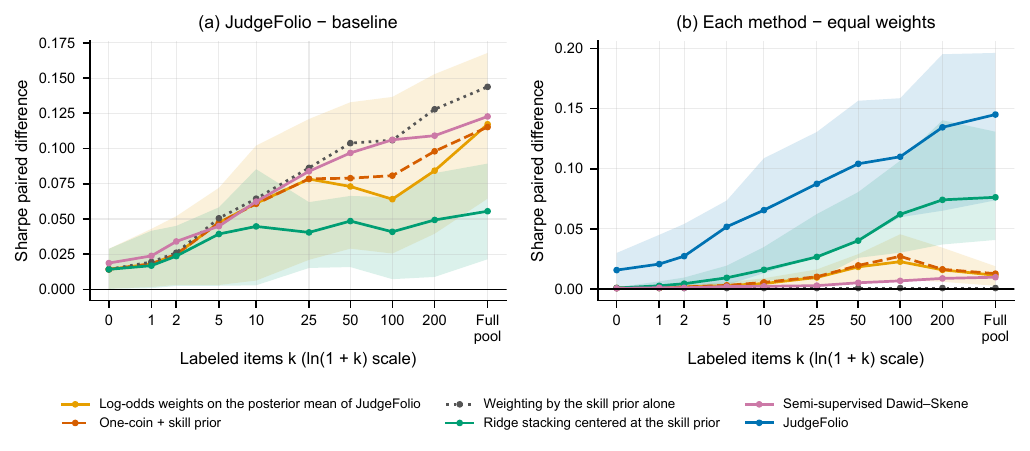}
\caption{Giving the skill prior of JudgeFolio to other methods (test set, human-majority labels, medians over data sources). (a) Sharpe paired differences JudgeFolio $-$ baseline; (b) Sharpe paired differences of each baseline and of JudgeFolio against equal weights. Bands are family-clustered bootstrap 95\% intervals (three shown). Horizontal axis as in Figure~\ref{fig:2}.}\label{fig:C.5}
\end{figure}

\textbf{All five baselines are significantly below both versions at every budget.} On the test set the Sharpe paired differences of JudgeFolio against the five baselines range from 0.0143 to 0.1438, and those of JudgeFolio-1 from 0.0179 to 0.1150, with every interval excluding zero (Figure~\ref{fig:C.5}a). The same holds on the training set (Supplementary Table S19).

\textbf{With the same mean, the difference is the form of the weights.} Baseline 1 uses the same posterior mean as JudgeFolio, yet it exceeds equal weights by only 0.0009 to 0.0228, against 0.0158 to 0.1451 for JudgeFolio (Figure~\ref{fig:C.5}b). The skill prior pulls the judge accuracies close together, and log-odds map such small differences into nearly uniform weights. The effective number of judges of this baseline is at least 29.1 at every budget, against 6.1 to 15.9 for JudgeFolio. When judge errors are correlated, the tangency portfolio tilts more strongly for the same differences (Proposition~\ref{prop:1}). Without labeled items both use only the skill prior: log-odds weighting exceeds equal weights by 0.0009, and JudgeFolio by 0.0158.

Ridge stacking does not pass through log-odds and fits the weights directly on the labeled items, and it is the closest of the five to JudgeFolio. For $k\ge25$ its effective number of judges falls to between 11.5 and 17.2, and it remains below JudgeFolio by 0.0405 to 0.0555. Baselines 1 and 2 are significantly below one-coin without a prior for $k\ge10$ (by up to 0.0596): the stronger the prior, the closer the accuracies and the more uniform the log-odds weights. The one-coin + prior baseline with training accuracy uses a much weaker prior (worth 6.7 items), which carries less than half of the weight after 10 labeled items. It is significantly above baselines 1 and 2 for $k\ge1$. For semi-supervised Dawid--Skene, the changed initial value moves the Sharpe by less than 0.0001 relative to its counterpart with training accuracy.

\subsection{Random Item Selection}\label{sec:C.5}

\begin{figure}[!htbp]
\centering
\includegraphics[width=\textwidth]{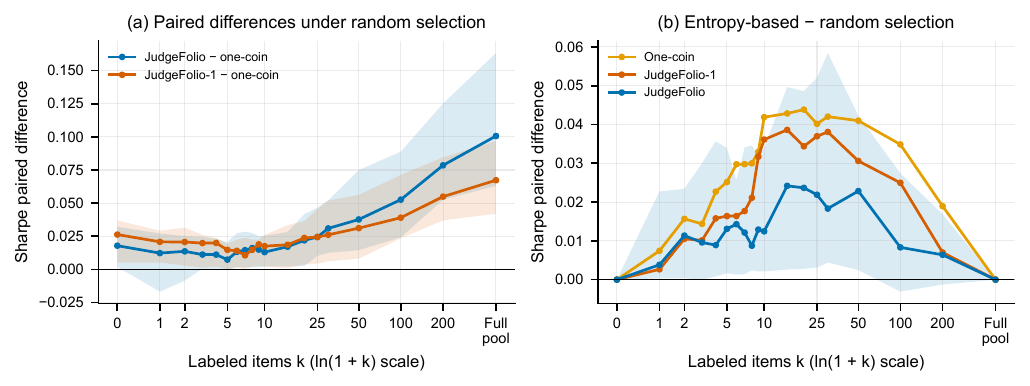}
\caption{Random item selection (test set, human-majority labels, medians over data sources). (a) Sharpe paired differences of JudgeFolio and JudgeFolio-1 against one-coin under random selection, with family-clustered bootstrap 95\% intervals as bands; (b) Sharpe paired differences between entropy-based and random selection for the same method. The band is the 95\% interval of JudgeFolio. Horizontal axis as in Figure~\ref{fig:2}.}\label{fig:C.6}
\end{figure}

We replace selection by vote entropy with $k$ items drawn at random from the labeling pool and change nothing else. Figure~\ref{fig:C.6}a shows the Sharpe paired differences of the two versions against one-coin under random selection, and Figure~\ref{fig:C.6}b the difference between entropy-based and random selection for the same method. Table~\ref{tab:C.8} lists the values on the coarse grid.

\textbf{Under random selection the advantage of both versions over one-coin is larger.} JudgeFolio is significantly above one-coin at 15 of the 19 budgets (5 under entropy-based selection) and at no budget significantly below. JudgeFolio-1 is significantly above one-coin at every budget. Between the two versions, under random selection JudgeFolio is significantly lower at $k=$ 1 ($-$0.0030), its median is no lower than that of JudgeFolio-1 for $k\ge4$, and it is significantly higher at $k=$ 20, 50, 100, 200, and the full pool.

\textbf{Entropy-based selection helps every method, and it helps one-coin, which uses only the labeled items, the most.} The Sharpe difference between entropy-based and random selection is significantly positive for JudgeFolio at every $k$ from 1 to 50, with a maximum of 0.0242. The maximum is 0.0386 for JudgeFolio-1 and 0.0439 for one-coin. The priors already provide part of the information that separates the judges, so the selection rule matters less for JudgeFolio.

\begin{table}[!htbp]
\caption{Sharpe paired differences under random selection (first three rows; every method selects at random) and between entropy-based and random selection for the same method (last three rows). Test set, human-majority labels, medians over data sources; * marks a family-clustered bootstrap 95\% interval that excludes zero.}\label{tab:C.8}
\centering
\footnotesize\setlength{\tabcolsep}{4pt}
\begin{tabularx}{\textwidth}{@{}>{\hsize=1.00\hsize\raggedright\arraybackslash}Xcccccccccc@{}}
\toprule
Paired difference & 0 & 1 & 2 & 5 & 10 & 25 & 50 & 100 & 200 & Full pool \\
\midrule
JudgeFolio $-$ one-coin & +0.0179* & +0.0123 & +0.0136 & +0.0074 & +0.0131* & +0.0245* & +0.0377* & +0.0526* & +0.0785* & +0.1006* \\
JudgeFolio $-$ JudgeFolio-1 & $-$0.0010 & $-$0.0030* & $-$0.0015 & +0.0003 & +0.0046 & +0.0043 & +0.0070* & +0.0160* & +0.0187* & +0.0231* \\
JudgeFolio-1 $-$ one-coin & +0.0263* & +0.0208* & +0.0207* & +0.0147* & +0.0175* & +0.0244* & +0.0311* & +0.0390* & +0.0549* & +0.0673* \\
Vote entropy $-$ random: JudgeFolio & +0.0000 & +0.0038* & +0.0114* & +0.0131* & +0.0125* & +0.0219* & +0.0229* & +0.0083 & +0.0064 & +0.0000 \\
Vote entropy $-$ random: JudgeFolio-1 & +0.0000 & +0.0027 & +0.0105* & +0.0164* & +0.0361* & +0.0370* & +0.0306* & +0.0250* & +0.0070* & +0.0000 \\
Vote entropy $-$ random: one-coin & +0.0000 & +0.0074 & +0.0157 & +0.0252 & +0.0419* & +0.0402* & +0.0410* & +0.0349* & +0.0190* & +0.0000 \\
\bottomrule
\end{tabularx}
\end{table}

\subsection{Bias from Entropy-Based Selection}\label{sec:C.6}

The items selected by vote entropy are those on which the judges disagree most. On these items both the accuracy of the judges and the correlation among them differ from the held-out evaluation set. Yet \eqref{eq:8} uses the sample mean on the labeled items, \eqref{eq:B.4} mixes the panel average on the labeled items into the level, and \eqref{eq:9} uses the covariance on the labeled items. This section measures these biases and their effect on Sharpe. On the same split we label $k$ items by vote entropy and $k$ items at random and compare the quantities used by the method with their values on the held-out evaluation set. The latter require the gold labels of the evaluation set and are descriptive only. Below, the panel average is the cross-sectional mean of the mean excess returns of the judges (accuracy minus $1/K$, \Sec \ref{sec:3.1}). Figure~\ref{fig:C.7} shows the test set; the values and the training-set results are in Supplementary Table S18.

\textbf{The level is biased downward, most at $k=100$.} With 1 to 25 labeled items, the panel average on the labeled items is 33.0 to 35.3 pp below that of the held-out evaluation set. Under random selection the two differ by 0.2 to 1.8 pp, never significantly. The level $m$ weights the prior level $m_0$ and the panel average on the labeled items by $\kappa_m$ and $k$, \eqref{eq:B.4}, so at small $k$ the prior dominates and the bias is small. The panel average of the posterior mean $\tilde\mu$ is 4.1 pp below the evaluation set at $k=0$, which is the gap between the prior level and the test task. It is 9.3 pp below at $k=10$, 17.9 pp below at $k=100$, and differs by 0.2 pp at the full pool (Figure~\ref{fig:C.7}a). On the training set the prior level differs from the evaluation set by 0.1 pp, and the panel average of $\tilde\mu$ is 16.8 pp below at $k=100$.

\textbf{The correlation on the labeled items is close to 0, and the correlation in $\tilde\Sigma$ is sustained by the prior.} For $k\le10$, the average correlation of judge returns on the items selected by vote entropy ranges from $-$0.02 to $-$0.01, against 0.63 on the evaluation set. Under random selection it already reaches 0.50 at $k=10$. Equation \eqref{eq:9} weights the labeled-item covariance and the correlation prior by $k$ and $\nu$, and the average correlation of $\tilde\Sigma$ ranges from 0.54 to 0.60 across budgets (Figure~\ref{fig:C.7}b).

\textbf{Replacing the level with its value on the evaluation set leaves Sharpe almost unchanged.} We keep the differences of $\tilde\mu$ across judges, replace its panel average with the value on the evaluation set, and recompute the tangency portfolio. The change in Sharpe is at most 0.0002 for $k\le50$, +0.0027 at $k=100$ (significant, but the lower end of the interval [+0.0000, +0.0073] is +0.00001, so we do not treat the difference as robust), and +0.0029 at $k=200$, with an interval that includes zero. On the training set it is at most 0.0004 at every budget and never significant. This change uses the gold labels of the evaluation set and is not available to the method. What is available is to keep the level at its prior value $m_0$ without mixing in the labeled items. The change in Sharpe is at most 0.0011 and not significant on either set (Figure~\ref{fig:C.7}c). A level that is too low makes the tilt stronger. At $k=100$, replacing the level with the evaluation-set value raises the effective number of judges from 6.1 to 7.1 (10.2 under random selection, 7.9 at the full pool).

\textbf{The loss from the labeled-item covariance is at most 0.0008 up to 50 items.} The mean still uses the $k$ items selected by vote entropy, and $\hat\Sigma_{\mathrm{LW}}$ uses $k$ items selected at random. This requires $k$ additional labels and serves only as a decomposition. For $k\le50$ the change in Sharpe is at most 0.0008; it is significant at $k=5$ and 10, at +0.0004 and +0.0005. At $k=100$ and 200 the sign reverses: with randomly selected items Sharpe is lower by 0.0038 and 0.0055 (significant). The training set shows the same directions, significant at $k=200$.

\textbf{The gain from entropy-based selection comes from the mean step.} JudgeFolio has a higher Sharpe with entropy-based than with random selection, by 0.0114 to 0.0229 for $k$ from 2 to 50 (Appendix~\ref{sec:C.5}). With the mean from entropy-selected items and $\hat\Sigma_{\mathrm{LW}}$ from randomly selected items, it is above random selection by 0.0119 to 0.0217. Conversely, with the mean from randomly selected items and $\hat\Sigma_{\mathrm{LW}}$ from entropy-selected items, it is below random selection by 0.0000 to 0.0021. The correlation between the accuracy of the judges on the labeled items and their accuracy on the evaluation set is significantly higher under entropy-based selection for $k\ge2$ on the test set (0.46 against 0.29 at $k=10$). On the training set it is significantly lower at $k=1$ and 2 and not significantly different for $k$ from 5 to 100.

In sum, under entropy-based selection the level is biased downward by at most 17.9 pp, and the correlation on the labeled items is close to 0 for $k\le10$. Replacing any one of these changes Sharpe by at most 0.0055, which at every budget from 1 to 200 is smaller than the gain of entropy-based over random selection (the two selection rules coincide at $k=0$ and at the full pool).

\begin{figure}[!htbp]
\centering
\includegraphics[width=\textwidth]{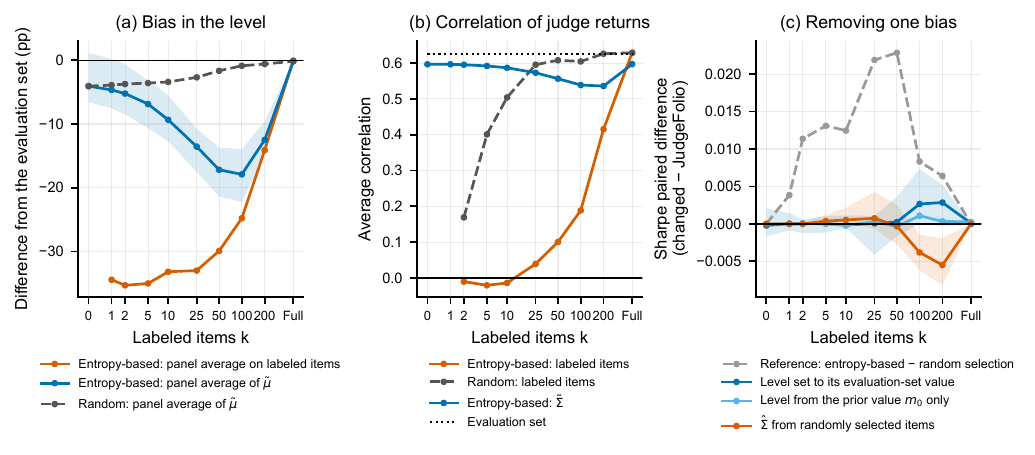}
\caption{Bias from entropy-based selection (test set, human-majority labels, medians over data sources). (a) Panel average on the labeled items and panel average of the posterior mean $\tilde\mu$, each minus the panel average on the held-out evaluation set (pp). The band is the bootstrap 95\% interval of the $\tilde\mu$ curve under entropy-based selection. (b) Average correlation of judge returns: on the labeled items, in $\tilde\Sigma$, and on the evaluation set. (c) Sharpe paired differences against JudgeFolio after one component is changed, with 95\% intervals as bands; the gray dashed line is JudgeFolio with entropy-based minus random selection. Horizontal axis as in Figure~\ref{fig:2}.}\label{fig:C.7}
\end{figure}

\subsection{Pooled Budgets and Simultaneous Intervals}\label{sec:C.7}

The intervals of \Sec \ref{sec:4.1} are given budget by budget without a correction for multiple comparisons. The 19 budgets share the same splits, the items labeled at a small $k$ are contained in those labeled at a larger $k$, and the results at different budgets are correlated. Here each comparison is reduced to three numbers. The paired difference is first averaged over the grid points of a range of $k$, and the median over data sources and its interval are then computed as in \Sec \ref{sec:4.1}. The three ranges are $k$ from 1 to 10 (10 grid points), $k$ from 1 to 50 (15 points), and $k$ from 100 to the full pool (3 points). The ranges were chosen after the per-budget results had been seen and are not prespecified endpoints.

\begin{figure}[!htbp]
\centering
\includegraphics[width=\textwidth]{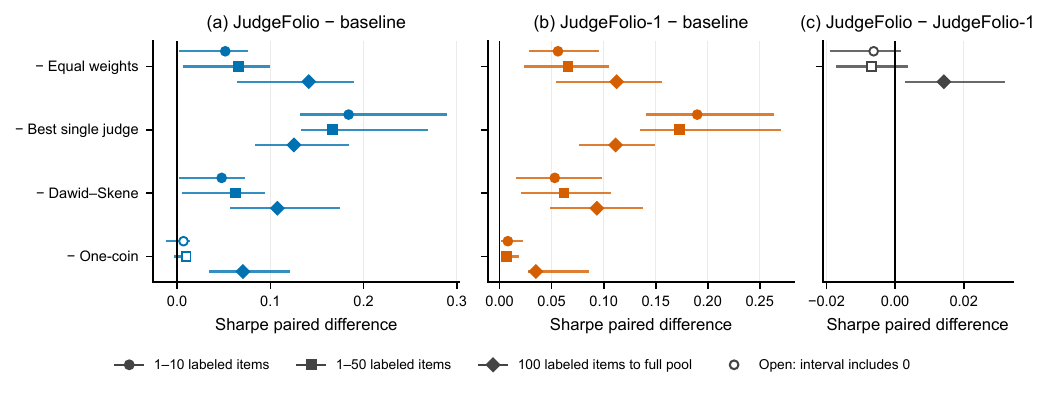}
\caption{Pooled Sharpe paired differences (test set, human-majority labels, medians over 32 data sources). The paired difference is first averaged over the grid points of the range; horizontal lines are family-clustered bootstrap 95\% intervals, and filled markers indicate intervals that exclude zero. (a) JudgeFolio minus each baseline; (b) JudgeFolio-1 minus each baseline; (c) JudgeFolio minus JudgeFolio-1.}\label{fig:C.8}
\end{figure}

\textbf{The conclusions of the body survive pooling.} Both versions are significantly above equal weights, the best single judge, and Dawid--Skene in all three ranges (Figure~\ref{fig:C.8}). Against one-coin, JudgeFolio-1 is significantly higher in all three ranges. For JudgeFolio the intervals of the two ranges up to 50 items include zero, and with 100 or more items it is higher by 0.0706. Between the two versions, the intervals of the two ranges up to 50 items include zero, and with 100 or more items JudgeFolio is higher by 0.0142, significant. The significant cells are the same under expert labels; on the training set every comparison is significant except the two versions in the two ranges up to 50 items. The values of Figure~\ref{fig:C.8} and these two sets of results are in Supplementary Table S17.

\textbf{Simultaneous intervals.} For each comparison we also compute a simultaneous 95\% bootstrap band over all of its budgets. Each bootstrap draw of \Sec \ref{sec:4.1} resamples the family clusters once and gives the medians at every budget, so the draws keep the dependence across budgets. At each budget the band is the interval between the $\zeta$ and $1-\zeta$ quantiles of the draws, where $\zeta$ is the largest value for which at least 95\% of the draws lie inside the band at all budgets \citep{montielolea2019simultaneous}. The quantiles are order statistics: at each budget a share $\zeta$ of the draws is cut off at either end, and the band is the closed interval spanned by the remaining draws. We use 200,000 draws; the first 2,000 are the draws of the pointwise intervals of \Sec \ref{sec:4.1}. For the eight Sharpe comparisons of the two versions with the four baselines, $\zeta$ ranges from 0.0039 to 0.0083, against 0.025 for the pointwise intervals.

\textbf{The bands change little against equal weights, the best single judge, and Dawid--Skene, and remove about half of the significant budgets against one-coin.} In Sharpe, both versions remain significantly above the best single judge at all 18 budgets, and JudgeFolio-1 remains significantly above equal weights and Dawid--Skene at all 19. JudgeFolio is significantly above equal weights at 18 budgets (not at $k=0$) and above Dawid--Skene at 17 (not at $k=0$ and $k=1$). Against one-coin, JudgeFolio is significantly higher at 3 budgets ($k\ge100$; 5 pointwise) and JudgeFolio-1 at 8 ($k=0$, 15 to 30, and $k\ge100$; 17 pointwise). A single band over all 150 intervals of the eight comparisons ($\zeta=$0.0013) leaves 14, 3, 18, and 16 significant budgets for JudgeFolio against equal weights, one-coin, the best single judge, and Dawid--Skene, and 18, 6, 18, and 19 for JudgeFolio-1. Between the two versions, JudgeFolio stays significantly higher at $k=200$ and the full pool in both metrics. The other pointwise differences are no longer significant: JudgeFolio higher at $k=100$ in accuracy, and JudgeFolio-1 higher at $k=1$ and 25 in Sharpe and at $k=6$ and 7 in accuracy (\Sec \ref{sec:4.3}). Against JudgeFolio (no prior), JudgeFolio-1 is significantly higher at 5 budgets (11 pointwise) and still significantly lower at $k=200$ and the full pool, and JudgeFolio is significantly higher at none (3 pointwise).

\textbf{Accuracy, a symmetric band, and the number of draws.} In accuracy the band over one comparison leaves 8, 3, 17, and 8 significant budgets for JudgeFolio and 14, 4, 14, and 9 for JudgeFolio-1 (against equal weights, one-coin, the best single judge, and Dawid--Skene, in this order). The pointwise counts are 11, 4, 18, and 10 for JudgeFolio and 15, 6, 15, and 12 for JudgeFolio-1. We report the quantile band because it has the form of the percentile intervals of \Sec \ref{sec:4.1}. A second band \citep{montielolea2019simultaneous} has the form estimate $\pm\,c$ bootstrap standard deviations. For each comparison, $c$ is the 95\% quantile over the draws of the largest absolute deviation from the estimate across its budgets, each deviation in units of the bootstrap standard deviation at its budget. This band leaves fewer significant budgets in Sharpe: 7, 1, 17, and 6 for JudgeFolio and 9, 2, 18, and 8 for JudgeFolio-1. In accuracy it leaves 0, 0, 12, and 0 for JudgeFolio and 0, 1, 9, and 0 for JudgeFolio-1. It is symmetric about the estimate, and at 60 of the 150 intervals its lower end is below the smallest of the 200,000 draws. Across five other bootstrap seeds, two counts of the previous paragraph change by one: JudgeFolio-1 against one-coin (9 budgets in two seeds) and JudgeFolio against equal weights under the band over all 150 intervals (15 in one seed). With 200,000 draws in place of 2,000, three of the 16 pointwise counts also change by one: JudgeFolio-1 against one-coin in Sharpe (18 budgets), and JudgeFolio against equal weights and Dawid--Skene in accuracy (10 and 9 budgets). The budgets that change are $k=4$, $k=8$, and $k=10$, in this order, so the accuracy gain of JudgeFolio over equal weights remains significant at every budget of 10 items or more (\Sec \ref{sec:4.2}). Supplementary Table S21 gives all counts and the lower ends of the bands.

\subsection{Results by Data Source and Judge Weights}\label{sec:C.8}

\begin{figure}[!htbp]
\centering
\includegraphics[width=\textwidth]{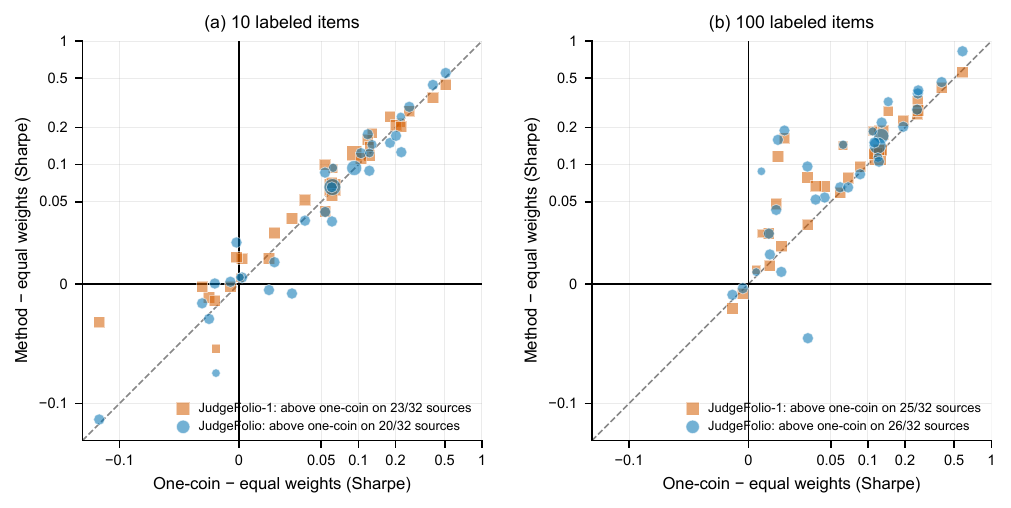}
\caption{Sharpe gains by data source (test set, human-majority labels): one-coin minus equal weights on the horizontal axis and the method minus equal weights on the vertical axis. Each point is a data source with area proportional to its number of items, and the dashed line is the diagonal. (a) 10 labeled items; (b) 100 labeled items. Axes are linear within $\pm$0.05 and logarithmic outside.}\label{fig:C.9}
\end{figure}

\textbf{Results by data source.} The body reports medians over data sources. Figure~\ref{fig:C.9} plots the 32 data sources of the test set one by one. The horizontal axis is the Sharpe of one-coin minus equal weights, the vertical axis is the Sharpe of each version minus equal weights. Above the diagonal the method is higher than one-coin. With 10 labeled items JudgeFolio-1 is above one-coin on 23 data sources and JudgeFolio on 20; with 100 labeled items the counts are 25 and 26. Against equal weights, both versions are higher on 26 data sources with 10 labeled items, and on 30 and 29 with 100. Data sources where one-coin gains much over equal weights are also those where the two versions gain much. Most points lie close to the diagonal and move above it at 100 labeled items.

\begin{figure}[!htbp]
\centering
\includegraphics[width=\textwidth]{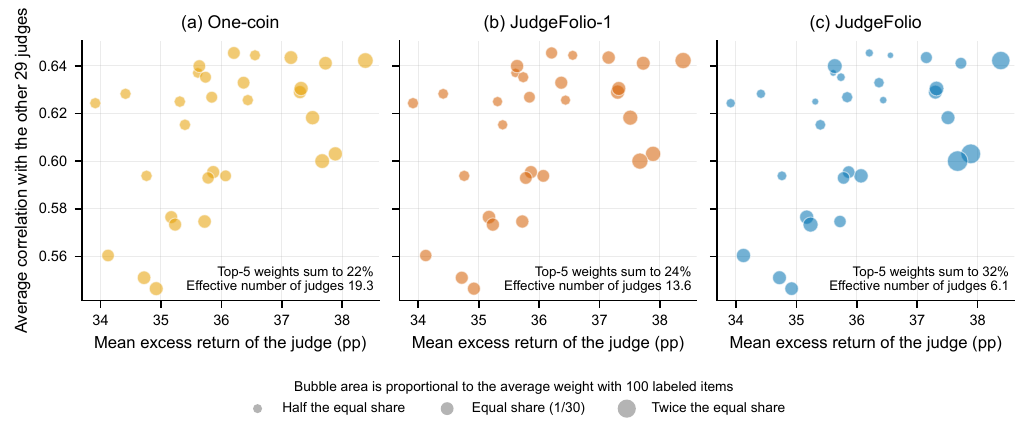}
\caption{Weights given to the 30 judges with 100 labeled items (test set, human-majority labels; tasks are averaged within a data source and then over data sources). The horizontal axis is the mean excess return of the judge on the held-out evaluation set, the vertical axis its average correlation with the returns of the other 29 judges. The bubble area is proportional to the weight. (a) One-coin; (b) JudgeFolio-1; (c) JudgeFolio. The effective number of judges shown in each panel is the median over data sources.}\label{fig:C.10}
\end{figure}

\begin{figure}[!htbp]
\centering
\includegraphics[width=4.96in]{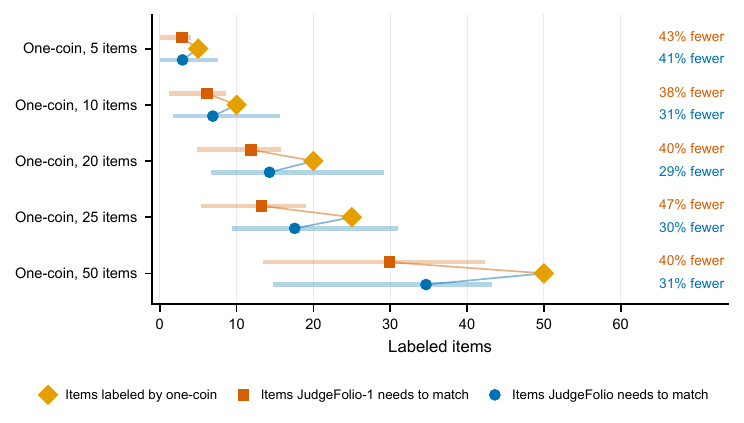}
\caption{Number of labeled items needed to match one-coin (test set, human-majority labels). Diamonds are the items labeled by one-coin. Squares and dots are the first budgets at which the median Sharpe paired difference of JudgeFolio-1 and JudgeFolio against one-coin is nonnegative, with family-clustered bootstrap 95\% intervals as thick lines. The share of labels saved relative to one-coin is shown on the right.}\label{fig:C.11}
\end{figure}

Figure~\ref{fig:C.10} shows the weights that three methods give to the 30 judges with 100 labeled items, and Figure~\ref{fig:C.11} is the graphical version of Table~\ref{tab:C.6}.

\textbf{Who receives the weight.} The weights in Figure~\ref{fig:C.10} are averaged over tasks. For one-coin the five largest weights sum to 22\%, and the largest weight is 1.5 times the equal-weight share. JudgeFolio gives 32\% of the weight to five judges, its largest weight is 2.6 times the equal-weight share, and 6 judges receive less than half of the equal-weight share. We regress the weight of each judge on its skill (mean excess return on the held-out evaluation set) and on its average correlation with the other judges. One standard deviation of skill adds 0.44 equal-weight shares under JudgeFolio and 0.17 under one-coin. At equal skill, one standard deviation of correlation removes 0.38 equal-weight shares under JudgeFolio and 0.11 under one-coin. JudgeFolio-1 lies between the two.

\subsection{The Two Versions and JudgeFolio (no prior)}\label{sec:C.9}

\begin{figure}[!htbp]
\centering
\includegraphics[width=\textwidth]{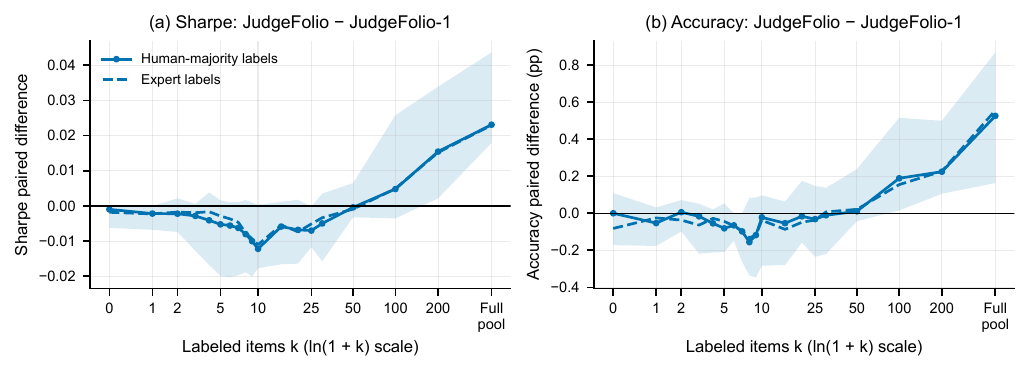}
\caption{JudgeFolio minus JudgeFolio-1 (test set, medians over data sources): (a) Sharpe ratio; (b) weighted-majority accuracy (percentage points). Bands are family-clustered bootstrap 95\% intervals under human-majority labels, and dashed lines show expert labels. The horizontal axis follows Figure~\ref{fig:2}.}\label{fig:C.12}
\end{figure}

Figure~\ref{fig:C.12} plots the Sharpe and accuracy differences between the two versions at all 19 budgets (\Sec \ref{sec:4.3}).

\textbf{The two versions differ in tilt strength and in the covariance of labeled items.} The tilt strength $\lambda_\psi$ of JudgeFolio-1 is at most 4, and its effective number of judges ranges from 13.5 to 18.0. The tilt of JudgeFolio grows with the evidence (Proposition~\ref{prop:3} (ii)), and its effective number of judges falls from 15.9 at $k=0$ to 6.1 at $k=100$. The labeled-item covariance carries weight $k/(\nu+k)$ in $\tilde\Sigma$, only 8\% at $k=50$ and 26\% at $k=200$. Using the prior covariance alone changes Sharpe by at most 0.0012 for $k\le50$ and lowers it significantly at $k=100$, $k=200$, and the full pool, by 0.0040, 0.0090, and 0.0124. This is the same order as the gap between the two versions.

\textbf{JudgeFolio (no prior).} Table~\ref{tab:C.9} gives, at all 19 budgets, the paired differences of JudgeFolio (no prior), defined in \Sec \ref{sec:3.6}, against equal weights and one-coin and of JudgeFolio-1 and JudgeFolio against it. In Sharpe, JudgeFolio (no prior) is significantly above equal weights for $k\ge9$; it is significantly below one-coin at $k=3$, 5, 6, 7, and 9 and significantly above it for $k\ge100$. JudgeFolio-1 is significantly above JudgeFolio (no prior) at 11 budgets ($k=0$, 3 to 10, 30, and 50) and significantly below it at $k=200$ and the full pool. JudgeFolio is significantly above JudgeFolio (no prior) at $k=0$, 7, and 8 and at no budget significantly below it. In accuracy, JudgeFolio (no prior) is significantly above one-coin for $k\ge50$, JudgeFolio-1 is significantly below JudgeFolio (no prior) at $k=200$ and the full pool, and JudgeFolio does not differ significantly from it at any budget. Against Dawid--Skene and the best single judge, the Sharpe of JudgeFolio (no prior) is significantly higher for $k\ge10$ and for $k\ge1$, respectively. JudgeFolio-1 and JudgeFolio (no prior) differ in the priors and in the form of the weights, so their difference is not the contribution of the priors alone; that contribution is the difference between JudgeFolio and JudgeFolio (no prior), given in Table~\ref{tab:C.3} and Appendix~\ref{sec:E.1}. On the training set, the Sharpe of JudgeFolio is significantly above that of JudgeFolio (no prior) for all $k\le100$ (Appendix~\ref{sec:C.2}) and above that of JudgeFolio-1 for $k\ge200$ (Figure~\ref{fig:C.4}); JudgeFolio-1 is significantly above JudgeFolio (no prior) for $k\le100$ and significantly below it at the full pool.

\begin{table}[!htbp]
\caption{Paired differences on the test set (human-majority labels, medians over 32 data sources): JudgeFolio (no prior) against equal weights and one-coin, and JudgeFolio-1 and JudgeFolio against JudgeFolio (no prior). (a) Sharpe ratio; (b) weighted-majority accuracy in percentage points. * marks a family-clustered bootstrap 95\% interval that excludes zero. One-coin at $k=0$ is its unsupervised version, and JudgeFolio (no prior) at $k=0$ is equal weights.}\label{tab:C.9}
\centering
\small\setlength{\tabcolsep}{5pt}
\begin{tabularx}{\textwidth}{@{}l>{\hsize=1.06\hsize\centering\arraybackslash}X>{\hsize=0.92\hsize\centering\arraybackslash}X>{\hsize=1.04\hsize\centering\arraybackslash}X>{\hsize=0.98\hsize\centering\arraybackslash}X@{}}
\toprule
$k$ & JudgeFolio (no prior) $-$ equal weights & JudgeFolio (no prior) $-$ one-coin & JudgeFolio-1 $-$ JudgeFolio (no prior) & JudgeFolio $-$ JudgeFolio (no prior) \\
\midrule
\multicolumn{5}{@{}l}{(a) Sharpe ratio} \\
0 & +0.0000 & $-$0.0001 & +0.0304* & +0.0158* \\
1 & +0.0112 & +0.0000 & +0.0109 & +0.0089 \\
2 & +0.0143 & +0.0000 & +0.0118 & +0.0219 \\
3 & +0.0089 & $-$0.0025* & +0.0111* & +0.0129 \\
4 & +0.0170 & $-$0.0093 & +0.0141* & +0.0088 \\
5 & +0.0186 & $-$0.0113* & +0.0204* & +0.0091 \\
6 & +0.0282 & $-$0.0099* & +0.0207* & +0.0109 \\
7 & +0.0421 & $-$0.0077* & +0.0167* & +0.0085* \\
8 & +0.0468 & $-$0.0078 & +0.0146* & +0.0084* \\
9 & +0.0455* & $-$0.0078* & +0.0165* & +0.0084 \\
10 & +0.0487* & $-$0.0106 & +0.0165* & +0.0077 \\
15 & +0.0385* & $-$0.0048 & +0.0140 & +0.0061 \\
20 & +0.0564* & $-$0.0031 & +0.0137 & +0.0071 \\
25 & +0.0634* & $-$0.0050 & +0.0142 & +0.0052 \\
30 & +0.0581* & $-$0.0026 & +0.0140* & +0.0111 \\
50 & +0.0924* & +0.0005 & +0.0095* & +0.0086 \\
100 & +0.1216* & +0.0246* & $-$0.0029 & +0.0034 \\
200 & +0.1254* & +0.0718* & $-$0.0174* & $-$0.0020 \\
Full pool & +0.1372* & +0.1075* & $-$0.0246* & +0.0017 \\
\addlinespace
\multicolumn{5}{@{}l}{(b) Accuracy (pp)} \\
0 & +0.00 & $-$0.01 & +0.18 & +0.06 \\
1 & +0.13 & +0.00 & +0.07 & $-$0.00 \\
2 & +0.23 & +0.00 & $-$0.03 & +0.17 \\
3 & +0.29 & $-$0.03 & +0.00 & +0.16 \\
4 & +0.44 & $-$0.09 & +0.09 & +0.09 \\
5 & +0.48 & $-$0.10 & +0.11 & +0.13 \\
6 & +0.67 & $-$0.03 & +0.06 & +0.09 \\
7 & +0.88 & $-$0.05 & +0.13 & +0.06 \\
8 & +1.02* & $-$0.06 & +0.07 & +0.07 \\
9 & +0.95 & $-$0.05 & +0.11 & +0.09 \\
10 & +0.99* & $-$0.06 & +0.06 & +0.08 \\
15 & +1.07* & +0.00 & +0.09 & $-$0.05 \\
20 & +1.22* & +0.01 & +0.08 & $-$0.02 \\
25 & +1.26* & $-$0.03 & +0.12 & +0.02 \\
30 & +1.28* & +0.04 & +0.09 & +0.05 \\
50 & +1.85* & +0.18* & +0.08 & +0.07 \\
100 & +2.20* & +0.56* & $-$0.07 & +0.05 \\
200 & +2.53* & +1.26* & $-$0.33* & $-$0.03 \\
Full pool & +2.64* & +2.35* & $-$0.60* & $-$0.04 \\
\bottomrule
\end{tabularx}
\end{table}

\subsection{Results with Means over Data Sources}\label{sec:C.10}

Comparisons in this paper are summarized by the median over data sources of the paired difference, and Figure~\ref{fig:2} plots the mean of each method (values in Supplementary Tables S12b and S12d). Its horizontal axis is equally spaced in $\ln(1+k)$, and the rightmost point is the full pool, plotted at $k=475$. Table~\ref{tab:C.10} repeats Table~\ref{tab:1} with means and adds JudgeFolio (no prior); its intervals come from the same family-clustered bootstrap, with the mean as the statistic. Means are additive, so the gap between two lines of Figure~\ref{fig:2} is the mean paired difference of the two methods.

\textbf{Sharpe.} Against equal weights, the mean difference of both versions is positive at all 19 budgets. It is significant at 18 budgets for JudgeFolio (not at $k=0$: +0.0210, interval [$-$0.0018, +0.0416]) and at all 19 for JudgeFolio-1. Against one-coin, the mean difference of JudgeFolio is positive at 17 budgets ($-$0.0014 and $-$0.0007 at $k=5$ and $k=6$) and significant at 4 ($k\ge50$), against 5 with medians. That of JudgeFolio-1 is positive at all 19 budgets and significant at 6, against 17 with medians. Against Dawid--Skene and the best single judge, the mean differences of both versions are positive at every budget, and significant at every budget except JudgeFolio against Dawid--Skene at $k=0$. At large budgets the means exceed the medians: at the full pool JudgeFolio is higher than one-coin by 0.1494 in the mean and by 0.1006 in the median.

\textbf{Accuracy.} Against equal weights, means give more significant budgets than medians: 18 against 11 for JudgeFolio, and 19 against 15 for JudgeFolio-1. Against one-coin the counts are 4 and 4 for JudgeFolio, and 14 and 6 for JudgeFolio-1. Against the best single judge, means give fewer: 5 of 18 budgets for JudgeFolio (18 with medians) and 4 for JudgeFolio-1 (15 with medians). For $k\ge50$ the mean accuracy of the best single judge is 0.03 to 0.40 pp above that of JudgeFolio-1, with intervals that include zero, and it stays below that of JudgeFolio (Figure~\ref{fig:2}b).

\textbf{JudgeFolio (no prior).} Figure~\ref{fig:2} also plots JudgeFolio (no prior), defined in \Sec \ref{sec:3.6}. The mean Sharpe difference of JudgeFolio against it is positive at 18 budgets ($-$0.0046 at $k=200$). The mean accuracy difference is positive at 10 budgets; it is negative at $k=8$ and for $k\ge15$, by at most 0.42 pp (at $k=50$). No interval of the mean excludes zero in either metric. With medians the Sharpe difference is significant at 3 budgets and the accuracy difference at none (Tables~\ref{tab:C.3} and \ref{tab:C.4}).

\textbf{Label savings.} With means in the calculation of \Sec \ref{sec:4.4}, JudgeFolio-1 saves 30\% [$-$10\%, 95\%], 40\% [$-$2\%, 80\%], and 46\% [$-$22\%, 83\%] of the labels at one-coin budgets of 5, 10, and 20 items, and 53\% [4\%, 89\%] and 86\% [53\%, 95\%] at 50 and 100 items. The intervals at 5, 10, and 20 items include zero.

\begin{table}[!htbp]
\caption{Paired differences of JudgeFolio, JudgeFolio-1, and JudgeFolio (no prior) against equal weights and one-coin, with means over data sources in place of the medians of Table~\ref{tab:1} (test set, human-majority labels). (a) Sharpe ratio; (b) weighted-majority accuracy in percentage points. * marks a family-clustered bootstrap 95\% interval of the mean that excludes zero.}\label{tab:C.10}
\centering
\small\setlength{\tabcolsep}{5pt}
\begin{tabular}{@{}lcccccc@{}}
\toprule
Method & $k=0$ & $k=10$ & $k=50$ & $k=100$ & $k=200$ & Full pool \\
\midrule
\multicolumn{7}{@{}l}{(a) Sharpe ratio, difference against equal weights} \\
JudgeFolio & +0.0210 & +0.0930* & +0.1398* & +0.1570* & +0.1736* & +0.1857* \\
JudgeFolio-1 & +0.0287* & +0.1027* & +0.1306* & +0.1365* & +0.1362* & +0.1333* \\
JudgeFolio (no prior) & +0.0000 & +0.0815* & +0.1285* & +0.1561* & +0.1782* & +0.1848* \\
\addlinespace
\multicolumn{7}{@{}l}{(a) Sharpe ratio, difference against one-coin} \\
JudgeFolio & +0.0159 & +0.0015 & +0.0233* & +0.0489* & +0.0985* & +0.1494* \\
JudgeFolio-1 & +0.0236* & +0.0111 & +0.0142* & +0.0284* & +0.0611* & +0.0970* \\
JudgeFolio (no prior) & $-$0.0051 & $-$0.0101 & +0.0121 & +0.0480* & +0.1030* & +0.1485* \\
\addlinespace
\multicolumn{7}{@{}l}{(b) Accuracy (pp), difference against equal weights} \\
JudgeFolio & +0.39 & +1.62* & +2.66* & +3.27* & +3.84* & +3.96* \\
JudgeFolio-1 & +0.60* & +1.81* & +2.42* & +2.63* & +2.79* & +2.74* \\
JudgeFolio (no prior) & +0.00 & +1.56* & +3.08* & +3.54* & +3.91* & +4.05* \\
\addlinespace
\multicolumn{7}{@{}l}{(b) Accuracy (pp), difference against one-coin} \\
JudgeFolio & +0.40 & +0.08 & +0.46* & +1.04* & +1.97* & +2.95* \\
JudgeFolio-1 & +0.61* & +0.26* & +0.23* & +0.41* & +0.93* & +1.73* \\
JudgeFolio (no prior) & +0.01 & +0.02 & +0.88* & +1.31* & +2.05* & +3.05* \\
\bottomrule
\end{tabular}
\end{table}

\subsection{Comparison with MinCq on Binary Tasks}\label{sec:C.11}

MinCq \citep{laviolette2011pacbayes,germain2015risk} minimizes the C-bound on the labeled items. With two labels and no missing votes this bound equals $1/(1+\mathrm{SR}^2)$ (Lemma~\ref{lem:1} (ii)), so MinCq and the tangency portfolio pursue the same objective. MinCq minimizes the bound by minimizing the second moment of the weighted vote margin with the first moment fixed at a prescribed value, the margin level. It uses no prior, and its weights are signed: every judge is paired with its complement, and the weight of a judge lies between $-1/p$ and $1/p$. We implement Program 1 of \citet{laviolette2011pacbayes} and choose the margin level as \citet{germain2015risk} do, by 5-fold cross-validation among 15 values spaced logarithmically from $10^{-4}$ to 1. The papers leave five points open. A missing vote counts as an abstention. The second-moment matrix is singular when $k<p$, and the minimizer is then not unique; at every $k$ we add $10^{-6}\lVert w\rVert^2$ to the objective, which makes the minimizer unique. Cross-validation is leave-one-out for $2\le k<5$; at $k=1$, or when no candidate is feasible in every fold, the margin level is the smallest candidate. A selected margin level above its largest feasible value on the labeled items is set to that value. When every judge has a zero mean margin on the labeled items, no positive margin level is feasible and MinCq uses equal weights. MinCq is not defined at $k=0$, which leaves 18 budgets. With signed weights the return of an item is divided by the sum of the absolute weights of its valid votes; for nonnegative weights this is \eqref{eq:1}. The comparison covers the binary tasks: 81 training tasks in 61 data sources and 15 test tasks in 15 data sources. The bound behind MinCq is stated for labeled items drawn at random, and items selected by vote entropy are not, so Table~\ref{tab:C.11} reports both selection rules.

\textbf{Results.} Table~\ref{tab:C.11} gives the Sharpe paired differences on the test set. Under entropy-based selection JudgeFolio is significantly above MinCq at all 18 budgets, by 0.9336 at $k=1$, 0.9072 at $k=25$, 0.1895 at $k=100$, and 0.0340 at the full pool. JudgeFolio-1 is significantly above it at the 17 budgets up to $k=200$; at the full pool the difference is +0.0068 (interval [$-$0.0004, +0.0454]). MinCq is significantly below equal weights at the 16 budgets from $k=1$ to $k=100$. Its median Sharpe is 0.0992 at $k=1$ and 0.8471 at $k=100$, against 1.0748 for equal weights, and at $k=25$ it gives negative weights to 14.5 of the 30 judges on average. Under random selection MinCq is significantly below equal weights at the 15 budgets up to $k=50$ (by 0.2723 at $k=1$ and 0.0996 at $k=25$); JudgeFolio is again significantly above MinCq at all 18 budgets and JudgeFolio-1 at 17. JudgeFolio (no prior), which like MinCq uses the labeled items alone, is also significantly above it at all 18 budgets under both selection rules. On the training set the numbers of significant budgets are the same under both selection rules: 18 for JudgeFolio and JudgeFolio (no prior), and 17 for JudgeFolio-1.

\textbf{Accuracy and two variants.} In accuracy, under entropy-based selection both versions are significantly above MinCq at the 16 budgets up to $k=100$ (JudgeFolio by 22.48 pp at $k=25$ and 0.83 pp at $k=100$). At $k=200$ and the full pool neither difference is significant (+0.04 pp for JudgeFolio and $-$0.12 pp for JudgeFolio-1 at the full pool). We also ran two variants of MinCq. In the first, the margin level is a fixed fraction of its largest feasible value in place of cross-validation, with the fraction chosen on the training set (0.75 under entropy-based and 0.9 under random selection); JudgeFolio remains significantly above it at all 18 budgets on the test set under both selection rules. The second is the transductive version of \citet{laviolette2011pacbayes} (their Program 2), which takes the second moment from all items of the task; on the test set it is at no budget significantly above MinCq under either selection rule. Supplementary Table S23 gives the comparisons with MinCq at all 18 budgets: on the test set in Sharpe and in accuracy under both selection rules, and on the training set in Sharpe under entropy-based selection.

\begin{table}[!htbp]
\caption{Sharpe paired differences involving MinCq on the binary test tasks (human-majority labels, medians over 15 data sources). (a) Every method labels the $k$ items of highest vote entropy; (b) every method labels $k$ items at random. At the full pool the two rules label the same items. MinCq is not defined at $k=0$. * marks a family-clustered bootstrap 95\% interval that excludes zero.}\label{tab:C.11}
\centering
\small\setlength{\tabcolsep}{5pt}
\begin{tabularx}{\textwidth}{@{}>{\hsize=1.00\hsize\raggedright\arraybackslash}Xccccccccc@{}}
\toprule
Paired difference & 1 & 2 & 5 & 10 & 25 & 50 & 100 & 200 & Full pool \\
\midrule
\multicolumn{10}{@{}l}{(a) Entropy-based selection} \\
JudgeFolio $-$ MinCq & +0.9336* & +0.8493* & +0.8226* & +0.8226* & +0.9072* & +0.4966* & +0.1895* & +0.0502* & +0.0340* \\
JudgeFolio-1 $-$ MinCq & +0.9309* & +0.8987* & +0.8567* & +0.8403* & +0.9378* & +0.4905* & +0.1831* & +0.0429* & +0.0068 \\
JudgeFolio (no prior) $-$ MinCq & +0.9655* & +0.9215* & +0.8057* & +0.8168* & +0.8808* & +0.4628* & +0.2086* & +0.0538* & +0.0290* \\
One-coin $-$ MinCq & +0.9655* & +0.9215* & +0.8100* & +0.8342* & +0.9312* & +0.4931* & +0.1836* & +0.0134 & $-$0.0348 \\
MinCq $-$ equal weights & $-$0.8322* & $-$0.8360* & $-$0.7933* & $-$0.6117* & $-$0.7212* & $-$0.3571* & $-$0.1262* & +0.0240 & +0.0459 \\
JudgeFolio $-$ equal weights & +0.0039* & +0.0055* & +0.0033* & +0.0133* & +0.0373* & +0.0398* & +0.0653* & +0.0651* & +0.0697* \\
\addlinespace
\multicolumn{10}{@{}l}{(b) Random selection} \\
JudgeFolio $-$ MinCq & +0.3001* & +0.1638* & +0.0769* & +0.0766* & +0.1138* & +0.1674* & +0.1400* & +0.0882* & +0.0340* \\
JudgeFolio-1 $-$ MinCq & +0.3074* & +0.1792* & +0.0997* & +0.0760* & +0.1076* & +0.1285* & +0.1010* & +0.0500* & +0.0068 \\
JudgeFolio (no prior) $-$ MinCq & +0.2824* & +0.1530* & +0.0854* & +0.0550* & +0.0900* & +0.1500* & +0.1138* & +0.0795* & +0.0290* \\
One-coin $-$ MinCq & +0.2824* & +0.1530* & +0.0835* & +0.0714* & +0.0979* & +0.1115* & +0.0466* & +0.0197 & $-$0.0348 \\
MinCq $-$ equal weights & $-$0.2723* & $-$0.1524* & $-$0.0757* & $-$0.0730* & $-$0.0996* & $-$0.1099* & $-$0.0404 & $-$0.0138 & +0.0459 \\
JudgeFolio $-$ equal weights & +0.0011 & +0.0011 & +0.0092 & +0.0111* & +0.0219* & +0.0326* & +0.0526* & +0.0631* & +0.0697* \\
\bottomrule
\end{tabularx}
\end{table}

\FloatBarrier
\section{Training Priors: Alignment, Results by Family, and the Correlation Prior}\label{sec:D}

\subsection{Gains Without Labeled Items and Prior Alignment}\label{sec:D.1}

Without labeled items the weights are determined by the priors alone, and the gain depends on the correlation between the prior direction and the true skill direction of the task, the prior alignment. The alignment requires gold labels and is used here only for post hoc analysis. The median alignment is 0.111 over the 35 test tasks and 0.157 over the 197 training tasks. The training-set number measures the same correlation as $b=0.1661$ of \Sec \ref{sec:3.4} on a different set of items. The constant $b$ uses all items of a task for the true skill direction (Appendix~\ref{sec:B.2}), whereas here, as in the main evaluation, only the held-out evaluation set is used and the 20 splits are averaged.

\textbf{The Sharpe gain increases linearly with alignment.} We regress, across tasks, the Sharpe difference between the method and equal weights at $k=0$ on the alignment. On the test set the slope is 0.204 for JudgeFolio ($R^2=0.56$, Spearman correlation 0.81) and 0.197 for JudgeFolio-1 ($R^2=0.66$, Spearman correlation 0.88). On the training set the slopes are 0.186 and 0.152 ($R^2=0.42$ and 0.40). The intercept of JudgeFolio is $-$0.001 (test set) and +0.005 (training set): on a task with zero alignment there is almost no gain without labeled items.

\begin{figure}[!htbp]
\centering
\includegraphics[width=\textwidth]{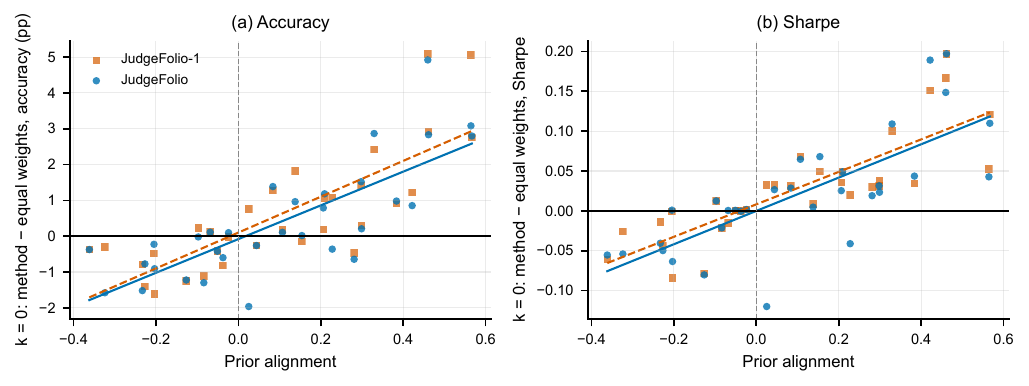}
\caption{Prior alignment (horizontal axis) and the difference between the method and equal weights (vertical axis) at $k=0$ on the 32 test data sources: (a) weighted-majority accuracy (pp), (b) Sharpe. Dots are JudgeFolio and squares JudgeFolio-1; the lines are least-squares fits to the respective 32 points, solid for JudgeFolio and dashed for JudgeFolio-1. Human-majority labels.}\label{fig:D.1}
\end{figure}

\textbf{Grouping by the sign of the alignment.} Table~\ref{tab:D.1} splits the data sources into two groups by the sign of their alignment (the alignment of a data source is the average over its tasks). The alignment is negative on 13 of the 32 test data sources and on 46 of the 138 training data sources. Where the alignment is negative, both versions are below equal weights in Sharpe and in accuracy; where it is nonnegative, both are above. For accuracy over all data sources the interval includes zero on the test set and excludes it on the training set. Figure~\ref{fig:D.1} is a scatter of the 32 test data sources with least-squares lines through the 32 points. The slopes of the Sharpe difference are 0.209 (JudgeFolio) and 0.204 (JudgeFolio-1), close to the task-level slopes above. Each 0.1 of alignment adds 0.47 and 0.50 pp to the accuracy difference.

\begin{table}[!htbp]
\caption{Method minus equal weights at $k=0$, grouped by the sign of the prior alignment (human-majority labels). Each cell gives the median over data sources, the family-clustered bootstrap 95\% interval, and the numbers of data sources on which the method is better/worse.}\label{tab:D.1}
\centering
\footnotesize\setlength{\tabcolsep}{4pt}
\begin{tabularx}{\textwidth}{@{}ll>{\hsize=0.44\hsize\raggedright\arraybackslash}X>{\hsize=1.04\hsize\centering\arraybackslash}X>{\hsize=1.26\hsize\centering\arraybackslash}X>{\hsize=1.26\hsize\centering\arraybackslash}X@{}}
\toprule
Set & Method & Metric & All (test 32 / training 138 data sources) & Alignment $<$ 0 (test 13 / training 46 data sources) & Alignment $\ge$ 0 (test 19 / training 92 data sources) \\
\midrule
Test set & JudgeFolio & Sharpe & +0.0158 [+0.0006, +0.0300] $\cdot$ 22/10 & $-$0.0213 [$-$0.0540, +0.0006] $\cdot$ 5/8 & +0.0427 [+0.0254, +0.0681] $\cdot$ 17/2 \\
Test set & JudgeFolio & Accuracy (pp) & +0.06 [$-$0.40, +0.85] $\cdot$ 17/15 & $-$0.60 [$-$1.22, $-$0.14] $\cdot$ 2/11 & +0.96 [+0.06, +1.99] $\cdot$ 15/4 \\
Test set & JudgeFolio-1 & Sharpe & +0.0304 [+0.0020, +0.0344] $\cdot$ 22/10 & $-$0.0149 [$-$0.0436, $-$0.0003] $\cdot$ 3/10 & +0.0378 [+0.0326, +0.0679] $\cdot$ 19/0 \\
Test set & JudgeFolio-1 & Accuracy (pp) & +0.18 [$-$0.34, +0.91] $\cdot$ 18/14 & $-$0.48 [$-$1.18, $-$0.16] $\cdot$ 2/11 & +1.08 [+0.30, +1.91] $\cdot$ 16/3 \\
Training set & JudgeFolio & Sharpe & +0.0188 [+0.0119, +0.0284] $\cdot$ 101/37 & $-$0.0128 [$-$0.0399, $-$0.0058] $\cdot$ 14/32 & +0.0345 [+0.0197, +0.0544] $\cdot$ 87/5 \\
Training set & JudgeFolio & Accuracy (pp) & +0.47 [+0.31, +0.70] $\cdot$ 98/40 & $-$0.42 [$-$0.73, +0.04] $\cdot$ 16/30 & +0.92 [+0.61, +1.36] $\cdot$ 82/10 \\
Training set & JudgeFolio-1 & Sharpe & +0.0207 [+0.0134, +0.0306] $\cdot$ 99/39 & $-$0.0163 [$-$0.0296, $-$0.0040] $\cdot$ 13/33 & +0.0340 [+0.0236, +0.0519] $\cdot$ 86/6 \\
Training set & JudgeFolio-1 & Accuracy (pp) & +0.36 [+0.30, +0.61] $\cdot$ 101/37 & $-$0.27 [$-$0.65, $-$0.00] $\cdot$ 17/29 & +0.97 [+0.52, +1.35] $\cdot$ 84/8 \\
\bottomrule
\end{tabularx}
\end{table}

\subsection{Results by Family and the Number of Same-Family Sources}\label{sec:D.2}

Table~\ref{tab:D.2} lists the test-set results by task family, ordered by the gain over equal weights at $k=0$. Each family has only 1 to 3 tasks, so the per-family values are descriptive and are not compared across families. At $k=0$ the within-family average is negative for 5 families: acceptability, irony, paraphrase, plausibility, and politeness. Of these, irony, politeness, and plausibility have a negative prior alignment. Paraphrase and acceptability have a positive alignment and a negative gain, since alignment explains only part of the gain at $k=0$ (the $R^2$ of Appendix~\ref{sec:D.1}). With 10 labeled items, 3 of these 5 families turn positive, and 4 of the 21 families are negative (lexical, plausibility, politeness, and qa). With 100 labeled items all 21 families are positive against equal weights.

\begin{table}[!htbp]
\caption{Test-set results by family (human-majority labels): number of tasks, prior alignment (average over the tasks of the family), Sharpe paired differences of JudgeFolio against equal weights and one-coin (within-family averages), and the difference of JudgeFolio-1 against equal weights at $k=0$. Rows are ordered by the fourth column.}\label{tab:D.2}
\centering
\scriptsize\setlength{\tabcolsep}{3pt}
\begin{tabularx}{\textwidth}{@{}lcc>{\hsize=0.89\hsize\centering\arraybackslash}X>{\hsize=0.93\hsize\centering\arraybackslash}X>{\hsize=0.98\hsize\centering\arraybackslash}Xc>{\hsize=0.77\hsize\centering\arraybackslash}X>{\hsize=1.42\hsize\centering\arraybackslash}X@{}}
\toprule
Task family & Tasks & Prior alignment & $-$ equal weights, k = 0 & $-$ equal weights, k = 10 & $-$ equal weights, k = 100 & $-$ one-coin, k = 10 & $-$ one-coin, k = 100 & JudgeFolio-1 $-$ equal weights, k = 0 \\
\midrule
paraphrase & 2 & +0.13 & $-$0.081 & +0.218 & +0.216 & +0.001 & +0.001 & +0.026 \\
irony & 1 & $-$0.20 & $-$0.064 & +0.126 & +0.279 & $-$0.096 & +0.029 & $-$0.084 \\
politeness & 1 & $-$0.23 & $-$0.050 & $-$0.057 & +0.088 & $-$0.043 & +0.080 & $-$0.044 \\
plausibility & 1 & $-$0.23 & $-$0.041 & $-$0.004 & +0.007 & $-$0.022 & $-$0.013 & $-$0.014 \\
acceptability & 2 & +0.08 & $-$0.031 & +0.092 & +0.127 & $-$0.019 & +0.010 & $-$0.024 \\
moral & 2 & $-$0.04 & +0.000 & +0.002 & +0.013 & +0.009 & +0.004 & +0.000 \\
qa & 2 & $-$0.09 & +0.000 & $-$0.002 & +0.007 & +0.009 & $-$0.007 & +0.004 \\
nli & 1 & $-$0.02 & +0.002 & +0.004 & +0.031 & +0.002 & +0.018 & +0.002 \\
pairwise & 2 & +0.05 & +0.012 & +0.013 & +0.021 & +0.017 & +0.015 & +0.018 \\
veridical & 2 & +0.06 & +0.014 & +0.135 & +0.219 & +0.009 & +0.085 & +0.014 \\
rubric & 2 & +0.26 & +0.024 & +0.041 & +0.069 & $-$0.006 & +0.002 & +0.021 \\
summ-faith & 2 & +0.14 & +0.027 & +0.095 & +0.108 & +0.012 & +0.017 & +0.034 \\
dialogue & 3 & +0.30 & +0.031 & +0.066 & +0.142 & +0.004 & +0.023 & +0.031 \\
sentiment & 1 & +0.56 & +0.043 & +0.089 & +0.219 & $-$0.033 & +0.090 & +0.053 \\
mcqa & 3 & +0.07 & +0.043 & +0.138 & +0.223 & $-$0.001 & +0.136 & +0.041 \\
toxic & 2 & +0.05 & +0.068 & +0.111 & +0.126 & +0.010 & +0.041 & +0.063 \\
safety & 1 & +0.15 & +0.068 & +0.094 & +0.145 & +0.032 & +0.082 & +0.049 \\
bias & 2 & +0.05 & +0.071 & +0.295 & +0.462 & +0.010 & +0.152 & +0.068 \\
translation & 1 & +0.33 & +0.109 & +0.294 & +0.399 & +0.035 & +0.143 & +0.100 \\
srl & 1 & +0.57 & +0.110 & +0.176 & +0.376 & +0.057 & +0.123 & +0.121 \\
lexical & 1 & +0.46 & +0.149 & $-$0.135 & +0.106 & +0.011 & $-$0.017 & +0.167 \\
\bottomrule
\end{tabularx}
\end{table}

\textbf{Stratifying by the number of same-family sources in the training set.} The family component of the prior comes from same-family tasks in the training set. We split the test data sources into two strata by the number of same-family data sources in the training set (Supplementary Table S6). On the 14 data sources with 1 to 4 same-family sources, the median of JudgeFolio against equal weights at $k=0$ is $-$0.0044. On the 18 data sources with 5 or more it is +0.0212. With labeled items both strata are positive against equal weights. Against one-coin, both versions are negative on the first stratum at $k=1$, 2, and 5 (JudgeFolio $-$0.0131, $-$0.0056, and $-$0.0092; JudgeFolio-1 $-$0.0063, $-$0.0055, and $-$0.0012) and positive at the other budgets of Supplementary Table S6; on the second stratum both are positive at every budget. Each stratum has only about a dozen data sources, so we report medians without intervals. Across tasks, the Spearman correlation between the gain at $k=0$ and the number of same-family sources is only 0.13, and the number of same-family sources does not predict whether the prior helps.

\textbf{Leaving out one family.} With any one of the 21 families removed, the Sharpe paired difference of JudgeFolio stays positive at every budget, against equal weights (minimum +0.0086) and against one-coin (minimum +0.0004).

\subsection{What the Correlation Prior Looks Like}\label{sec:D.3}

\begin{figure}[!htbp]
\centering
\includegraphics[width=\textwidth]{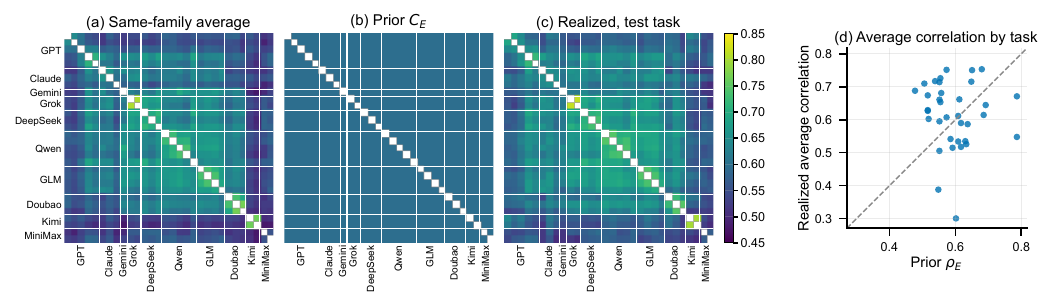}
\caption{The correlation prior and two reference correlation matrices (averages over the 35 test tasks, human-majority labels). (a) Average correlation matrix over same-family training tasks; (b) constant-correlation prior $C_E$; (c) realized correlation of judge returns on the test task; (d) $\rho_E$ (horizontal axis) against the realized average correlation (vertical axis) for each task, with the dashed line marking equality. The 30 judges are ordered by the model series of Table~\ref{tab:G.1}; white lines separate the series, and the diagonal is left uncolored.}\label{fig:D.2}
\end{figure}

The correlation prior keeps a single number $\rho_E$, \eqref{eq:6}, and all off-diagonal entries of the prior correlation matrix $C_E$ are equal. Figure~\ref{fig:D.2} shows it next to two other matrices, each averaged over the 35 test tasks. (a) is the average correlation matrix over same-family training tasks, $\operatorname{mean}_{t\in\mathcal T_f}C_t$, before its off-diagonal entries are averaged into $\rho_E$. (b) is $C_E$. (c) is the realized correlation of judge returns on all items of the test task with gold labels. It requires the gold labels of the test task and is a post hoc description that does not enter the method.

\textbf{Level of the prior.} Across test tasks $\rho_E$ ranges from 0.478 to 0.787 with a median of 0.585; the realized average correlation ranges from 0.301 to 0.753 with a median of 0.627. Their overall levels are close, but they do not move together across tasks (Figure~\ref{fig:D.2}d): the Spearman correlation over the 35 tasks is $-$0.10 and the median absolute difference is 0.100. On the training set (LOSO) the values are $-$0.01 and 0.076. The average correlation of same-family tasks thus does not predict whether the correlation of the task at hand is high or low. The prior $\rho_E$ supplies only the general level of correlation among judge returns.

\textbf{The structure that is discarded.} The average correlation matrix of same-family training tasks is not flat (Figure~\ref{fig:D.2}a). The median standard deviation of its off-diagonal entries is 0.075, and correlations between judges of the same series (median 0.647) are higher than across series (0.579). This structure reappears in part on the test tasks. In the realized correlation matrix the within-series value is 0.686 and the cross-series value 0.622. Task by task, the median correlation between the off-diagonal entries of (a) and (c) is 0.55. In root-mean-square error per entry, keeping the whole matrix differs little from keeping one number: the median error against the realized correlation is 0.133 for $C_E$ and 0.128 for (a). If $\rho_E$ happened to equal the average correlation of the task, the error would fall to 0.085. The gap between the prior and the realization therefore comes mainly from the level discussed above, and the pairwise structure is a small part. Pairwise differences are left to the labeled-item covariance through \eqref{eq:9} (\Sec \ref{sec:3.4}).

\begin{figure}[!htbp]
\centering
\includegraphics[width=\textwidth]{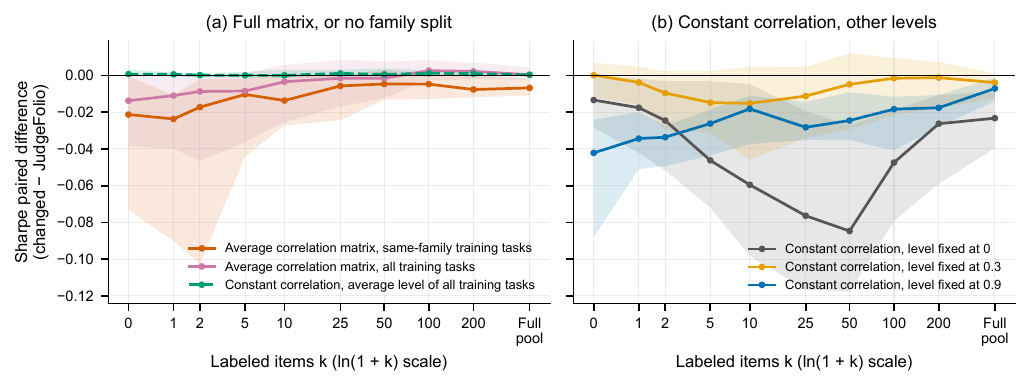}
\caption{Replacing only the matrix of the correlation prior inside JudgeFolio: Sharpe paired differences against JudgeFolio (test set, human-majority labels, medians over 32 data sources; bands are family-clustered bootstrap 95\% intervals). (a) The average correlation matrix of same-family or of all training tasks, or constant correlation at the average level of all training tasks; (b) constant correlation with the level fixed at 0, 0.3, and 0.9. $\nu$ keeps its value throughout.}\label{fig:D.3}
\end{figure}

\textbf{Using the whole matrix as the prior.} The two paragraphs above describe the gap between the prior and the realized correlation; they do not say whether a different prior gives better weights. Figure~\ref{fig:D.3} replaces only $C_E$ of \eqref{eq:6} inside JudgeFolio and changes nothing else; $\nu$ keeps its value and is not determined again for the replaced matrix. Figure~\ref{fig:D.3}a replaces $C_E$ with the matrix before averaging (Figure~\ref{fig:D.2}a). The median portfolio Sharpe is lower at every budget, significantly so at $k=$ 0, 1, 2, 5, 25, and the full pool on the test set, and lower by 0.0213 at $k=0$. On the training set it is significant at $k=$ 0, 1, 2, 5, 10, 25, 50, and the full pool (Supplementary Table S15). With $\nu$ halved or doubled the test-set medians remain negative throughout. With the average correlation matrix of all training tasks the medians are also negative for $k\le50$, by a smaller amount. Without labeled items the weights are more concentrated with both matrices: the effective number of judges falls from 15.9 to 8.5 with the matrix before averaging and to 10.7 with the matrix of all training tasks. Pairwise correlations reappear only in part on a new task (previous paragraph), and concentrating the weights according to them does not yield a higher Sharpe.

On the training set the prior can also be replaced with the realized correlation matrix of the task itself. This uses all gold labels of the task, is not available to the method, and is a reference only. The medians are still negative for $k\le50$ (intervals including zero) and become significantly positive only at $k=200$ (+0.0044). Even when the pairwise correlations are fully known, they do not yield a higher Sharpe with few labeled items.

\textbf{What matters is the level.} Figure~\ref{fig:D.3}b keeps the constant-correlation form and fixes the level at 0, 0.3, and 0.9. At 0 the prior is diagonal and Sharpe is significantly lower at every budget, by 0.0847 at $k=50$, close to the result without the correlation prior (the $\nu=0$ row of Appendix~\ref{sec:E.1}, $-$0.0834). At 0.9 it is also significantly lower at every budget. At 0.3 the test-set intervals all include zero, and on the training set Sharpe is significantly lower at $k=$ 0, 1, 2, 5, 10, 25, 50, and the full pool. Conversely, once the level is right, finer distinctions make no visible difference. Replacing same-family training tasks with all training tasks changes the paired difference by at most 0.0012 in absolute value, never significantly on the test set. Replacing the level with the realized average correlation of the task, on the training set, changes it by at most 0.0006. The contribution of the correlation prior therefore comes from one piece of information: judge returns are positively correlated, at a level near 0.6. The variation of $\rho_E$ across tasks has no predictive power, and replacing it leaves the results almost unchanged.

\FloatBarrier
\section{Ablations, Constants, and How the Method Was Fixed}\label{sec:E}

\subsection{Ablation Details}\label{sec:E.1}

\textbf{Test-set ablation.} Each row of Figure~\ref{fig:3} changes one setting and leaves the rest unchanged; the cells are Sharpe paired differences of the changed method against the original. One row removes both priors: the prior precision $1/v_0$ is 0 in \eqref{eq:8} ($\tilde\mu=\hat\mu$) and $\nu$ is 0 in \eqref{eq:9} ($\tilde\Sigma=\hat\Sigma_{\mathrm{LW}}$). Then \eqref{eq:10} is the tangency portfolio of the labeled-item sample mean and the shrinkage covariance, the standard plug-in approach of portfolio theory \citep{ledoit2004well}, and equal weights at $k=0$, where there is no sample. This is the JudgeFolio (no prior) of \Sec \ref{sec:3.6}, checked numerically in Appendix~\ref{sec:B.1}.

\textbf{Removing one prior or both (rows 1 to 3 of Figure~\ref{fig:3}a).} Removing only the correlation prior ($\nu=0$, covariance from the labeled items alone) costs the most at $k=50$ (0.0834) and is significant for all $k\le100$. Removing only the skill prior (the mean is the labeled-item sample mean) costs the most at $k=5$ (0.0805) and is significant except at $k=1$. Removing both costs much less, and a single prior is significantly worse than none at several budgets (see below). The sample mean with a highly correlated prior covariance concentrates the weights on 2.5 to 3.0 judges for $k$ from 5 to 25. The shrunk mean with a sample covariance from a few items gives almost uniform weights for $k\le10$ (27.4 to 30.0 judges). Figure~\ref{fig:3} therefore cannot be read as a sum of the gains of the components. Supplementary Table S20 gives rows 1 to 3 at ten labeling budgets.

\textbf{The joint gain of the two priors is significant without labeled items and at only 2 of the 18 budgets with them (row 3 of Figure~\ref{fig:3}a).} Without labeled items JudgeFolio (no prior) is equal weights, and JudgeFolio is higher by 0.0158, significant. For $k$ from 1 to 50 the median of JudgeFolio is higher by 0.0052 to 0.0219, but on the fine grid of 19 budgets the interval excludes zero only at $k=$ 7 and 8. For $k\ge100$ the difference ranges from $-$0.0020 to +0.0034. No budget is significantly negative (Table~\ref{tab:C.3}). Under the simultaneous band of Appendix~\ref{sec:C.7} no budget is significant. On the training set the same comparison is significant for all $k\le100$ (Appendix~\ref{sec:C.2}).

\textbf{The skill prior contributes mostly at small budgets, and the residual direction gives a higher Sharpe than raw accuracy (rows 4 to 7 of Figure~\ref{fig:3}a).} With the prior alignment set to 0 the prior supplies only a common level and no direction. At $k=0$ the method returns to equal weights and loses 0.0158, the loss falls to 0.0007 at the full pool, and it is significant except at $k=5$. Using raw accuracy, without removing agreement, as the prior direction costs 0.0014 to 0.0112 across budgets, significant for $k\ge2$; with $b$ re-estimated for the raw direction (0.455) the loss is larger (0.0058 to 0.0299). Building the direction from all tasks only or from same-family tasks only makes no significant difference.

\textbf{Raw accuracy ranks the judges better and still gives a lower Sharpe.} Raw accuracy has a higher alignment with true skill (test-task median 0.270 against 0.111). But judges with high historical accuracy also agree more often with the judges' majority vote on the test task (the correlation of the raw direction with the agreement rate is +0.41, against $-$0.17 for the residual direction). Weighting toward them therefore raises the mean and the standard deviation of the portfolio return together. The decomposition is given below.

\textbf{Variance and covariance settings (rows 8 to 10 of Figure~\ref{fig:3}a).} Removing the cap on the dispersion or setting the judge variances equal changes Sharpe by at most 0.0033. Using the prior covariance alone ($\nu=\infty$) is almost indistinguishable from JudgeFolio for $k\le50$ and significantly lower for $k\ge100$. The labeled-item covariance contributes only from about 100 items, which is also where the two versions separate (Figure~\ref{fig:C.12}).

\textbf{Ablation of JudgeFolio-1 (Figure~\ref{fig:3}b).} Removing the prior ($\gamma=0$) costs 0.0304 at $k=0$, decreasing with $k$ to 0.0004 at the full pool. Using raw accuracy as the prior direction is significantly lower at every budget (0.0009 to 0.0133). Fixing the tilt strength at 1 has no significant effect for $k\le5$ and is significantly lower for $k\ge10$, with a loss of 0.0169 at $k=200$. The more items are labeled and the more accurate the direction, the stronger the tilt should be (Proposition~\ref{prop:4}). Scoring the labeled items without classes costs at most 0.0015.

\begin{figure}[!htbp]
\centering
\includegraphics[width=\textwidth]{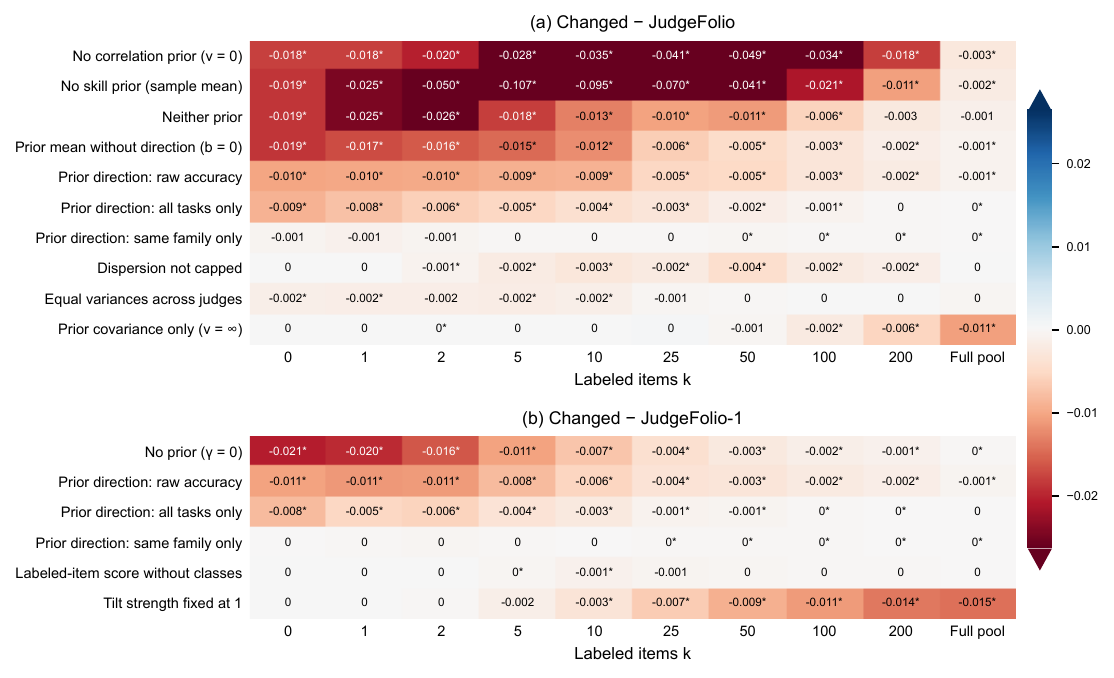}
\caption{Training-set ablation (197 tasks, 138 data sources, LOSO; human-majority labels, medians over data sources). Drawn as Figure~\ref{fig:3}, on the 10 budgets of the coarse grid and with a color bar. The two panels share one color scale; its upper limit is set without rows 1 and 2 of (a), and cells of these rows beyond the limit are saturated.}\label{fig:E.1}
\end{figure}

\textbf{Two additions on the test set.} Relative to JudgeFolio (no prior), the version without the skill prior alone is significantly lower at $k=$ 5, 10, 25, and 100, by up to 0.0704, and the version without the correlation prior alone is significantly lower at $k=$ 10, 25, 50, 100, 200, and the full pool, by up to 0.0652. Fixing the dispersion at its prior value $\sigma_0$ (a row not drawn in Figures~\ref{fig:3} and \ref{fig:E.1}) gives a median paired difference of 0 at every budget on both sets. On the test set the mean over data sources is at most 0.0004 in absolute value. The dispersion estimated from the labeled items almost always reaches the cap of \eqref{eq:B.4}.

\textbf{Conventions of the rows.} The row that uses raw accuracy as the prior direction changes only the direction. The constants $b$ and $\kappa_0$ keep the values of Table~\ref{tab:B.2} and are not re-estimated for the raw direction. The same holds for the corresponding row of JudgeFolio-1. Results with $b$ re-estimated for the raw direction are given below. The row without the correlation prior ($\nu=0$) has no covariance when $k<2$ or the labeled-item covariance is degenerate, and uses the identity matrix. The row without the skill prior takes the labeled-item sample mean as the mean and equal weights at $k=0$.

\textbf{Ablation on the training set.} Figure~\ref{fig:E.1} repeats the ablation of Figure~\ref{fig:3} on the training set (LOSO). The training set has more data sources and narrower intervals, so several items that are not significant on the test set are significant here. The directions agree with the test set.

\textbf{The two priors (training set).} Removing only the skill prior costs the most at $k=5$ (0.1071) and is significant at every budget. Removing only the correlation prior costs the most at $k=50$ (0.0488) and is significant at every budget. Removing both, which is JudgeFolio (no prior), costs at most 0.0263 and is significant for $k\le100$. Relative to JudgeFolio (no prior), the version without the skill prior alone is significantly lower at $k=$ 5, 10, 25, 100, and 200 (by up to 0.0848), and the version without the correlation prior alone is significantly lower for all $k\ge5$ (by up to 0.0373). As on the test set, both single-prior versions are below JudgeFolio (no prior) in median Sharpe for $k\ge5$.

\textbf{Other items (training set).} Setting the prior alignment to 0 is significantly lower at every budget (0.0009 to 0.0188). Using raw accuracy as the prior direction is significantly lower at every budget (0.0008 to 0.0103). Building the direction from all tasks only is significantly lower for $k\le100$ (by up to 0.0092). With same-family tasks only the difference is at most 0.0011. Using the prior covariance alone costs 0.0023, 0.0057, and 0.0108 at $k=100$, 200, and the full pool, significant, and at most 0.0005 for $k\le50$. Equal judge variances are lower by 0.0016 to 0.0019 for $k\le10$; removing the cap on the dispersion is significantly lower for $k$ from 2 to 200 (by up to 0.0044). The items of JudgeFolio-1 have the same directions as on the test set. Removing the prior and using raw accuracy are significantly lower at every budget, and fixing the tilt strength at 1 is significantly lower for $k\ge10$ (0.0140 at $k=200$).

\textbf{Raw-accuracy direction: re-estimating $b$.} In the ablation above this row keeps the value of $b$ for the residual direction, 0.166. The median alignment of the raw direction over the 197 training tasks is 0.455. Recomputing with it makes the loss larger: on the test set the loss of JudgeFolio is 0.0058 to 0.0299 (0.0014 to 0.0112 with the original value), significant for $k\ge1$. JudgeFolio-1 and the training set show the same direction (Supplementary Tables S16a and S16b). The loss of the raw direction is not caused by a value of $b$ that is too small.

\textbf{Raw-accuracy direction: why Sharpe is lower.} In \eqref{eq:A.9}, the first-order gain of deviating from equal weights along a direction $z$ increases with the IC of the direction and decreases with the regression coefficient $\mathbf 1^\top\Sigma z/\mathbf 1^\top\Sigma\mathbf 1$ of the tilt component on the equal-weight portfolio return. We compute both quantities from $\mu$ and $\Sigma$ on all items of each task (Supplementary Tables S16c and S16d; medians over test data sources below). The raw direction has a higher IC (0.26 against 0.11), but its regression coefficient is positive (+0.013) while that of the residual direction is negative ($-$0.024). The first-order slope is therefore larger for the residual direction (0.045 against 0.004). These differences are significant on both sets. The agreement rate of the test task itself is the extreme case: it has the highest IC (0.64) and the largest regression coefficient, and a slope of only +0.0004.

Splitting the log change of Sharpe relative to equal weights into a mean part and a standard-deviation part leads to the same conclusion (Supplementary Tables S16e and S16f). Without labeled items, the raw direction has a mean that is 0.8\% higher and a standard deviation that is 1.5\% higher than the residual direction. On the training set the figures are 0.8\% and 2.4\%, all significant. For JudgeFolio against equal weights, on the training set the mean is 0.67\% higher and the standard deviation 0.72\% lower, both significant. On the test set the changes are +0.27\% and +0.29\%, neither significant. These quantities use the gold labels of all items of a task and are descriptive only.

\textbf{Raw-accuracy direction: accuracy.} Weighted-majority accuracy is not higher with raw accuracy either. On the test set JudgeFolio shows no significant difference from the original method at any of the 10 budgets, with median paired differences ranging from $-$0.03 to +0.05 pp. JudgeFolio-1 is significantly lower for $k\ge10$, by 0.02 to 0.15 pp. On the training set both versions are significantly lower at every budget, JudgeFolio by 0.01 to 0.12 pp and JudgeFolio-1 by 0.01 to 0.15 pp. With $b$ re-estimated for the raw direction, the median accuracy of JudgeFolio on the test set is lower at every budget (0.05 to 0.30 pp), significantly at $k=$ 5, 50, 100, 200, and the full pool.

\subsection{Sensitivity to the Constants}\label{sec:E.2}

\begin{figure}[!htbp]
\centering
\includegraphics[width=\textwidth]{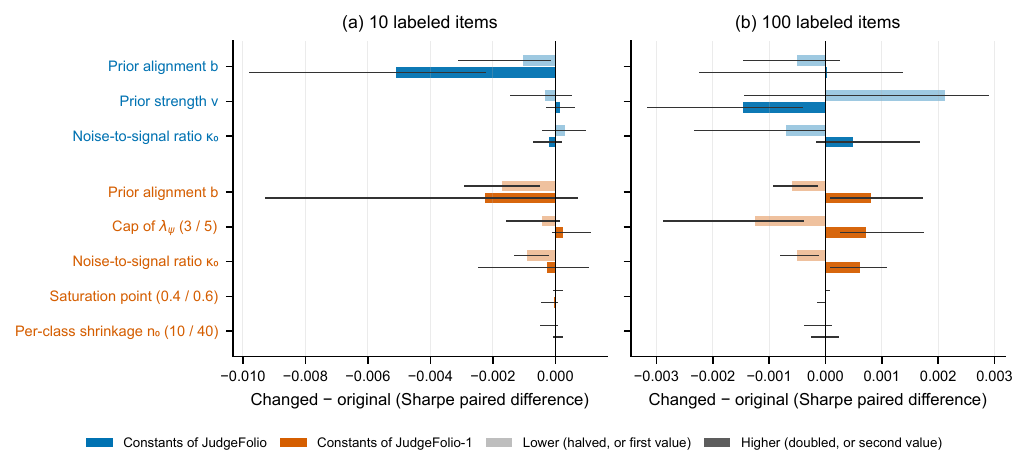}
\caption{Sensitivity to the constants (test set, human-majority labels): Sharpe paired differences against the original method with a constant set lower (light) or higher (dark), medians over data sources, with family-clustered bootstrap 95\% intervals as thin lines. (a) 10 labeled items; (b) 100 labeled items. $b$, $\kappa_0$, and $\nu$ are halved and doubled, and the other constants take the two values in parentheses. Within each group the rows are ordered by the size of the effect (the larger of the two panels).}\label{fig:E.2}
\end{figure}

We change one constant at a time. Table~\ref{tab:E.1} gives the Sharpe paired differences after each of the three constants of JudgeFolio is halved or doubled, and Table~\ref{tab:E.2} those for the constants of JudgeFolio-1. Both tables are on the test set; the training-set counterparts are Supplementary Tables S7 and S8. Figure~\ref{fig:E.2} plots the results at $k=10$ and $k=100$, with two bars per constant for the smaller and the larger value.

\begin{figure}[!htbp]
\centering
\includegraphics[width=3.86in]{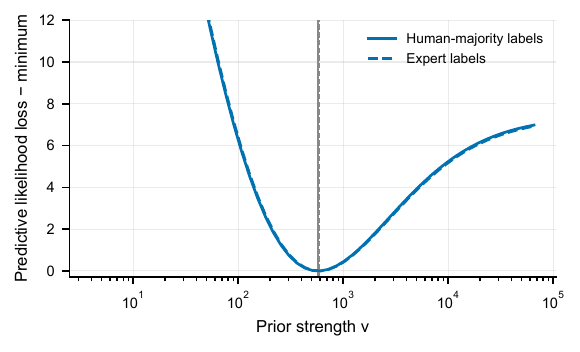}
\caption{Determining the prior strength $\nu$: predictive likelihood loss of $\tilde\Sigma(\nu)$ for the judge returns on the held-out evaluation set of the training tasks (summed over $k$, averaged over data sources, minimum subtracted) as a function of $\nu$. Solid line: human-majority labels; dashed line: expert labels; vertical lines: the selected $\nu$.}\label{fig:E.3}
\end{figure}

\textbf{JudgeFolio.} On the test set, changes to $b$ matter most: doubling is lower by 0.0086 at $k=0$ (interval including zero) and significantly lower at $k=5$, 10, and 25. Halving changes Sharpe by at most 0.0020. Either change to $\kappa_0$ moves Sharpe by at most 0.0010. $\nu$ matters only with many labeled items. Halving is higher by 0.0021, 0.0022, and 0.0018 at $k=100$, 200, and the full pool (the last two significant). Doubling is significantly lower at these three budgets (by up to 0.0035). A smaller $\nu$ is thus slightly better on the test set with many labeled items. We determine $\nu$ by predictive likelihood on the training set (Appendix~\ref{sec:B.2}, Figure~\ref{fig:E.3}) and did not adjust it by Sharpe. On the training set, halving $b$ is significantly lower at every budget (by up to 0.0058), doubling $\nu$ is significantly lower for $k\ge200$ (by up to 0.0017), and the other changes move Sharpe by at most 0.0022.

\textbf{JudgeFolio-1.} On the test set every change moves Sharpe by at most 0.0028. With the per-class shrinkage strength $n_0$ at 10 or 40 and the saturation point at 0.4 or 0.6, the difference is at most 0.0003. On the training set, doubling $b$ or $\kappa_0$ is slightly higher (by up to 0.0031, significant at most budgets) and halving slightly lower. A cap of 5 on $\lambda_\psi$ is slightly higher and a cap of 3 slightly lower (by at most 0.0019). The values of $b$ and $\kappa_0$ computed from their definitions are not Sharpe-optimal for JudgeFolio-1, and we did not adjust the constants on that basis.

\begin{table}[!htbp]
\caption{Sensitivity of JudgeFolio to its constants: Sharpe paired differences against the original method (test set, human-majority labels, medians over data sources). * marks a family-clustered bootstrap 95\% interval that excludes zero.}\label{tab:E.1}
\centering
\footnotesize\setlength{\tabcolsep}{4pt}
\begin{tabular}{@{}lcccccccccc@{}}
\toprule
Change & 0 & 1 & 2 & 5 & 10 & 25 & 50 & 100 & 200 & Full pool \\
\midrule
$b$ halved & +0.0002 & $-$0.0020 & $-$0.0005 & $-$0.0002 & $-$0.0010* & $-$0.0014* & $-$0.0007 & $-$0.0005 & $-$0.0005* & $-$0.0002* \\
$b$ doubled & $-$0.0086 & $-$0.0035 & $-$0.0045 & $-$0.0079* & $-$0.0051* & $-$0.0014* & $-$0.0009 & +0.0000 & +0.0006 & +0.0002 \\
$\kappa_0$ halved & +0.0000 & $-$0.0000 & $-$0.0001 & +0.0001 & +0.0003 & $-$0.0004 & $-$0.0010* & $-$0.0007 & $-$0.0002 & $-$0.0001 \\
$\kappa_0$ doubled & +0.0000 & +0.0000 & +0.0000 & $-$0.0000 & $-$0.0002 & +0.0001 & +0.0003 & +0.0005 & +0.0002* & +0.0001 \\
$\nu$ halved & +0.0000 & +0.0000 & +0.0000 & $-$0.0002 & $-$0.0003 & $-$0.0002 & $-$0.0006 & +0.0021 & +0.0022* & +0.0018* \\
$\nu$ doubled & +0.0000 & +0.0000 & $-$0.0000 & +0.0001 & +0.0001 & +0.0000 & $-$0.0002 & $-$0.0015* & $-$0.0035* & $-$0.0033* \\
\bottomrule
\end{tabular}
\end{table}

\begin{table}[!htbp]
\caption{Sensitivity of JudgeFolio-1 to its constants (test set). Notation as in Table~\ref{tab:E.1}.}\label{tab:E.2}
\centering
\footnotesize\setlength{\tabcolsep}{1.8pt}
\begin{tabular}{@{}lcccccccccc@{}}
\toprule
Change & 0 & 1 & 2 & 5 & 10 & 25 & 50 & 100 & 200 & Full pool \\
\midrule
$b$ halved & +0.0000 & $-$0.0004 & $-$0.0011 & $-$0.0009 & $-$0.0017* & $-$0.0011* & $-$0.0005* & $-$0.0006* & $-$0.0004* & $-$0.0002* \\
$b$ doubled & +0.0000 & $-$0.0028 & $-$0.0019 & $-$0.0025 & $-$0.0023 & +0.0002 & +0.0001 & +0.0008* & +0.0008* & +0.0004* \\
$\kappa_0$ halved & +0.0000 & +0.0001 & $-$0.0007 & $-$0.0003 & $-$0.0009* & $-$0.0008* & $-$0.0004* & $-$0.0005* & $-$0.0004* & $-$0.0002* \\
$\kappa_0$ doubled & +0.0000 & $-$0.0009 & $-$0.0001 & $-$0.0004 & $-$0.0003 & +0.0005 & +0.0002 & +0.0006* & +0.0006* & +0.0003* \\
Per-class shrinkage $n_0=10$ & +0.0000 & +0.0000 & +0.0000 & $-$0.0001 & $-$0.0000 & +0.0000 & $-$0.0001 & $-$0.0000 & $-$0.0000 & $-$0.0000 \\
Per-class shrinkage $n_0=40$ & +0.0000 & +0.0000 & +0.0000 & +0.0001 & +0.0000 & $-$0.0000 & +0.0000 & $-$0.0000 & +0.0000 & $-$0.0000 \\
$\lambda_\psi$ cap 3 & +0.0000 & +0.0000 & $-$0.0005 & $-$0.0006 & $-$0.0004 & $-$0.0006* & $-$0.0009* & $-$0.0013* & $-$0.0014* & $-$0.0016* \\
$\lambda_\psi$ cap 5 & +0.0000 & +0.0000 & +0.0003 & +0.0004 & +0.0003 & +0.0004 & +0.0005* & +0.0007* & +0.0008* & +0.0011* \\
Saturation point 0.4 & +0.0000 & +0.0000 & +0.0002 & +0.0003 & +0.0000 & +0.0000 & +0.0000 & +0.0000 & +0.0000 & +0.0000 \\
Saturation point 0.6 & +0.0000 & +0.0000 & $-$0.0002 & $-$0.0003 & $-$0.0001 & $-$0.0000 & $-$0.0000 & $-$0.0000 & +0.0000 & +0.0000 \\
\bottomrule
\end{tabular}
\end{table}

\subsection{Replacing the Components of JudgeFolio-1 One at a Time}\label{sec:E.3}

The two versions differ in seven places (Table~\ref{tab:B.1}). Starting from JudgeFolio-1 we replace one at a time in the following order, and after the seventh step the method is JudgeFolio: (1) the size of the deviation from equal weights, from $\lambda_\psi$ to the dispersion of the posterior mean; (2) the labeled-item evidence, from the per-class shrunk score to raw accuracy; (3) the evidence, from a standardized score to the sample mean with its magnitude; (4) the noise variance, from the cross-sectional model value to the Bernoulli variance; (5) the dispersion, from $\sigma_0$ to an estimate from the labeled items (capped at $\sigma_0$); (6) the judge variances, from equal to judge-specific; (7) the covariance, from the prior alone to the combination with the Ledoit--Wolf covariance of the labeled items. Table~\ref{tab:E.3} gives the Sharpe paired difference of each step against the previous one on the test set; the training set is in Supplementary Table S9. The order of the replacements is our choice, and the differences of the steps depend on it.

\textbf{Only the last of the seven steps brings a block of significant gains, at large budgets.} On the test set step (7) is +0.0040, +0.0090, and +0.0124 at $k=100$, 200, and the full pool, significant. Among the 60 cells of the other six steps only 3 have intervals that exclude zero, with mixed signs and absolute values of at most 0.0053. On the training set step (7) is also significantly positive for $k\ge100$. Step (3) is significantly negative at $k=50$, 100, and 200 (down to $-$0.0127), and step (6) is significantly positive in most cells with $k\le10$ (at most 0.0018). The difference between the two versions is therefore not a sum of step gains. For $k\le50$ the steps partly cancel and together are on par with or slightly below JudgeFolio-1 (\Sec \ref{sec:4.3}). For $k\ge100$ the gain comes mainly from bringing the labeled items into the covariance.

\begin{table}[!htbp]
\caption{From JudgeFolio-1 to JudgeFolio one replacement at a time: Sharpe paired difference of each step against the previous one (test set, human-majority labels, medians over data sources). * marks a family-clustered bootstrap 95\% interval that excludes zero.}\label{tab:E.3}
\centering
\footnotesize\setlength{\tabcolsep}{4pt}
\begin{tabularx}{\textwidth}{@{}>{\hsize=1.00\hsize\raggedright\arraybackslash}Xcccccccccc@{}}
\toprule
Replacement & 0 & 1 & 2 & 5 & 10 & 25 & 50 & 100 & 200 & Full pool \\
\midrule
(1) Size: $\lambda_\psi$ $\to$ dispersion of the posterior mean & $-$0.0009 & $-$0.0024 & $-$0.0014 & $-$0.0010 & +0.0003 & +0.0004 & +0.0008 & $-$0.0008 & +0.0010 & +0.0049* \\
(2) Score: per-class shrinkage $\to$ raw accuracy & +0.0000 & +0.0000 & +0.0000 & $-$0.0009* & $-$0.0016 & $-$0.0010 & $-$0.0013 & $-$0.0012 & $-$0.0000 & $-$0.0000 \\
(3) Evidence: standardized score $\to$ sample mean & +0.0000 & +0.0007 & +0.0038 & +0.0015 & $-$0.0033 & $-$0.0049 & $-$0.0053 & $-$0.0038 & $-$0.0012 & +0.0011 \\
(4) Noise: cross-sectional model value $\to$ Bernoulli variance & +0.0000 & +0.0004 & $-$0.0032 & $-$0.0042 & $-$0.0030 & $-$0.0008 & $-$0.0012 & $-$0.0008 & $-$0.0016 & $-$0.0016* \\
(5) Dispersion: $\sigma_0$ $\to$ estimated from labeled items & +0.0000 & +0.0000 & +0.0000 & +0.0000 & +0.0000 & +0.0000 & +0.0000 & +0.0000 & +0.0000 & $-$0.0007 \\
(6) Variances: equal $\to$ per judge & $-$0.0002 & +0.0001 & +0.0000 & +0.0004 & $-$0.0001 & $-$0.0007 & $-$0.0004 & $-$0.0003 & $-$0.0001 & +0.0020 \\
(7) Covariance: prior only $\to$ combined with labeled items & $-$0.0000 & +0.0000 & +0.0000 & $-$0.0001 & $-$0.0003 & $-$0.0000 & +0.0012 & +0.0040* & +0.0090* & +0.0124* \\
\bottomrule
\end{tabularx}
\end{table}

\subsection{Optimism from Selecting the Method}\label{sec:E.4}

The settings of JudgeFolio were fixed on the training set among several candidates, so its training-set results may be optimistic. We estimate this optimism by leaving out one family at a time. Two candidate sets are used. The first has 17 candidates: JudgeFolio and 16 changes to it (the 9 rows of Figure~\ref{fig:3}a other than the row without both priors, the dispersion fixed at $\sigma_0$, and the 6 rows of Table~\ref{tab:E.1}). The second has 75 candidates and adds two other main-method settings saved during development with their changes, the six intermediate settings of Appendix~\ref{sec:E.3}, and JudgeFolio-1 with its changes. There are three criteria, all based on Sharpe on the coarse grid. Criterion 1 is the average over the nine budgets with $k\ge1$ of the median difference between the candidate and equal weights. Criterion 2 is the smaller of two numbers. The first is the minimum over the six budgets from $k=1$ to 50 of the median difference between the candidate and one-coin. The second is the minimum over $k=100$, 200, and the full pool of the median difference between the candidate and JudgeFolio (no prior), plus 0.001. Criterion 3 is the average over the six budgets from $k=1$ to 50 of the median difference between the candidate and one-coin. Each of the 23 families is left out in turn, and a candidate is selected by the criterion on the data sources of the other families. Each task takes the candidate selected when its family was left out, these are assembled into one table, and the criterion is computed on it in the same way. We call the result the leave-one-family-out estimate. The optimism is the apparent value of the candidate selected on the full training set minus this estimate.

Table~\ref{tab:E.4} lists the 12 configurations. The optimism ranges from +0.0000 to +0.0044 and has to be read against the value of the criterion. The apparent value of criterion 1 ranges from 0.0530 to 0.0545, and the optimism is 5\% to 8\% of it. For criterion 3 the apparent value ranges from 0.0132 to 0.0156, with an optimism of 0\% to 11\%. For criterion 2 it is only 0.0023 to 0.0025, with an optimism of 46\% to 88\%. Gains over equal weights on the training set are more than ten times the optimism, and conclusions of that kind are unaffected. Differences of a few thousandths are of the same order as the optimism and cannot be concluded from the training set alone. The conclusions of the body are obtained on the test set. Test tasks take no part in the selection of candidates or the determination of the constants, so the optimism estimated here does not apply to them. The test set was evaluated more than once during development, and any bias from that is outside this estimate (Appendix~\ref{sec:G.4}).

Take criterion 2 with human-majority labels and 17 candidates as an example. The candidate selected on the full training set is the change that builds the prior direction from all tasks only, and JudgeFolio is selected in only 1 of the folds. The leave-one-family-out estimate is +0.0009 (interval [$-$0.0069, +0.0023]) and the optimism is +0.0015. The criterion value of JudgeFolio itself is +0.0023 on the training set and $-$0.0010 on the test set. In only 1 of the 12 configurations is JudgeFolio the candidate selected on the full training set: it is not the optimum of a search under any one criterion. The estimate has two limitations. First, the candidates cover only the settings that were saved, settings tried during development and not saved are missing, and the optimism may be underestimated. Second, the constants were determined on all training tasks and not re-estimated in each fold.

\begin{table}[!htbp]
\caption{Optimism from selecting the method on the training set (Sharpe). The apparent value is the criterion value of the candidate selected on the full training set. The leave-one-family-out estimate and its 95\% interval are obtained by leaving out families. The optimism is their difference. The last column is the number of the 23 folds in which JudgeFolio is selected.}\label{tab:E.4}
\centering
\scriptsize\setlength{\tabcolsep}{3pt}
\begin{tabularx}{\textwidth}{@{}ll>{\hsize=0.73\hsize\raggedright\arraybackslash}X>{\hsize=1.65\hsize\raggedright\arraybackslash}X>{\hsize=1.40\hsize\centering\arraybackslash}X>{\hsize=1.01\hsize\centering\arraybackslash}X>{\hsize=0.63\hsize\centering\arraybackslash}Xc>{\hsize=0.67\hsize\centering\arraybackslash}X>{\hsize=0.91\hsize\centering\arraybackslash}X@{}}
\toprule
Candidates & Criterion & Gold labels & Candidate selected on the full training set & Apparent value of the selected candidate & Leave-one-family-out estimate & 95\% interval & Optimism & Value of JudgeFolio & Folds selecting JudgeFolio \\
\midrule
17 & Criterion 1 & Human-majority labels & JudgeFolio & +0.0530 & +0.0486 & [+0.0286, +0.0825] & +0.0044 & +0.0530 & 11/23 \\
17 & Criterion 1 & Expert labels & JudgeFolio, $b$ doubled & +0.0538 & +0.0502 & [+0.0300, +0.0795] & +0.0037 & +0.0533 & 1/23 \\
17 & Criterion 2 & Human-majority labels & JudgeFolio, prior direction from all tasks only & +0.0025 & +0.0009 & [$-$0.0069, +0.0023] & +0.0015 & +0.0023 & 1/23 \\
17 & Criterion 2 & Expert labels & JudgeFolio, $b$ halved & +0.0023 & +0.0013 & [$-$0.0024, +0.0031] & +0.0011 & +0.0019 & 1/23 \\
17 & Criterion 3 & Human-majority labels & JudgeFolio, covariance from the prior only & +0.0134 & +0.0125 & [+0.0061, +0.0185] & +0.0009 & +0.0127 & 0/23 \\
17 & Criterion 3 & Expert labels & JudgeFolio, covariance from the prior only & +0.0132 & +0.0117 & [+0.0042, +0.0183] & +0.0015 & +0.0127 & 0/23 \\
75 & Criterion 1 & Human-majority labels & Another main-method setting, $\nu$ doubled & +0.0532 & +0.0507 & [+0.0291, +0.0851] & +0.0025 & +0.0530 & 1/23 \\
75 & Criterion 1 & Expert labels & Another main-method setting, $\nu$ doubled & +0.0545 & +0.0510 & [+0.0287, +0.0834] & +0.0035 & +0.0533 & 0/23 \\
75 & Criterion 2 & Human-majority labels & JudgeFolio, prior direction from all tasks only & +0.0025 & +0.0009 & [$-$0.0047, +0.0028] & +0.0015 & +0.0023 & 1/23 \\
75 & Criterion 2 & Expert labels & JudgeFolio, $b$ halved & +0.0023 & +0.0003 & [$-$0.0034, +0.0020] & +0.0021 & +0.0019 & 1/23 \\
75 & Criterion 3 & Human-majority labels & JudgeFolio-1, $b$ doubled & +0.0156 & +0.0156 & [+0.0095, +0.0224] & +0.0000 & +0.0127 & 0/23 \\
75 & Criterion 3 & Expert labels & JudgeFolio-1, $b$ doubled & +0.0150 & +0.0148 & [+0.0098, +0.0219] & +0.0002 & +0.0127 & 0/23 \\
\bottomrule
\end{tabularx}
\end{table}

\FloatBarrier
\section{Downstream Evaluation}\label{sec:F}

\textbf{More accurate aggregated labels also rank models better.} We hold out one judge at a time as the model under evaluation and aggregate the other 29 judges with the training priors recomputed without it. We report the Kendall rank correlation $\tau$ between the accuracy estimated from the aggregated labels and the true accuracy across the 30 judges. We report $\tau$ and not the absolute error because all aggregation methods overestimate accuracy. When the held-out judge errs together with the majority, the aggregated label also errs and the judge is recorded as correct. The $\tau$ of equal-weight labels is 0.310. JudgeFolio has 0.388, 0.515, and 0.639 at $k=0$, $k=10$, and $k=100$, significantly above equal weights for $k\ge5$ and above one-coin for $k\ge50$, and JudgeFolio-1 has 0.384 without labeled items. The accuracy gain of JudgeFolio over equal weights is less than 2 percentage points (Table~\ref{tab:1}b), yet $\tau$ roughly doubles at $k=100$. The true accuracies of the 30 judges are close, so the shared overestimation is enough to change the ranking.

\begin{figure}[!htbp]
\centering
\includegraphics[width=4.21in]{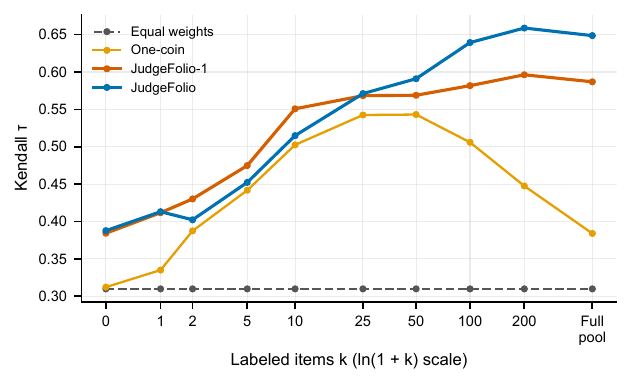}
\caption{Kendall $\tau$ between the estimated and true accuracies of the 30 judges when held-out models are evaluated with aggregated labels (test set, human-majority labels, medians over data sources, items with gold labels only). One-coin at $k=0$ is its unsupervised version, estimated from the votes of the other 29 judges. The rightmost point of the horizontal axis is the full pool, where the whole labeling pool is labeled (223 to 475 items per task).}\label{fig:F.1}
\end{figure}

\textbf{Kendall $\tau$ on the test set.} Figure~\ref{fig:F.1} shows the $\tau$ of each method under the setting of \Sec \ref{sec:4.6}; the paired differences and the budgets at which they are significant are in Table~\ref{tab:F.1}. JudgeFolio is significantly above equal weights for $k\ge5$ and above one-coin for $k\ge50$. JudgeFolio-1 is significantly above equal weights at every budget. For $k\ge100$ its $\tau$ is significantly lower than that of JudgeFolio, by 0.026 to 0.052; this is the same boundary between the two versions as in Figure~\ref{fig:C.12}. The $\tau$ of one-coin is 0.543 at $k=50$ and 0.506 at $k=100$, and it falls to 0.384 at the full pool.

\textbf{Why the ranking improves more than accuracy.} The more a model under evaluation resembles the majority of the judges, the more often it is recorded as correct on items where the aggregated label is wrong, and the more its accuracy is overestimated. Aggregated labels with fewer errors reduce this overestimation. The $\tau$ of one-coin declines together with its Sharpe, so the quality of the ranking depends on the aggregation weights and not only on the number of labeled items.

\subsection{Pairwise Misranking Rate}\label{sec:F.1}

\begin{figure}[!htbp]
\centering
\includegraphics[width=\textwidth]{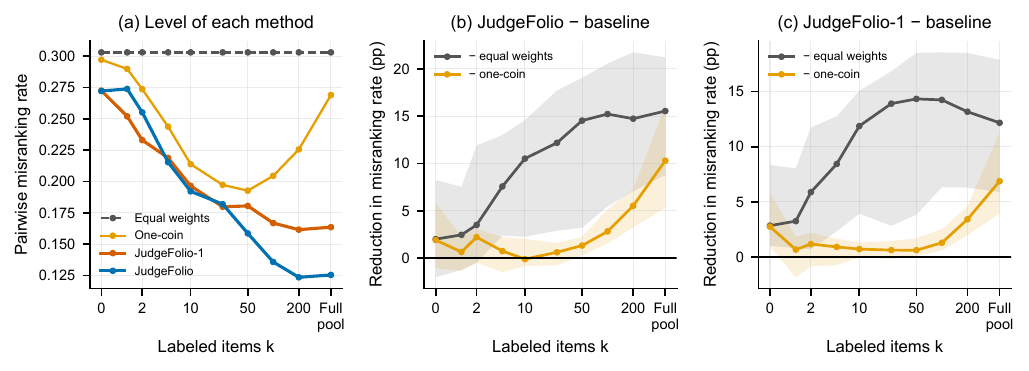}
\caption{Pairwise misranking rate when held-out models are evaluated with aggregated labels (test set, human-majority labels, medians over data sources, items with gold labels only). (a) Misranking rate of each method; (b) reduction in the misranking rate of JudgeFolio against each baseline (pp); (c) the same for JudgeFolio-1. Bands are family-clustered bootstrap 95\% intervals. The rightmost point of the horizontal axis is the full pool, where the whole labeling pool is labeled (223 to 475 items per task).}\label{fig:F.2}
\end{figure}

The pairwise misranking rate is the fraction of pairs of evaluated models whose true accuracies differ by at least 1 pp and whose estimated accuracies are in the wrong order (a tie in the estimates counts 0.5). True accuracy is computed on the several hundred items of the held-out evaluation set, with a sampling standard error of about 1 to 2 pp. Pairs that differ by less than 1 pp cannot be ordered within this error and are left out. The other settings follow \Sec \ref{sec:4.6}. The misranking rate with labels aggregated by equal weights is 0.303. In relative terms, JudgeFolio lowers the misranking rate of equal weights by 9.3\%, 37.8\%, and 54.6\% at $k=0$, 10, and 100, and JudgeFolio-1 by 13.1\%, 35.5\%, and 51.2\%. JudgeFolio lowers that of one-coin by 18.5\%, 34.5\%, and 49.8\% at $k=100$, 200, and the full pool (Figure~\ref{fig:F.2}). Significance matches that of $\tau$: the misranking rate of JudgeFolio is significantly below that of equal weights for $k\ge5$, of one-coin for $k\ge50$, and of JudgeFolio-1 for $k\ge100$.

\textbf{Two conventions.} The relative reduction is computed per data source. On each data source the difference between the misranking rates of the baseline and the method is divided by that of the baseline, and the median over data sources is taken. It is not the ratio of the two median levels in Figure~\ref{fig:F.2}a. When a judge is held out, the vote entropy for item selection is computed from the votes of the other 29, and the prior direction, $m_0$, $\sigma_0$, and $\rho_E$ also use only these 29. The $k$ labeled items are therefore selected separately for each held-out judge; $k$ counts the labels per held-out judge, not the size of their union. The constants $b$, $\kappa_0$, and $\nu$ keep the values of Table~\ref{tab:B.2} and are not re-estimated for each held-out judge.

\subsection{Downstream Results on the Training Set and Under Expert Labels}\label{sec:F.2}

Table~\ref{tab:F.1} gives the paired differences in $\tau$ on the test set under both kinds of gold labels. Figure~\ref{fig:F.3} shows the same results on the training set (LOSO), with values in Supplementary Table S10. Under expert labels the budgets at which JudgeFolio is significantly above equal weights, one-coin, and JudgeFolio-1 are the same as under human-majority labels. On the training set JudgeFolio is significantly above equal weights at every budget (0.067 to 0.291), above one-coin except at $k=$ 10, and above JudgeFolio-1 for $k\ge100$ (0.018 to 0.060).

\begin{table}[!htbp]
\caption{Paired differences in Kendall $\tau$ on the test set (medians over data sources, items with gold labels only). * marks a family-clustered bootstrap 95\% interval that excludes zero.}\label{tab:F.1}
\centering
\small\setlength{\tabcolsep}{5pt}
\begin{tabularx}{\textwidth}{@{}>{\hsize=1.00\hsize\raggedright\arraybackslash}Xcccccccccc@{}}
\toprule
Human-majority labels & 0 & 1 & 2 & 5 & 10 & 25 & 50 & 100 & 200 & Full pool \\
\midrule
JudgeFolio $-$ equal weights & +0.030 & +0.048 & +0.068 & +0.137* & +0.215* & +0.242* & +0.278* & +0.297* & +0.288* & +0.289* \\
JudgeFolio $-$ one-coin & +0.026 & +0.014 & +0.042 & +0.013 & $-$0.001 & +0.011 & +0.024* & +0.053* & +0.095* & +0.219* \\
JudgeFolio $-$ JudgeFolio-1 & $-$0.002 & $-$0.006 & +0.001 & $-$0.006 & $-$0.002 & +0.002 & +0.008 & +0.026* & +0.031* & +0.052* \\
JudgeFolio-1 $-$ equal weights & +0.054* & +0.074* & +0.106* & +0.158* & +0.230* & +0.253* & +0.259* & +0.270* & +0.256* & +0.253* \\
JudgeFolio-1 $-$ one-coin & +0.053* & +0.011 & +0.027 & +0.019 & +0.011 & +0.012 & +0.010* & +0.024* & +0.060* & +0.115* \\
\bottomrule
\end{tabularx}
\par\medskip
\small\setlength{\tabcolsep}{5pt}
\begin{tabularx}{\textwidth}{@{}>{\hsize=1.00\hsize\raggedright\arraybackslash}Xcccccccccc@{}}
\toprule
Expert labels & 0 & 1 & 2 & 5 & 10 & 25 & 50 & 100 & 200 & Full pool \\
\midrule
JudgeFolio $-$ equal weights & +0.040 & +0.049 & +0.074 & +0.135* & +0.208* & +0.244* & +0.278* & +0.297* & +0.291* & +0.289* \\
JudgeFolio $-$ one-coin & +0.037 & +0.014 & +0.037 & +0.007 & $-$0.003 & +0.009 & +0.020* & +0.051* & +0.096* & +0.220* \\
JudgeFolio $-$ JudgeFolio-1 & +0.001 & $-$0.001 & $-$0.001 & $-$0.002 & $-$0.003 & $-$0.003 & +0.012 & +0.027* & +0.032* & +0.052* \\
JudgeFolio-1 $-$ equal weights & +0.051* & +0.076* & +0.096* & +0.157* & +0.226* & +0.251* & +0.259* & +0.270* & +0.256* & +0.254* \\
JudgeFolio-1 $-$ one-coin & +0.055* & +0.011 & +0.024 & +0.018 & +0.010* & +0.012 & +0.008* & +0.022* & +0.059* & +0.115* \\
\bottomrule
\end{tabularx}
\end{table}

\begin{figure}[!htbp]
\centering
\includegraphics[width=\textwidth]{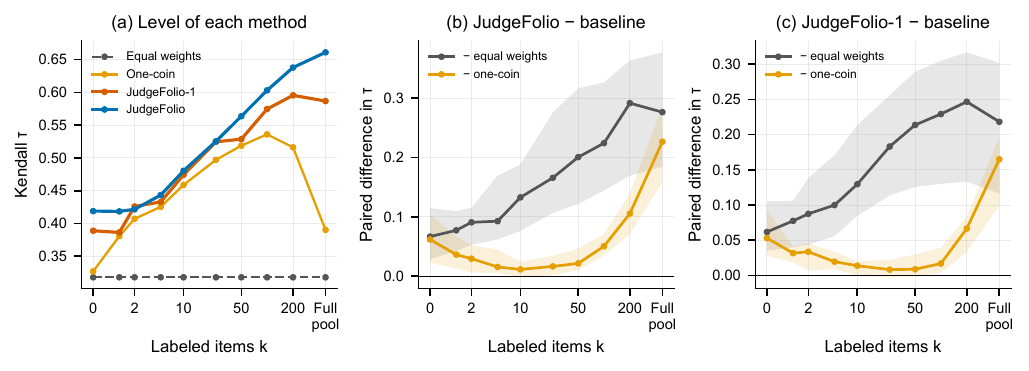}
\caption{Downstream evaluation on the training set (197 tasks, 138 data sources, LOSO; human-majority labels, medians over data sources, items with gold labels only). (a) Kendall $\tau$ of each method; (b) $\tau$ of JudgeFolio minus each baseline; (c) $\tau$ of JudgeFolio-1 minus each baseline. Bands are family-clustered bootstrap 95\% intervals.}\label{fig:F.3}
\end{figure}

\FloatBarrier
\section{Data, Notation, and Implementation Details}\label{sec:G}

\subsection{Judge Panel}\label{sec:G.1}

Table~\ref{tab:G.1} lists the 30 judges of the panel by the model identifiers registered with each API when the votes were collected. Every judge runs at temperature 0, and reasoning models have a maximum output length of 16,384 tokens. The panel contains only judges that were run on all tasks. Judges whose identity could not be verified or that cover only part of the tasks are not included. Each task has one prompt template, used for all judges and fixed before the votes were collected. The template states the task, inserts the item, lists the labels with a one-line definition of each, and asks for exactly one label on the last line of the answer. It contains no demonstrations or human labels and was not adjusted by accuracy. Free-text answers are mapped to labels by parsing rules fixed in advance. An answer that does not correspond to a unique option is recorded as missing ($M_{ij}=0$) and skipped in all statistics. The templates and the implementation of the parsing rules are released with the code. In the released vote data the judges appear as Judge01 to Judge30, in an order unrelated to Table~\ref{tab:G.1}.

\begin{table}[!htbp]
\caption{The 30 judges of the panel (capitalization of the model identifiers as registered).}\label{tab:G.1}
\centering
\small\setlength{\tabcolsep}{5pt}
\begin{tabular}{@{}lcl@{}}
\toprule
Series & Judges & Model identifiers \\
\midrule
GPT & 5 & gpt-4.1, gpt-5.1, gpt-5.4, gpt-5.6-sol, gpt-5.6-terra \\
Claude & 3 & claude-opus-5, claude-sonnet-4-6, claude-sonnet-5 \\
Gemini & 1 & gemini-3.7-flash \\
Grok & 2 & Grok-4.5, Grok-4.6 \\
DeepSeek & 3 & DeepSeek-V4-Flash, DeepSeek-V4-Pro, deepseek-v4.1-flash \\
Qwen & 5 & qwen3.5-plus, qwen3.6-plus, qwen3.7-max, qwen3.7-plus, qwen3.8-max \\
GLM & 4 & glm-5, glm-5.1, GLM-5.2, glm-5.3 \\
Doubao & 3 & doubao-seed-2-0-lite-260428, doubao-seed-2-0-pro-260215, doubao-seed-2-1-turbo-260628 \\
Kimi & 2 & kimi-k2.5, kimi-k2.6 \\
MiniMax & 2 & MiniMax-M2.7, MiniMax-M3 \\
\bottomrule
\end{tabular}
\end{table}

\subsection{Task Families and Data Sources}\label{sec:G.2}

Table~\ref{tab:G.2} lists the number of tasks in the training and test sets by task family.

The gold labels of all tasks require human annotation and cannot be verified automatically. Code, mathematics, factual question answering, and reward-model benchmarks whose gold labels are not human are out of scope. The training set has 197 tasks, which form 138 data sources after same-source tasks are merged. The test set has 35 tasks and 32 data sources. In total there are 232 tasks. Same-source tasks are different splits, subsets, or rewrites of one original dataset, and near-duplicate tasks with the same label space that share at least 20 item identifiers (Appendix~\ref{sec:B.3}).

\begin{table}[!htbp]
\caption{Number of tasks by task family.}\label{tab:G.2}
\centering
\small\setlength{\tabcolsep}{5pt}
\begin{tabular}{@{}lcc@{}}
\toprule
Task family & Training set & Test set \\
\midrule
toxic & 24 & 2 \\
translation & 19 & 1 \\
nli & 17 & 1 \\
pairwise & 15 & 2 \\
acceptability & 14 & 2 \\
lexical & 13 & 1 \\
moral & 12 & 2 \\
irony & 11 & 1 \\
mcqa & 11 & 3 \\
sentiment & 10 & 1 \\
rubric & 8 & 2 \\
safety & 7 & 1 \\
dialogue & 6 & 3 \\
summ-faith & 6 & 2 \\
politeness & 4 & 1 \\
qa & 4 & 2 \\
veridical & 4 & 2 \\
bias & 3 & 2 \\
plausibility & 3 & 1 \\
process & 2 & 0 \\
weather & 2 & 0 \\
paraphrase & 1 & 2 \\
srl & 1 & 1 \\
\textbf{Total} & \textbf{197} (23 families) & \textbf{35} (21 families) \\
\bottomrule
\end{tabular}
\end{table}

\subsection{Notation and the Origin of Each Component}\label{sec:G.3}

Table~\ref{tab:G.3} summarizes the notation of the body. Table~\ref{tab:G.4} lists where each component of the two versions comes from: which are theoretical forms, which are quantities determined on the training set, and which are numerical conventions.

\begin{table}[!htbp]
\caption{Notation. Subscripts: $j$ judge, $i$ item, $c$ true class, $t$ training task.}\label{tab:G.3}
\centering
\small\setlength{\tabcolsep}{5pt}
\begin{tabularx}{\textwidth}{@{}l>{\hsize=1.58\hsize\raggedright\arraybackslash}X>{\hsize=0.42\hsize\raggedright\arraybackslash}X@{}}
\toprule
Symbol & Meaning & Where \\
\midrule
$p,\ n,\ K_i,\ \bar K$ & Number of judges, number of items, number of labels of item $i$, $\big(\operatorname{mean}_i1/K_i\big)^{-1}$ & \Secs \ref{sec:3.1}, \ref{sec:3.5} \\
$V_{ij},\ M_{ij},\ y_i$ & Vote, valid-vote indicator, gold label & \Sec \ref{sec:3.1} \\
$r_{ij},\ R_i(w),\ \mathrm{SR}(w)$ & Excess return of a judge, per-item return of the portfolio, Sharpe ratio & \eqref{eq:1}, \eqref{eq:2} \\
$\chi_i$ & Share of the weighted valid votes on item $i$ that go to the gold label & Appendix~\ref{sec:A.1} \\
$\mu,\ \Sigma,\ \bar\mu,\ \sigma_\mu,\ z^{*}$ & Expected excess returns of the judges, their covariance, cross-sectional mean and standard deviation of $\mu$, true skill direction $\mathrm{zs}(\mu)$ & \Secs \ref{sec:3.1}, \ref{sec:3.2} \\
$w_{\mathrm{EQ}},\ w^{\mathrm{OC}},\ c_j,\ \hat\alpha^{\mathrm{OC}}_j$ & Equal weights, one-coin weights, number of correct votes on the labeled items, smoothed accuracy & \Secs \ref{sec:3.1}, \ref{sec:4.1} \\
$\mathrm{SR}^{*},\ w^{*},\ \lambda^{*},\ \theta$ & Sharpe and weights of the tangency portfolio, tilt strength of the constant-correlation closed form, cutoff rate of the long-only tangency portfolio & \Sec \ref{sec:3.2} \\
$H_i,\ S,\ k$ & Vote entropy, set of labeled items, labeling budget & \Sec \ref{sec:3.3}, Appendix~\ref{sec:B.3} \\
$\hat\mu_j,\ n_j,\ \hat\Sigma_{\mathrm{LW}}$ & Sample mean on the labeled items, number of valid votes, Ledoit--Wolf shrinkage covariance & \Sec \ref{sec:3.3} \\
$\mathcal T,\ \mathcal T_0,\ \mathcal T_f,\ f(t),\ f_0$ & Training set, training tasks from a source other than that of the test task, those in the family of the test task, task family, family of the test task & \Secs \ref{sec:3.1}, \ref{sec:3.4} \\
$\mathrm{acc}_t,\ \mathrm{agr}_t,\ \beta_t,\ e_t$ & Accuracy on a training task, agreement rate with the majority vote of the other judges, regression coefficient, residual skill & \eqref{eq:4} \\
$\bar e_{\mathrm{fam}},\ \bar e_{\mathrm{all}},\ n_f,\ \eta,\ \hat g$ & Mean residual skill over same-family tasks and over all tasks, number of same-family tasks, variance ratio $\sigma_w^2/\sigma_b^2$, prior direction & \eqref{eq:5}, \eqref{eq:B.3} \\
$\mu_t,\ m_0,\ \sigma_0$ & Mean excess returns of the judges on a training task, prior values of the level and the dispersion & \Sec \ref{sec:3.4} \\
$C_t,\ \rho_E,\ C_E,\ \Sigma_E$ & Correlation matrix on a training task, average correlation, constant-correlation matrix, the prior covariance derived from it & \eqref{eq:6}, \Sec \ref{sec:3.5} \\
$b,\ \kappa_0,\ \nu$ & Prior alignment $\mathrm{corr}(\hat g,z^{*})$, noise-to-signal ratio (in items), prior strength (in items) & \Secs \ref{sec:3.4}, \ref{sec:3.5}, Appendix~\ref{sec:B.2} \\
$\mu^0_j,\ v_0,\ v_j,\ \bar\alpha$ & Prior mean, prior variance, noise variance of the labeled-item mean, average accuracy of the panel & \eqref{eq:7}, \eqref{eq:8} \\
$m,\ s,\ m_k,\ \psi_k,\ \kappa_m,\ \hat\sigma_k^2$ & Level, dispersion, panel-average return on the labeled items, model reliability $k/(k+\kappa_0)$, prior weight of the level, moment estimate of the dispersion & Appendix~\ref{sec:B.3}, \eqref{eq:B.4} \\
$\tilde\mu,\ \tilde\alpha_j,\ D,\ \tilde\Sigma,\ \tilde w$ & Posterior mean, the corresponding accuracy, per-judge variances, combined covariance, weights of JudgeFolio & \eqref{eq:8}, \eqref{eq:9}, \eqref{eq:10} \\
$c_{jc},\ n_{jc},\ k_c,\ \bar\alpha_c,\ \pi_c,\ n_0$ & Correct votes and valid votes on labeled items of true class $c$, number of such items, panel class mean, smoothed class frequency, per-class shrinkage strength (fixed at 20) & Appendix~\ref{sec:B.3}, \eqref{eq:B.5} \\
$\hat\alpha,\ z_S,\ z,\ \gamma(k)$ & Labeled-item score, $\mathrm{zs}(\hat\alpha)$, combined direction, prior weight & \eqref{eq:B.5}, \eqref{eq:11}, \eqref{eq:12} \\
$\hat\alpha^{\mathrm{raw}}_j,\ \hat\psi,\ \lambda_\psi,\ \lambda_c$ & Accuracy on the labeled items, sample reliability, tilt strength, truncation threshold $1/\max_j(-z_j)$ & \eqref{eq:B.6}, \Sec \ref{sec:3.6}, \eqref{eq:13} \\
$\mathrm{IC}(x),\ a$ & Information coefficient $\frac1p\sum_jx_jz^{*}_j$ of a standardized signal $x$, IC of a direction & \Sec \ref{sec:3.2}, Proposition~\ref{prop:4} \\
$n_{\mathrm{eff}},\ \varphi$ & Effective number of judges $(\sum_jw_j)^2/\sum_jw_j^2$, gap closure & \Sec \ref{sec:4.2}, Appendix~\ref{sec:C.3} \\
\bottomrule
\end{tabularx}
\end{table}

\begin{table}[!htbp]
\caption{Origin of each component of JudgeFolio and JudgeFolio-1.}\label{tab:G.4}
\centering
\small\setlength{\tabcolsep}{5pt}
\begin{tabularx}{\textwidth}{@{}>{\hsize=1.51\hsize\raggedright\arraybackslash}X>{\hsize=0.47\hsize\raggedright\arraybackslash}X>{\hsize=1.02\hsize\raggedright\arraybackslash}X@{}}
\toprule
Component & Origin & Basis \\
\midrule
Weights: long-only tangency portfolio under $(\tilde\mu,\tilde\Sigma)$ & Theoretical form & Lemma~\ref{lem:1}, Propositions~\ref{prop:1}, \ref{prop:2}, and \ref{prop:4} \\
Mean: posterior mean of the labeled items and the skill prior, \eqref{eq:8} & Theoretical form & Proposition~\ref{prop:3} (i) \\
Covariance: prior and labeled-item covariance combined $\nu:k$, \eqref{eq:9} & Theoretical form & Same form as the posterior mean under an inverse-Wishart conjugate prior (\Sec \ref{sec:3.5}) \\
$b,\ \kappa_0$ & Estimates determined on the training set & Computed from their definitions (Appendix~\ref{sec:B.2}), not adjusted by Sharpe \\
$\nu$ & Estimate determined on the training set & Determined by predictive likelihood (Appendix~\ref{sec:B.2}), without looking at Sharpe \\
Prior direction $\hat g$: residualization and the same-family shrinkage weight $\eta$ & Closed-form estimates & \eqref{eq:4}, \eqref{eq:5}, and \eqref{eq:B.3}: regression residual and moment estimation \\
$m_0,\ \sigma_0,\ \rho_E$ & Statistics of same-family training tasks & \Sec \ref{sec:3.4} \\
Bernoulli variances for the noise and for each judge; dispersion capped at $\sigma_0$ & Modeling choices & \Sec \ref{sec:3.5}, Appendix~\ref{sec:B.3}; results without them in Appendix~\ref{sec:E.1} and \ref{sec:E.3} \\
JudgeFolio-1: combination $z=\mathrm{zs}(z_S+\gamma\hat g)$ and $\gamma(k)$ & Theoretical form & Corollary~\ref{cor:2} (Appendix~\ref{sec:A.3}) \\
JudgeFolio-1: per-class shrinkage $n_0=20$ & Numerical convention & \eqref{eq:B.5}; sensitivity in Appendix~\ref{sec:E.2} \\
JudgeFolio-1: $\lambda_\psi$ increases with $\hat\psi$ & Direction from theory & Proposition~\ref{prop:4}; $\hat\psi$ is a KR-21-type reliability, \eqref{eq:B.6} \\
JudgeFolio-1: intercept 1, cap 4, and saturation point 0.5 of $\lambda_\psi$ & Calibrated on training tasks & \Sec \ref{sec:3.6}, Appendix~\ref{sec:B.2}; sensitivity in Appendix~\ref{sec:E.2} \\
The 20 shared item identifiers for same-source detection, the clipping range of $\eta$, accuracies clipped to between 0.001 and 0.999 & Numerical conventions & Appendix~\ref{sec:B.3} \\
\bottomrule
\end{tabularx}
\end{table}

\subsection{Data Scale and Implementation Details}\label{sec:G.4}

\textbf{Data scale.} The test set has 35 tasks with 30,642 items in total, 459 to 950 items per task (median 950). Of these, 15 tasks are binary, and the others have 3 or 4 labels. The training set has 197 tasks with 272,082 items in total, 260 to 25,150 items per task (median 1,450). Of these, 81 tasks are binary, 6 tasks have a number of labels that varies across items, and the largest number of labels is 48. The number of items, the number of labels, the missing-vote rate, and the prior values of each task are listed in Supplementary Table S14.

\textbf{Prior values.} Across test tasks the prior level $m_0$ ranges from 0.155 to 0.681 (median 0.305), the dispersion $\sigma_0$ from 0.016 to 0.085 (median 0.033), $\rho_E$ from 0.478 to 0.787 (median 0.585), and the variance ratio $\eta$ of \eqref{eq:B.3} from 7.37 to 8.21. A test task has 1 to 24 same-family tasks in the training set, with a median of 8.

\textbf{Item clusters and splits.} An item cluster consists of items derived from the same original record, such as the turns of one dialogue. In tasks without such a relation every item is its own cluster. 24 test tasks and 99 training tasks contain clusters with more than one item. For a split the clusters are randomly permuted. The items of the first half of the clusters go to the held-out evaluation set and the rest to the labeling pool, so the items of one cluster are never divided between the two.

\textbf{Missing votes.} Missing votes are rare. On the test set they are 0.14\% of all (item, judge) cells, with a median over tasks of 0.05\% and a maximum over tasks of 2.3\%. On the training set the figures are 0.15\%, 0.06\%, and 5.2\%. They are concentrated on a few judges: the highest missing-vote rate of a single judge within a task is 34\% (test set) and 33\% (training set).

\textbf{Scoring with missing votes.} Sharpe renormalizes the weights of the judges with valid votes on each item as in \eqref{eq:1}. When every judge with positive weight has a missing vote on an item, the denominator of \eqref{eq:1} is 0 and the item is left out of the Sharpe of that method. Weighted-majority accuracy counts such an item as wrong. Neither set has an item on which all 30 judges are missing, so this can occur only for methods that concentrate the weight on a few judges, such as the best single judge. When several labels tie for the most weight, credit is split equally among the tied labels. Both metrics are computed only on items with gold labels.

\textbf{Implementation of the baselines.} Dawid--Skene runs EM on all votes of the task with the labels of the labeled items fixed at their gold labels. It is initialized at the vote shares of each item, the counts of the confusion matrices and of the class prior are smoothed by adding 1, and it runs for at most 100 iterations with a tolerance of $10^{-6}$. The weights are derived from the estimated class prior $\hat\pi_c$ and confusion matrix $\hat\theta_j$. The accuracy of a judge is $\hat a_j=\sum_c\hat\pi_c\,\hat\theta_j(c,c)$, clipped to between 0.001 and 0.999, and the weight is its log-odds as for one-coin (\Sec \ref{sec:4.1}). Unsupervised one-coin is the iterative weighted majority voting of \citet{li2014error} (their Algorithm~\ref{alg:1}), run for at most 50 iterations. The log-odds weight of one-coin is optimal under independent, symmetric errors (\Sec \ref{sec:4.1}): the judges err independently, each judge has the same accuracy on every class, and its wrong votes are spread evenly over the other labels.

\textbf{Dawid--Skene with item posteriors.} The original algorithm \citep{dawid1979maximum} labels each item with the class of largest posterior probability under the fitted class prior and confusion matrices. In this posterior the contribution of a judge depends on the candidate class and on the vote of the judge, so the rule has no single weight per judge. The Sharpe ratio is defined for a weight vector through \eqref{eq:1}. The rule therefore has an accuracy but no Sharpe ratio, and the baseline above converts the same fit into one weight per judge. On the test set the accuracy of the item-posterior rule differs from that of the baseline by $-$0.15 to +0.24 pp across the 19 budgets, never significantly. JudgeFolio is above the item-posterior rule at every budget (+0.03 to +1.07 pp), significantly at 5 budgets, and JudgeFolio-1 at every budget (+0.19 to +0.77 pp), significantly at the 10 budgets with $k\ge9$. Supplementary Table S22 gives these differences at all 19 budgets on the test set and the training set. In that table the rule is written Dawid--Skene (posterior).

\textbf{Computation of the intervals.} The bootstrap clusters are task families. The cluster of a data source is the family of its tasks; a data source whose tasks belong to several families forms a cluster with the combination of these families. The 32 test data sources fall into 22 clusters, and the 138 training data sources into 25 clusters. Each draw samples as many clusters as there are, with replacement, takes all data sources of the sampled clusters, and computes the median. This is repeated 2,000 times, and the 2.5\% and 97.5\% quantiles are taken. A data source whose tasks belong to several families could instead be merged with the clusters of those families, which gives 20 clusters on the test set. Under this alternative the number of significant budgets changes by one in four comparisons: JudgeFolio-1 against one-coin in Sharpe (16 instead of 17), JudgeFolio against JudgeFolio (no prior) in Sharpe (2 instead of 3, counting $k=0$), JudgeFolio against Dawid--Skene in accuracy (9 instead of 10), and JudgeFolio-1 against equal weights in accuracy (16 instead of 15). The other comparisons examined (both versions against the four baselines and against each other, in Sharpe and in accuracy) are unchanged.

\textbf{Isolation of the test set and number of evaluations.} The test tasks come from data sources that the training set does not use. A training task whose items overlap with a test task takes no part in the priors of that task (exclusion of same-source tasks, \Sec \ref{sec:3.4}). The form of the method and all constants were fixed on the training set before evaluation on the test set, and no parameter is fitted on the test set. The test set was evaluated more than once during development: earlier versions of the method, the downstream evaluation, and the checks in the appendix were all computed on it. The test-set numbers are therefore not the result of a single evaluation and may be optimistic; we have not estimated this bias.


\begin{thebibliography}{41}

\bibitem[Ai et~al.(2026)]{ai2025beyond}
Ai, R., Pan, Y., Simchi-Levi, D., Tambe, M., \& Xu, H. (2026). Beyond Majority Voting: LLM Aggregation by Leveraging Higher-Order Information. In \emph{Proceedings of the 43rd International Conference on Machine Learning (ICML)}. arXiv:2510.01499.

\bibitem[Balasubramanian et~al.(2026)]{balasubramanian2026ising}
Balasubramanian, K., Podkopaev, A., \& Kasiviswanathan, S. P. (2026). Dependence-Aware Label Aggregation for LLM-as-a-Judge via Ising Models. In \emph{Proceedings of the 43rd International Conference on Machine Learning (ICML)}. arXiv:2601.22336.

\bibitem[Bates \& Granger(1969)]{bates1969combination}
Bates, J. M., \& Granger, C. W. J. (1969). The Combination of Forecasts. \emph{Journal of the Operational Research Society}, 20(4), 451--468. doi:\nolinkurl{10.1057/jors.1969.103}

\bibitem[Bavaresco et~al.(2025)]{bavaresco2024llms}
Bavaresco, A., Bernardi, R., Bertolazzi, L., Elliott, D., Fernández, R., Gatt, A., et al. (2025). LLMs instead of Human Judges? A Large Scale Empirical Study across 20 NLP Evaluation Tasks. In \emph{Proceedings of the 63rd Annual Meeting of the Association for Computational Linguistics (Volume 2: Short Papers)}, 238--255. doi:\nolinkurl{10.18653/v1/2025.acl-short.20}

\bibitem[Berti-Equille(2026)]{bertiequille2026bptd}
Berti-Equille, L. (2026). Where Is the Truth When AI Agents Disagree? Dependence-Aware Belief Propagation for Unsupervised Truth Discovery (Extended Version). \emph{arXiv preprint arXiv:2611.04805}.

\bibitem[Black \& Litterman(1992)]{black1992global}
Black, F., \& Litterman, R. (1992). Global Portfolio Optimization. \emph{Financial Analysts Journal}, 48(5), 28--43. doi:\nolinkurl{10.2469/faj.v48.n5.28}

\bibitem[Budescu \& Chen(2015)]{budescu2015identifying}
Budescu, D. V., \& Chen, E. (2015). Identifying Expertise to Extract the Wisdom of Crowds. \emph{Management Science}, 61(2), 267--280. doi:\nolinkurl{10.1287/mnsc.2014.1909}

\bibitem[Bühlmann(1967)]{buhlmann1967experience}
Bühlmann, H. (1967). Experience Rating and Credibility. \emph{ASTIN Bulletin}, 4(3), 199--207. doi:\nolinkurl{10.1017/S0515036100008989}

\bibitem[Dawid \& Skene(1979)]{dawid1979maximum}
Dawid, A. P., \& Skene, A. M. (1979). Maximum Likelihood Estimation of Observer Error-Rates Using the EM Algorithm. \emph{Journal of the Royal Statistical Society: Series C (Applied Statistics)}, 28(1), 20--28. doi:\nolinkurl{10.2307/2346806}

\bibitem[de Moura \& Ullrich(2021)]{demoura2021lean}
de Moura, L., \& Ullrich, S. (2021). The Lean 4 Theorem Prover and Programming Language. In \emph{Automated Deduction -- CADE 28}, 625--635. doi:\nolinkurl{10.1007/978-3-030-79876-5_37}

\bibitem[DeMiguel et~al.(2009)]{demiguel2009optimal}
DeMiguel, V., Garlappi, L., \& Uppal, R. (2009). Optimal Versus Naive Diversification: How Inefficient is the 1/N Portfolio Strategy?. \emph{The Review of Financial Studies}, 22(5), 1915--1953. doi:\nolinkurl{10.1093/rfs/hhm075}

\bibitem[Efron \& Morris(1975)]{efron1975data}
Efron, B., \& Morris, C. (1975). Data Analysis Using Stein's Estimator and Its Generalizations. \emph{Journal of the American Statistical Association}, 70(350), 311--319. doi:\nolinkurl{10.1080/01621459.1975.10479864}

\bibitem[Elton \& Gruber(1973)]{elton1973estimating}
Elton, E. J., \& Gruber, M. J. (1973). Estimating the Dependence Structure of Share Prices---Implications for Portfolio Selection. \emph{The Journal of Finance}, 28(5), 1203--1232. doi:\nolinkurl{10.1111/j.1540-6261.1973.tb01451.x}

\bibitem[Elton et~al.(1976)]{elton1976simple}
Elton, E. J., Gruber, M. J., \& Padberg, M. W. (1976). Simple Criteria for Optimal Portfolio Selection. \emph{The Journal of Finance}, 31(5), 1341--1357. doi:\nolinkurl{10.1111/j.1540-6261.1976.tb03217.x}

\bibitem[Germain et~al.(2015)]{germain2015risk}
Germain, P., Lacasse, A., Laviolette, F., Marchand, M., \& Roy, J.-F. (2015). Risk Bounds for the Majority Vote: From a PAC-Bayesian Analysis to a Learning Algorithm. \emph{Journal of Machine Learning Research}, 16, 787--860.

\bibitem[Grinold(1994)]{grinold1994alpha}
Grinold, R. C. (1994). Alpha Is Volatility Times IC Times Score. \emph{The Journal of Portfolio Management}, 20(4), 9--16. doi:\nolinkurl{10.3905/jpm.1994.409482}

\bibitem[Jaffe et~al.(2016)]{jaffe2016unsupervised}
Jaffe, A., Fetaya, E., Nadler, B., Jiang, T., \& Kluger, Y. (2016). Unsupervised Ensemble Learning with Dependent Classifiers. In \emph{Proceedings of the 19th International Conference on Artificial Intelligence and Statistics (AISTATS)}, PMLR 51, 351--360.

\bibitem[James \& Stein(1961)]{james1961estimation}
James, W., \& Stein, C. (1961). Estimation with Quadratic Loss. In \emph{Proceedings of the Fourth Berkeley Symposium on Mathematical Statistics and Probability}, Vol. 1, 361--379. University of California Press.

\bibitem[Jorion(1986)]{jorion1986bayes}
Jorion, P. (1986). Bayes-Stein Estimation for Portfolio Analysis. \emph{Journal of Financial and Quantitative Analysis}, 21(3), 279--292. doi:\nolinkurl{10.2307/2331042}

\bibitem[Jung \& Lease(2013)]{jung2013routing}
Jung, H. J., \& Lease, M. (2013). Crowdsourced Task Routing via Matrix Factorization. \emph{arXiv preprint arXiv:1310.5142}.

\bibitem[Kan \& Zhou(2007)]{kan2007optimal}
Kan, R., \& Zhou, G. (2007). Optimal Portfolio Choice with Parameter Uncertainty. \emph{Journal of Financial and Quantitative Analysis}, 42(3), 621--656. doi:\nolinkurl{10.1017/S0022109000004129}

\bibitem[Kohli(2026)]{kohli2026nine}
Kohli, G. (2026). Nine Judges, Two Effective Votes: Correlated Errors Undermine LLM Evaluation Panels. \emph{arXiv preprint arXiv:2605.29800}.

\bibitem[Kuder \& Richardson(1937)]{kuder1937theory}
Kuder, G. F., \& Richardson, M. W. (1937). The Theory of the Estimation of Test Reliability. \emph{Psychometrika}, 2(3), 151--160. doi:\nolinkurl{10.1007/BF02288391}

\bibitem[Lacasse et~al.(2006)]{lacasse2006pacbayes}
Lacasse, A., Laviolette, F., Marchand, M., Germain, P., \& Usunier, N. (2006). PAC-Bayes Bounds for the Risk of the Majority Vote and the Variance of the Gibbs Classifier. In \emph{Advances in Neural Information Processing Systems}, 19, 769--776.

\bibitem[Laviolette et~al.(2011)]{laviolette2011pacbayes}
Laviolette, F., Marchand, M., \& Roy, J.-F. (2011). From PAC-Bayes Bounds to Quadratic Programs for Majority Votes. In \emph{Proceedings of the 28th International Conference on Machine Learning}, 649--656.

\bibitem[Ledoit \& Wolf(2004)]{ledoit2004well}
Ledoit, O., \& Wolf, M. (2004). A Well-Conditioned Estimator for Large-Dimensional Covariance Matrices. \emph{Journal of Multivariate Analysis}, 88(2), 365--411. doi:\nolinkurl{10.1016/S0047-259X(03)00096-4}

\bibitem[Li et~al.(2026)]{li2026howmany}
Li, C., Yu, Y., \& Li, Y. (2026). How Many Humans Are 32 LLM Judges Worth? \emph{arXiv preprint arXiv:2609.21277}.

\bibitem[Li \& Yu(2014)]{li2014error}
Li, H., \& Yu, B. (2014). Error Rate Bounds and Iterative Weighted Majority Voting for Crowdsourcing. \emph{arXiv preprint arXiv:1411.4086}.

\bibitem[Mannes et~al.(2014)]{mannes2014wisdom}
Mannes, A. E., Soll, J. B., \& Larrick, R. P. (2014). The Wisdom of Select Crowds. \emph{Journal of Personality and Social Psychology}, 107(2), 276--299. doi:\nolinkurl{10.1037/a0036677}

\bibitem[Markowitz(1952)]{markowitz1952portfolio}
Markowitz, H. (1952). Portfolio Selection. \emph{The Journal of Finance}, 7(1), 77--91. doi:\nolinkurl{10.1111/j.1540-6261.1952.tb01525.x}

\bibitem[Mo et~al.(2013)]{mo2013crosstask}
Mo, K., Zhong, E., \& Yang, Q. (2013). Cross-Task Crowdsourcing. In \emph{Proceedings of the 19th ACM SIGKDD International Conference on Knowledge Discovery and Data Mining}, 677--685. doi:\nolinkurl{10.1145/2487575.2487593}

\bibitem[Montiel Olea \& Plagborg-Møller(2019)]{montielolea2019simultaneous}
Montiel Olea, J. L., \& Plagborg-Møller, M. (2019). Simultaneous Confidence Bands: Theory, Implementation, and an Application to SVARs. \emph{Journal of Applied Econometrics}, 34(1), 1--17. doi:\nolinkurl{10.1002/jae.2656}

\bibitem[Nitzan \& Paroush(1982)]{nitzan1982optimal}
Nitzan, S., \& Paroush, J. (1982). Optimal Decision Rules in Uncertain Dichotomous Choice Situations. \emph{International Economic Review}, 23(2), 289--297. doi:\nolinkurl{10.2307/2526438}

\bibitem[Parisi et~al.(2014)]{parisi2014ranking}
Parisi, F., Strino, F., Nadler, B., \& Kluger, Y. (2014). Ranking and Combining Multiple Predictors without Labeled Data. \emph{Proceedings of the National Academy of Sciences}, 111(4), 1253--1258. doi:\nolinkurl{10.1073/pnas.1219097111}

\bibitem[Qu et~al.(2025)]{qu2025betaconform}
Qu, H., Choi, I., Tan, Z., Wang, S., Yun, S., Long, Q., Siddiqui, F., Lee, K., \& Chen, T. (2025). BetaConform: Efficient MAP Estimation of LLM Ensemble Judgment Performance with Prior Transfer. In \emph{Advances in Neural Information Processing Systems 38 (NeurIPS 2025)}, 112019--112050. doi:\nolinkurl{10.52202/085713-3381}

\bibitem[Sun et~al.(2025)]{sun2024skillaggregation}
Sun, G., Kagrecha, A., Manakul, P., Woodland, P., \& Gales, M. (2025). SkillAggregation: Reference-free LLM-Dependent Aggregation. In \emph{Proceedings of the 63rd Annual Meeting of the Association for Computational Linguistics (Volume 1: Long Papers)}, 15532--15548. doi:\nolinkurl{10.18653/v1/2025.acl-long.756}

\bibitem[The mathlib Community(2020)]{mathlib2020lean}
The mathlib Community. (2020). The Lean Mathematical Library. In \emph{Proceedings of the 9th ACM SIGPLAN International Conference on Certified Programs and Proofs}, 367--381. doi:\nolinkurl{10.1145/3372885.3373824}

\bibitem[Verga et~al.(2024)]{verga2024juries}
Verga, P., Hofstatter, S., Althammer, S., Su, Y., Piktus, A., Arkhangorodsky, A., et al. (2024). Replacing Judges with Juries: Evaluating LLM Generations with a Panel of Diverse Models. \emph{arXiv preprint arXiv:2404.18796}.

\bibitem[Wolpert(1992)]{wolpert1992stacked}
Wolpert, D. H. (1992). Stacked Generalization. \emph{Neural Networks}, 5(2), 241--259. doi:\nolinkurl{10.1016/S0893-6080(05)80023-1}

\bibitem[Zhao et~al.(2026)]{zhao2026care}
Zhao, J., Shin, C., Huang, T.-H., Namburi GNVV, S. S. S., \& Sala, F. (2026). CARE: Confounder-Aware Aggregation for Reliable LLM Evaluation. In \emph{Proceedings of the 43rd International Conference on Machine Learning (ICML)}. arXiv:2603.00039.

\bibitem[Zheng et~al.(2023)]{zheng2023judging}
Zheng, L., Chiang, W.-L., Sheng, Y., Zhuang, S., Wu, Z., Zhuang, Y., et al. (2023). Judging LLM-as-a-Judge with MT-Bench and Chatbot Arena. In \emph{Advances in Neural Information Processing Systems 36 (NeurIPS 2023), Datasets and Benchmarks Track}, 46595--46623.

\end{thebibliography}
\end{document}